\documentclass{article}
\usepackage{microtype}
\usepackage{graphicx}
\usepackage{booktabs}
\usepackage{hyperref}

\usepackage[preprint]{icml2027}

\usepackage{amsmath,amsfonts,bm}

\def\eqref#1{equation~\ref{#1}}

\def\1{\bm{1}}

\def\vb{{\bm{b}}}
\def\vc{{\bm{c}}}
\def\vd{{\bm{d}}}

\def\vu{{\bm{u}}}
\def\vv{{\bm{v}}}
\def\vw{{\bm{w}}}
\def\vx{{\bm{x}}}

\def\vz{{\bm{z}}}

\def\mA{{\bm{A}}}

\def\mC{{\bm{C}}}

\def\mF{{\bm{F}}}
\def\mG{{\bm{G}}}
\def\mH{{\bm{H}}}
\def\mI{{\bm{I}}}
\def\mJ{{\bm{J}}}

\def\mL{{\bm{L}}}
\def\mM{{\bm{M}}}

\def\mP{{\bm{P}}}

\def\mS{{\bm{S}}}

\def\mU{{\bm{U}}}

\def\mW{{\bm{W}}}
\def\mX{{\bm{X}}}

\def\mZ{{\bm{Z}}}

\def\mSigma{{\bm{\Sigma}}}

\DeclareMathAlphabet{\mathsfit}{\encodingdefault}{\sfdefault}{m}{sl}
\SetMathAlphabet{\mathsfit}{bold}{\encodingdefault}{\sfdefault}{bx}{n}

\newcommand{\E}{\mathbb{E}}

\usepackage{hyperref}
\usepackage{url}
\usepackage{amsmath,amssymb,amsthm,mathtools}
\usepackage{booktabs}
\usepackage{graphicx}
\usepackage{multirow}
\usepackage{xcolor}
\definecolor{linkblue}{HTML}{1E78C8}
\hypersetup{pdfsubject={},pdftitle={Response Fingerprints: Attributing Learned Priors in Inverse Problems},pdfauthor={Moshe Eliasof, Pietro Lio, Carola-Bibiane Schonlieb}}
\usepackage{makecell}
\usepackage{microtype}
\usepackage{placeins}
\usepackage{wrapfig}
\usepackage{array}
\usepackage{tikz}
\usepackage{colortbl}
\usepackage{tcolorbox}
\usepackage{enumitem}
\usepackage{needspace}
\usepackage[nameinlink]{cleveref}
\Crefname{section}{Section}{Sections}
\Crefname{subsection}{Section}{Sections}
\Crefname{subsubsection}{Section}{Sections}
\Crefname{appendix}{Appendix}{Appendices}
\Crefname{subappendix}{Appendix}{Appendices}
\Crefname{subsubappendix}{Appendix}{Appendices}
\Crefname{figure}{Figure}{Figures}
\Crefname{table}{Table}{Tables}
\Crefname{equation}{Equation}{Equations}
\Crefname{theorem}{Theorem}{Theorems}
\Crefname{proposition}{Proposition}{Propositions}
\Crefname{lemma}{Lemma}{Lemmas}
\Crefname{corollary}{Corollary}{Corollaries}
\Crefname{definition}{Definition}{Definitions}
\Crefname{remark}{Remark}{Remarks}
\Crefname{assumption}{Assumption}{Assumptions}

\crefname{section}{Sec.}{Secs.}
\crefname{subsection}{Sec.}{Secs.}
\crefname{subsubsection}{Sec.}{Secs.}
\crefname{appendix}{App.}{Apps.}
\crefname{subappendix}{App.}{Apps.}
\crefname{subsubappendix}{App.}{Apps.}
\crefname{figure}{Fig.}{Figs.}
\crefname{table}{Tab.}{Tabs.}
\crefname{equation}{Eq.}{Eqs.}
\crefname{theorem}{Thm.}{Thms.}
\crefname{proposition}{Prop.}{Props.}
\crefname{lemma}{Lem.}{Lems.}
\crefname{corollary}{Cor.}{Cors.}
\crefname{definition}{Def.}{Defs.}
\crefname{remark}{Rem.}{Rems.}
\crefname{assumption}{Assumption}{Assumptions}

\definecolor{oursrow}{HTML}{BFD8F2}
\definecolor{baserow}{HTML}{F0E6D2}
\definecolor{ctrlrow}{HTML}{F4C3CC}
\definecolor{oursedge}{HTML}{4F7FB3}
\newcommand{\figpanel}[3]{\begin{minipage}[t]{#1\linewidth}\centering
\includegraphics[width=\linewidth]{#2}\\[-1pt]{\footnotesize #3}\end{minipage}}
\DeclareRobustCommand{\oursbox}[1]{{\setlength{\fboxsep}{1pt}\colorbox{oursrow}{#1}}}
\DeclareRobustCommand{\basebox}[1]{{\setlength{\fboxsep}{1pt}\colorbox{baserow}{#1}}}
\DeclareRobustCommand{\ctrlbox}[1]{{\setlength{\fboxsep}{1pt}\colorbox{ctrlrow}{#1}}}

\newtheorem{theorem}{Theorem}
\newtheorem{proposition}[theorem]{Proposition}

\newtheorem{assumption}{Assumption}

\theoremstyle{definition}

\newtheorem{example}{Example}

\providecommand{\vepsilon}{{\bm{\epsilon}}}
\providecommand{\vxi}{{\bm{\xi}}}

\providecommand{\mDelta}{{\bm{\Delta}}}
\providecommand{\E}{\mathbb{E}}
\newcommand{\Null}{\operatorname{Null}}
\newcommand{\Range}{\operatorname{Range}}
\newcommand{\Rbb}{\mathbb{R}}

\icmltitlerunning{Response Fingerprints: Attributing Learned Priors in Inverse Problems}

\newcounter{algo}
\crefname{example}{Ex.}{Exs.}
\Crefname{example}{Example}{Examples}
\crefname{algo}{Alg.}{Algs.}
\Crefname{algo}{Algorithm}{Algorithms}
\begin{document}
\newcommand{\nladder}{56}
\newcommand{\lamnconfigs}{29}
\newcommand{\teaserdb}{0.3}
\newcommand{\rbDeltaOursMDsel}{+0.628}
\newcommand{\rbDeltaOursMDselCI}{[+0.510, +0.704]}
\newcommand{\rbDeltaSelIso}{+0.008}
\newcommand{\rbDeltaSelIsoCI}{[-0.051, +0.064]}
\newcommand{\rbPool}{256}
\newcommand{\rbPoolN}{8}
\newcommand{\gfAoneCT}{0.703}
\newcommand{\gfAoneCTCI}{[0.609, 0.797]}
\newcommand{\gfAoneChance}{0.25}
\newcommand{\gfAoneDen}{0.547}
\newcommand{\gfAoneDenCI}{[0.406, 0.703]}
\newcommand{\gfAoneK}{4}
\newcommand{\gfDeltaIso}{+0.636}
\newcommand{\gfDeltaIsoCI}{[+0.514, +0.737]}
\newcommand{\gfMDisoCI}{[0.128, 0.202]}
\newcommand{\gfMDselCI}{[0.136, 0.206]}
\newcommand{\gfMarginDen}{+0.204}
\newcommand{\gfMarginInvRho}{+0.54}
\newcommand{\gfMarginRatio}{2.9}
\newcommand{\gfOursCI}{[0.691, 0.872]}
\newcommand{\gfTenDropMin}{0.20}
\newcommand{\recK}{13}
\newcommand{\recchance}{0.077}
\newcommand{\reccrr}{0.778}
\newcommand{\recwcrr}{0.770}
\newcommand{\reccrrtowcrr}{10.2}
\newcommand{\recwcrrtocrr}{8.9}
\newcommand{\bandn}{12}
\newcommand{\probn}{6}
\newcommand{\vconfigs}{108}
\newcommand{\vradial}{0.834}
\newcommand{\vcart}{0.862}
\newcommand{\vboot}{10000}
\newcommand{\vdirdiff}{+0.006}
\newcommand{\vdirdiffci}{[-0.005, +0.017]}
\newcommand{\PoneChance}{0.111}
\newcommand{\PoneNops}{9}
\newcommand{\PtwoGauss}{0.850}
\newcommand{\PtwoRad}{0.798}
\newcommand{\PtwoColRaw}{0.794}
\newcommand{\PtwoN}{64}
\newcommand{\PtwoChance}{0.111}
\newcommand{\PtwoK}{9}
\newcommand{\PtwoGaussSame}{0.850}
\newcommand{\PtwoGaussCost}{+0.000}
\newcommand{\PtwoGaussNops}{9}
\newcommand{\PtwoRadSame}{0.842}
\newcommand{\PtwoRadCost}{+0.043}
\newcommand{\PtwoColRawSame}{0.840}
\newcommand{\PtwoColRawCost}{+0.046}
\newcommand{\PtwoColRawNops}{8}
\newcommand{\PtwoColRawShift}{0.019}
\newcommand{\PtwoDenoise}{0.593}
\newcommand{\PtwoExDenoise}{0.882}
\newcommand{\PthreeTopOne}{0.589}
\newcommand{\PthreeAuc}{0.896}
\newcommand{\PthreeK}{7}
\newcommand{\PthreeChance}{0.143}
\newcommand{\PthreeCrrWcrrConfusion}{4}
\newcommand{\PthreeCrrWcrrOutOf}{16}
\newcommand{\PthreeTopOneCI}{[0.464, 0.723]}
\newcommand{\PthreeTestScenes}{16}
\newcommand{\PthreeRefScenes}{8}
\newcommand{\PthreeTrials}{112}
\newcommand{\PthreeAoneNjust}{4}
\newcommand{\PthreeBestPsnr}{29.67}
\newcommand{\PthreeWorstPsnr}{27.53}
\newcommand{\PthreeRelPerturb}{1.00\%}
\newcommand{\PthreeFullTopOne}{0.578}
\newcommand{\PthreeFullAuc}{0.910}
\newcommand{\PthreeFullNsixfourTopOne}{0.656}
\newcommand{\PthreeFullNsixfourAuc}{0.935}
\newcommand{\PthreeFullK}{8}
\newcommand{\PthreeFullChance}{0.125}
\newcommand{\PthreeCTTopOne}{0.661}
\newcommand{\PthreeCTAuc}{0.925}
\newcommand{\PthreeCTK}{7}
\newcommand{\PthreeCTChance}{0.143}
\newcommand{\PthreeCTTopOneCI}{[0.589, 0.723]}
\newcommand{\PthreeCTBoot}{20{,}000}
\newcommand{\PthreeCTTopOneNsixfour}{0.670}
\newcommand{\PthreeCTWorstCand}{WCRR}
\newcommand{\PthreeCTWorstCandAcc}{0.062}
\newcommand{\PthreeCTCrrWcrrOutOf}{16}
\newcommand{\PthreeCTWcrrCalledCrr}{10}
\newcommand{\PthreeCTBestPsnr}{33.67}
\newcommand{\PthreeCTWorstPsnr}{32.01}
\newcommand{\PthreeCTMeas}{30{,}720}
\newcommand{\PthreeCTUnknowns}{131{,}044}
\newcommand{\PthreeCTNullDim}{100{,}324}
\newcommand{\PthreeCTRatio}{0.234}
\newcommand{\TenBanks}{3}
\newcommand{\TenCorrs}{12}
\newcommand{\TenPositive}{12}
\newcommand{\TenLinkOneLo}{0.635}
\newcommand{\TenLinkOneHi}{0.766}
\newcommand{\TenLinkTwoLo}{0.602}
\newcommand{\TenLinkTwoHi}{0.906}
\newcommand{\TenK}{24}
\newcommand{\IndDenR}{-0.594}
\newcommand{\IndDenRho}{-0.793}
\newcommand{\IndDenK}{7}
\newcommand{\IndCTR}{-0.891}
\newcommand{\IndCTRho}{-0.852}
\newcommand{\IndCTK}{7}
\newcommand{\IndMriR}{-0.776}
\newcommand{\IndMriRho}{-0.766}
\newcommand{\IndMriK}{10}
\newcommand{\IndCorrs}{6}
\newcommand{\IndK}{24}
\newcommand{\CTSep}{5.781}
\newcommand{\CTMedian}{4.245}
\newcommand{\CTWcrrSpread}{3.474}
\newcommand{\CTWcrrGap}{2.120}
\newcommand{\NcMacroBefore}{0.643}
\newcommand{\NcMacroAfter}{0.607}
\newcommand{\NcPnrRatio}{0.544}
\newcommand{\NcPnrBefore}{0.938}
\newcommand{\NcPnrAfter}{0.750}
\newcommand{\NcNettRatio}{0.035}
\newcommand{\NcNettBefore}{1.000}
\newcommand{\NcNettAfter}{1.000}
\newcommand{\NcMriK}{10}
\newcommand{\NcMriDelta}{+0.0000}
\newcommand{\NcCtK}{6}
\newcommand{\NcCtDelta}{+0.0000}
\newcommand{\ProbeNoiseLo}{1.07}
\newcommand{\ProbeNoiseHi}{4.5}
\newcommand{\ProbeNoiseOps}{9}
\newcommand{\PfourTopOne}{0.680}
\newcommand{\PfourTopOneCI}{[0.625, 0.725]}
\newcommand{\PfourClusters}{8}
\newcommand{\PfourAuc}{0.946}
\newcommand{\PfourChance}{0.100}
\newcommand{\PfourModels}{10}
\newcommand{\PfourZeroFillPSNR}{25.4}
\newcommand{\PfourBestPSNR}{36.1}
\newcommand{\PfourWorstPSNR}{29.6}
\newcommand{\PfourWeakestAcc}{1.000}
\newcommand{\PfourStrongestAcc}{0.531}
\newcommand{\PfourVolumes}{14}
\newcommand{\PfourExamGroups}{13}
\newcommand{\igCnDGLe}{+0.228}
\newcommand{\igCnDGLeCI}{[+0.163, +0.286]}
\newcommand{\igCnDLEe}{+0.177}
\newcommand{\igCnDLEeCI}{[+0.115, +0.232]}
\newcommand{\igCnDLEsf}{+0.151}
\newcommand{\igCnDMDe}{+0.599}
\newcommand{\igCnDMDeCI}{[+0.505, +0.658]}
\newcommand{\igCnDMDsf}{+0.686}
\newcommand{\igCnDMDsfCI}{[+0.590, +0.755]}
\newcommand{\igCnDMMDe}{+0.310}
\newcommand{\igCnDMMDeCI}{[+0.253, +0.370]}
\newcommand{\igCnDSACe}{+0.620}
\newcommand{\igCnDSACeCI}{[+0.548, +0.678]}
\newcommand{\igCnDSACsf}{+0.686}
\newcommand{\igCnDSACsfCI}{[+0.605, +0.748]}
\newcommand{\igCnMDe}{0.202}
\newcommand{\igCnMDsf}{0.146}
\newcommand{\igCnOursE}{0.802}
\newcommand{\igCnOursSf}{0.832}
\newcommand{\igCnSACe}{0.181}
\newcommand{\igCnSACsf}{0.145}
\newcommand{\igCnTest}{30}
\newcommand{\igCnTrials}{2{,}430}
\newcommand{\igCtChance}{0.167}
\newcommand{\igCtConvMin}{0.958}
\newcommand{\igCtGate}{90\%}
\newcommand{\igCtMacroA}{0.677}
\newcommand{\igCtMacroB}{0.938}
\newcommand{\igCtMacroC}{1.000}
\newcommand{\igCtMaxIter}{48{,}000}
\newcommand{\igCtWcrrA}{0.188}
\newcommand{\igCtWcrrB}{1.000}
\newcommand{\igCtWcrrC}{1.000}
\newcommand{\igCtWcrrOf}{16}
\newcommand{\besttracePct}{73.6}
\newcommand{\ladshapePct}{83.5}
\newcommand{\ladscaleshapePct}{64.6}
\newcommand{\ladrandomPct}{13.0}
\newcommand{\ladcertPct}{44.0}
\newcommand{\ladblindPct}{63.4}
\newcommand{\ladmeanPct}{25.6}
\newcommand{\misopcertPct}{40.0}
\newcommand{\misopcertworstPct}{19.2}
\newcommand{\misopcovPct}{83.5}
\newcommand{\rbDeltaOursMDselPct}{+62.8}
\newcommand{\gfMDisoPct}{16.5}
\newcommand{\gfMDisoCIPct}{[12.8, 20.2]}
\newcommand{\gfMDselPct}{17.3}
\newcommand{\gfMDselCIPct}{[13.6, 20.6]}
\newcommand{\gfOursPct}{80.0}
\newcommand{\gfOursCIPct}{[69.1, 87.2]}
\newcommand{\PoneChancePct}{11.1}
\newcommand{\PtwoRadPct}{79.8}
\newcommand{\PtwoRadSamePct}{84.2}
\newcommand{\PthreeTopOnePct}{58.9}
\newcommand{\PthreeChancePct}{14.3}
\newcommand{\PthreeTopOneCIPct}{[46.4, 72.3]}
\newcommand{\PthreeCTTopOnePct}{66.1}
\newcommand{\PthreeCTChancePct}{14.3}
\newcommand{\PthreeCTTopOneCIPct}{[58.9, 72.3]}
\newcommand{\PfourTopOnePct}{68.0}
\newcommand{\PfourTopOneCIPct}{[62.5, 72.5]}
\newcommand{\PfourChancePct}{10.0}
\newcommand{\igCnOursEPct}{80.2}
\newcommand{\igCnOursSfPct}{83.2}
\newcommand{\igCnStatMaxSfPct}{68.1}

\makeatletter\renewcommand{\ICML@preprint}{\textit{Preprint.}}\makeatother

\twocolumn[
\icmltitle{Response Fingerprints: Attributing Learned Priors in Inverse Problems}
\begin{icmlauthorlist}
\icmlauthor{Moshe Eliasof}{bgu}
\icmlauthor{Pietro Li\`o}{cam}
\icmlauthor{Carola-Bibiane Sch\"onlieb}{cam}
\end{icmlauthorlist}
\icmlaffiliation{bgu}{Ben-Gurion University of the Negev, Beer-Sheva, Israel}
\icmlaffiliation{cam}{University of Cambridge, Cambridge, United Kingdom}
\icmlcorrespondingauthor{Moshe Eliasof}{eliasof@bgu.ac.il}
\icmlkeywords{inverse problems, learned regularizers, identifiability, model fingerprinting}
\vskip 0.3in
]
\printAffiliationsAndNotice{}

\begin{abstract}
Because many learned priors for inverse problems reconstruct equally well, the reconstruction alone reveals little about which prior produced it. We ask what the behavior of a solver reveals about its learned prior beyond the reconstruction. We study the \emph{response} of a solver, namely how its reconstruction changes when the measurement is randomly perturbed. For solvers that combine a least-squares data fit with a learned regularizer, we prove that, for small perturbations and when the operator and the perturbation level are known, the covariance of these changes determines the Jacobian of the solver in closed form and identifies the curvature of the regularization term on the subspace that the solver can reach. Guided by this result, we introduce the response fingerprint, which reads the noise power spectrum of the response through centered energies in frequency bands and applies to any differentiable solver. Across denoising, deblurring, inpainting, super-resolution, MRI, and CT, it separates learned priors that are hard to tell apart from their outputs, transfers without retraining to external priors, and comes with a label-free reliability indicator.
\end{abstract}

\section{Introduction}
\label{sec:intro}

\begin{figure}[t]
\begin{center}
\figpanel{0.587}{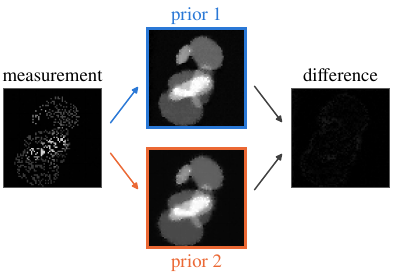}{(a) the reconstruction hides the prior}\hfill
\figpanel{0.39}{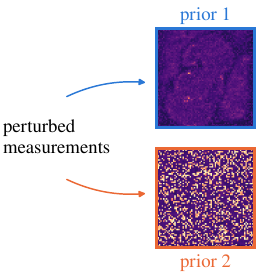}{(b) the response reveals it}
\end{center}
\caption{\textbf{The reconstruction hides the prior, while the response reveals it.} \textbf{(a)} Two learned priors (blue and orange) reconstruct one partially observed phantom almost identically, and their difference, on the same scale, is small. \textbf{(b)} The per-pixel standard deviation of their reconstructions from randomly perturbed measurements differs visibly. We describe the protocol in \Cref{app:teaserprotocol}.}
\label{fig:teaser}
\end{figure}

In an inverse problem, an image is recovered from indirect and incomplete
measurements, such as the projections acquired in computed tomography (CT) or the
undersampled Fourier coefficients acquired in magnetic resonance imaging (MRI). Because the measurements do not
determine the image uniquely, the solver relies on a prior that fills in what they
leave undetermined \citep{engl1996regularization,arridge2019solving}. While this prior was once a hand-crafted penalty, such as Tikhonov or total variation \citep{tikhonov1977solutions,rudin1992nonlinear}, it is increasingly
learned from data \citep{arridge2019solving,habring2024neural}: it can be an
explicit learned regularizer
\citep{roth2009fields,lunz2018adversarial,goujon2023crr,goujon2024wcrr,fang2024lpn,drip2024,eliasof2025learning},
a \emph{plug-and-play} denoiser within an iterative solver
\citep{venkatakrishnan2013plug,romano2017red,hurault2022gradient}, or an \emph{unrolled network} that alternates learned steps with data-consistency steps \citep{adler2018learned,aggarwal2019modl,monga2021algorithm}. As these
families mature, many of their members reconstruct equally well. For example, the
two learned regularizers in \Cref{fig:teaser}(a) reconstruct within a fraction of a decibel in peak signal-to-noise ratio (PSNR), and the learned CT regularizers of a recent comparative study \citep{hertrich2026learnedregularizers} lie within two decibels, as detailed in \Cref{app:tension}.

Different priors can yield similar reconstructions. The prior decides what the measurements leave open, but it leaves little trace in the reconstruction, which is what is usually inspected.
Identifying the prior from the behavior of the solver, namely determining which of several known \emph{candidate priors} a solver uses, is a task we call
\emph{attribution}. Attribution supports the verification and comparison of learned solvers, for instance in medical and scientific imaging, where the same measurement can be reconstructed with many different priors. For example, a regulator, a hospital physicist, or the vendor may need to verify that a deployed system runs the cleared version of a learned reconstruction, or to detect a silent update of its model. When the candidate priors reconstruct equally well, the reconstruction quality does not settle these questions. In these settings, the verifying party holds the candidate priors, the clinical protocol fixes the type of acquisition, and repeated queries of the solver under test are the access that noise power spectrum measurements of clinical reconstructions already use, as we discuss in \Cref{app:extstd}. This leads to the question that we study:
\begin{tcolorbox}[colback=oursrow!35,colframe=oursedge,boxrule=0.6pt,arc=2pt,left=6pt,right=6pt,top=3pt,bottom=3pt]
\centering\emph{What does the behavior of a solver reveal about its learned prior beyond
the reconstruction, and when is it enough to distinguish two priors?}
\end{tcolorbox}

Telling trained models apart from their behavior has been studied mainly outside inverse problems and for a different task, namely detecting whether a model was reused or copied. Model fingerprinting methods such as ModelDiff \citep{li2021modeldiff}, SAC \citep{guan2022sac}, and ProbeSpec \citep{lou2026probespec} compare the predictions of two classifiers on the same inputs. For image restoration, networks have been fingerprinted from artifacts in their outputs \citep{vonderfecht2024fingerprints} or from a \emph{critical image}, an input optimized through the network \citep{quan2023restorationfingerprint}. Within inverse problems, the \emph{response} of a solver, namely how its reconstruction changes when the measurement changes, is a classical object. For a known regularizer, it yields the variance and spatial resolution of the reconstruction \citep{fessler1996mean,fessler1996spatial,tenorio2001statistical}. In medical physics, the energy of the response at each spatial frequency, the noise power spectrum, is measured from repeated acquisitions to characterize the noise of reconstruction algorithms, including deep-learning reconstructions \citep{solomon2020noise,greffier2020image}. These works offer valuable insight into distinguishing trained models and into how a known solver reacts to its data. Nonetheless, fingerprints read the outputs of a model, and priors that reconstruct alike produce similar outputs, as we show in \Cref{sec:q2}. In contrast, the classical analysis of the response assumes that the regularizer is known, and the noise power spectrum evaluates the image quality of a given algorithm. None of them identifies an unknown prior from the behavior of its solver, which is the gap that we address.

\Needspace{2\baselineskip}\textbf{Our approach.} We propose to identify a learned prior from the
\emph{response} of its solver rather than from the reconstruction itself. Intuitively, solvers with different priors are tied to the same
measurements, while the prior determines how a change of the measurements
spreads into the part of the image that they leave undetermined. Two priors that
agree on the reconstruction can therefore respond differently, as illustrated
in \Cref{fig:teaser}(b). Measuring the response means running the solver on randomly perturbed measurements, with no access to the weights, gradients, or objective. Because the prior shapes the response at the frequencies that the measurement attenuates or leaves undetermined, we summarize it by its energy at different spatial frequencies, namely the noise power spectrum of the re-solves. Read through centered log energies in frequency bands, this measurement yields a compact \emph{response fingerprint}, estimated from a few re-solves and applicable to any differentiable solver, as illustrated in \Cref{fig:bands}. Attribution then compares it with reference fingerprints of the candidate priors and requires no training. We then show that, for \emph{variational solvers}, which combine a least-squares data fit with a regularizer, the covariance of these re-solves identifies, for small perturbations, the curvature of the regularization term in every direction in which the reconstruction can move, given the operator and the perturbation level. In short, \emph{the reconstruction hides the prior, but the response reveals it on the subspace that the solver can reach}.

\Needspace{2\baselineskip}\textbf{Main contributions.} Our contributions are as follows:
\begin{itemize}[leftmargin=*,itemsep=1pt,topsep=2pt,parsep=0pt]
\item We introduce the response fingerprint, which reads the noise power spectrum of random re-solves through centered log energies in frequency bands, is estimated from a few re-solves, and has a label-free reliability indicator, as developed in \Cref{sec:est}.
\item We prove that, for variational solvers, the first-order covariance of random re-solves determines in closed form the Jacobian, namely the derivative of the reconstruction with respect to the measurement, given the operator and the perturbation level, and with it the curvature of the regularization term on the subspace that the solver can reach, and we characterize when two priors share a fingerprint, as shown in \Cref{sec:ident}.
\item We show on 9 inverse problems that our fingerprint improves on fingerprints that read the outputs, transfers without retraining to external priors that played no role in its design, needs no forward operator, and is robust to the perturbation law, as reported in \Cref{sec:exp}.
\end{itemize}

\section{Related Work}
\label{sec:related}

\Needspace{2\baselineskip}\textbf{Response and sensitivity of variational solvers.} Implicit differentiation gives the mean, covariance, and local impulse response of variational solvers \citep{fessler1996mean,fessler1996spatial,qi2000resolution}. Statistical regularization theory \citep{tenorio2001statistical,kaipio2005statistical}, Stein identities \citep{stein1981estimation,ramani2008monte,eldar2009gsure,tibshirani2012df,tachella2025unsure}, and uncertainty analyses \citep{antoran2023uncertainty,dolz2026local} use them to estimate bias, risk, and uncertainty, and robustness analyses bound how learned solvers react to perturbations \citep{antun2020instabilities,genzel2023robustness,gottschling2025troublesome}. In medical physics, the noise power spectrum of repeated acquisitions characterizes the noise of reconstruction algorithms, including deep-learning CT reconstructions \citep{solomon2020noise,greffier2020image}. Our fingerprint is computed from this measurement, as we discuss in \Cref{app:related}. These works evaluate a given solver, while we invert the response of an unknown solver to identify its prior.

\Needspace{2\baselineskip}\textbf{Data and prior contributions to a reconstruction.} Filter factors and source conditions describe how a penalty acts on the directions that the forward operator attenuates \citep{engl1996regularization,hansen1998rank,benning2018modern}, and null-space networks separate the part of a reconstruction fixed by the data from the part supplied by the prior \citep{schwab2019deep,boink2023data}. We make this split for the prior itself. The response determines the filter factors of a stationary prior, given the operator and the perturbation level, and our fingerprint summarizes them in band energies. We discuss work on identifying an objective from its solver and on model fingerprinting in \Cref{app:related}.

\section{The Response Fingerprint}
\label{sec:est}

We identify which of $K$ known candidate priors a solver uses, with access only to the ability to run the solver and to references of the candidate priors, computed once on other images and reused for every test image, in three steps. First, we perturb the measurement with small random noise and solve again, which yields a cloud of re-solves whose covariance is the response of the solver, as defined in \Cref{sec:setting}. Second, we reduce the response to its energies in frequency bands, which are estimable from a few re-solves, as we show in \Cref{sec:bandenergy}, and whose centered logarithms form our fingerprint, as described in \Cref{sec:fingerprint}. Third, we attribute the fingerprint to the nearest candidate prior and assess the reliability of this decision without labels, as described in \Cref{sec:attribution}, and we summarize the process in \Cref{alg:fingerprint}.

\subsection{Random Re-solves Measure the Response}
\label{sec:setting}

\Needspace{2\baselineskip}\textbf{Notations.} Standard notation, including norms, projectors, and asymptotic symbols, is collected in \Cref{app:notation}. We consider recovering an image $\vx^\star\in\Rbb^n$ with $n$ pixels from a measurement
\begin{equation}
\vb=\mA\vx^\star+\vepsilon\in\Rbb^m,
\label{eq:inverse}
\end{equation}
where $\mA\in\Rbb^{m\times n}$ is the forward operator, of rank $r$, and $\vepsilon$ is measurement noise. When $r<n$, $\mA$ has a nontrivial null space $\Null(\mA)$, and $\vb$ does not determine $\vx^\star$ uniquely. A classical way to resolve this ambiguity is the variational formulation \citep{tikhonov1977solutions,engl1996regularization}
\begin{equation}
\hat\vx(\vb)\in\arg\min_{\vx\in\Rbb^n}\ \tfrac12\|\mA\vx-\vb\|_2^2+\lambda R(\vx),
\label{eq:var}
\end{equation}
where the first term measures the fit to the measurement, $R:\Rbb^n\to\Rbb$ is the \emph{regularizer}, which encodes the prior, and $\lambda>0$ is the \emph{regularization parameter}, which sets its strength. More generally, a solver maps $\vb$ to a reconstruction $\hat\vx(\vb)\in\Rbb^n$, and its prior is the part of this map learned from data, which decides how the solver fills in what the measurement leaves undetermined. For a solver of the form of \Cref{eq:var}, the prior is the learned regularizer $R$.

\Needspace{2\baselineskip}\textbf{Random re-solves.} At a fixed measurement $\vb_0\in\Rbb^m$ with reconstruction $\hat\vx_0=\hat\vx(\vb_0)$, we run the solver on randomly perturbed measurements $\vb_0+\vxi$ with $\vxi\sim\mathcal N(\mathbf 0,\sigma_p^2\mI_m)$, where $\mI_m$ is the $m\times m$ identity and $\sigma_p>0$ is the perturbation level. We call these reconstructions \emph{random re-solves}, and the $N$ re-solves of one measurement a \emph{cloud}. For a Lipschitz solver that is differentiable at $\vb_0$, with Jacobian $\mJ=\partial\hat\vx/\partial\vb\in\Rbb^{n\times m}$ there, a first-order expansion yields $\hat\vx(\vb_0+\vxi)=\hat\vx_0+\mJ\vxi+o(\|\vxi\|_2)$. Hence, the covariance $\mC\in\Rbb^{n\times n}$ of the re-solves is
\begin{equation}
\mC=\mathrm{Cov}[\hat\vx(\vb_0+\vxi)]=\sigma_p^2\mJ\mJ^\top+o(\sigma_p^2),
\label{eq:cov}
\end{equation}
where the leading term is the first-order covariance of \citet{fessler1996mean}, and the remainder is $O(\sigma_p^4)$ for a $C^3$ solver with bounded derivatives, because Gaussian perturbations have zero third moments. We call $\mC$ the \emph{response} of the solver, and in what follows we identify it with its first-order term $\sigma_p^2\mJ\mJ^\top$. Each re-solve moves the reconstruction by approximately $\mJ\vxi$, a random combination of the columns of $\mJ$. Hence, two solvers with the same reconstruction produce clouds of different shapes whenever their products $\mJ\mJ^\top$ differ, as illustrated in \Cref{fig:teaser}(b). For variational solvers, this happens whenever their Jacobians differ, as we show in \Cref{sec:ident}. Clouds arise from repeated acquisitions or Monte Carlo re-noising \citep{ramani2008monte} and require no access to the weights, gradients, or objective.

\Needspace{2\baselineskip}\textbf{Requirements for a fingerprint.} In imaging, the number $N$ of re-solves is much smaller than the number $n$ of pixels, and the sample covariance of $N$ re-solves has rank at most $N-1$ and hence does not estimate $\mC$ reliably. A fingerprint is therefore a low-dimensional summary of the re-solves that \emph{(R1)} is estimable from $N\ll n$ re-solves, \emph{(R2)} depends on the solver only through its response $\mC$, and not on its reconstruction, so that \Cref{sec:ident} characterizes what it can read, and \emph{(R3)} is invariant to the scale of $\mC$, which increases with $\sigma_p^2$, because $\sigma_p$ may be unknown. The energy of the response at each spatial frequency, which is the noise power spectrum of the reconstruction when the perturbations are acquisition noise \citep{barrett2004foundations}, is a natural choice for this summary, and we build our fingerprint from it.

\begin{figure}[t]
\begin{center}
\figpanel{0.20}{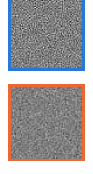}{(a) re-solves}\hspace{0.05\linewidth}
\figpanel{0.36}{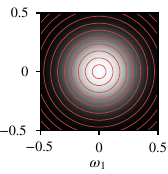}{(b) radial bands}\\[4pt]
\figpanel{0.49}{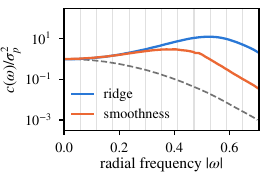}{(c) response spectrum}\hfill
\figpanel{0.49}{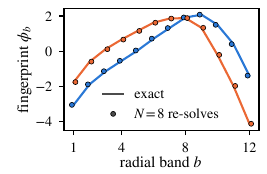}{(d) fingerprint}
\end{center}
\caption{\textbf{Band energies read the prior where the operator attenuates the measurement.} Two stationary priors of \Cref{ex:filter}, ridge ($h=1$, blue) and smoothness ($h$ the symbol of the negative Laplacian, orange), under a periodic Gaussian blur, in closed form. \textbf{(a)} One re-solve deviation of each prior. \textbf{(b)} The $B=12$ radial bands of \Cref{eq:radialbands}, shaded by $|a(\omega)|^2$, bright where the blur passes a frequency. \textbf{(c)} Response spectra versus radial frequency, with the squared blur symbol $|a(\omega)|^2$ dashed. \textbf{(d)} Fingerprints, exact and from $N=8$ re-solves, as the mean over $200$ clouds. We describe the protocol in \Cref{app:bandsprotocol}.}
\label{fig:bands}
\end{figure}

\subsection{Band Energies Are Estimable from a Small Number of Re-solves}
\label{sec:bandenergy}

To satisfy \emph{(R1)}, we pool the response over subspaces with many response directions. We divide the image space into $B$ \emph{bands}, namely mutually orthogonal subspaces with orthogonal projectors $\mP_b\in\Rbb^{n\times n}$. The \emph{band energy} of band $b$ is the expected squared norm of the projected response,
\begin{equation}
e_b=\mathrm{tr}(\mP_b\mC),\qquad b=1,\dots,B.
\label{eq:bandenergy}
\end{equation}
We estimate it from the deviations $\vz_i=\hat\vx(\vb_0+\vxi_i)-\hat\vx_0$ of $N$ re-solves from the reconstruction,
\begin{equation}
\hat e_b=\frac1N\sum_{i=1}^N\|\mP_b\vz_i\|_2^2.
\label{eq:bandest}
\end{equation}
To first order in $\sigma_p$, the deviations are draws from $\mathcal N(\mathbf 0,\mC)$. Each $\|\mP_b\vz_i\|_2^2$ is then a Gaussian quadratic form \citep{mathai1992quadratic}, and the estimate satisfies
\begin{equation}
\begin{gathered}
\E\hat e_b=e_b,\qquad
\frac{\mathrm{sd}(\hat e_b)}{e_b}=\sqrt{\frac{2}{N r_{\mathrm{eff},b}}},\\
r_{\mathrm{eff},b}=\frac{e_b^2}{\mathrm{tr}[(\mP_b\mC)^2]},
\end{gathered}
\label{eq:bandeffrank}
\end{equation}
as detailed in \Cref{prop:bandenergy}. Here, $\mathrm{sd}$ is the standard deviation over the draws, and $r_{\mathrm{eff},b}$ is the \emph{effective rank} of the band, namely the number of its response directions if these carry equal energy.

\Needspace{2\baselineskip}\textbf{Pooling makes the response measurable.} The effective rank sets the relative error of $\hat e_b$. For example, the energy along one response direction has $r_{\mathrm{eff},b}=1$, and $N=8$ re-solves estimate it with a relative error of $50\%$. In contrast, a band of $100$ response directions of equal energy has a relative error of $5\%$. Pooling makes the response measurable from a few re-solves, which gives \emph{(R1)}.

\subsection{Radial Band Energies Form the Fingerprint}
\label{sec:fingerprint}

The estimates of \Cref{sec:bandenergy} hold for any choice of bands. We now choose the bands, define the fingerprint, and interpret what it captures.

\Needspace{2\baselineskip}\textbf{Radial bands.} We take the bands to be rings of spatial frequency. Let $\mF\in\mathbb C^{n\times n}$ be the unitary 2D discrete Fourier transform, whose frequencies $\omega$, in cycles per pixel, have radial frequency $|\omega|\in[0,\sqrt2/2]$. Let $\mathcal R_b$ be the set of frequencies whose radial frequency lies in the $b$-th of $B$ equal-width intervals of $[0,\sqrt2/2]$, and let $\mathbf 1_{\mathcal R_b}\in\{0,1\}^n$ be its indicator. The \emph{band projectors} are
\begin{equation}
\mP_b=\mF^{\mathsf H}\,\mathrm{diag}(\mathbf 1_{\mathcal R_b})\,\mF,\qquad b=1,\dots,B,
\label{eq:radialbands}
\end{equation}
so that $\mP_b\vz$ is the component of $\vz\in\Rbb^n$ whose spectrum lies in the $b$-th ring. The intervals are half-open, the last interval closed, and each ring is symmetric under $\omega\mapsto-\omega$, which makes $\mP_b$ real. A ring groups frequencies of similar magnitude, which carry comparable energy when the response is approximately isotropic. Hence, each band has a large effective rank.

\Needspace{2\baselineskip}\textbf{The fingerprint.} Our \emph{response fingerprint} is the vector $\boldsymbol\phi\in\Rbb^B$ of centered log band energies,
\begin{equation}
\phi_b=\log\hat e_b-\frac1B\sum_{q=1}^B\log\hat e_q,\qquad b=1,\dots,B,
\label{eq:radialfingerprint}
\end{equation}
which is the centered log-ratio transform of the band energies \citep{aitchison1986statistical}. Subtracting the mean log energy removes any common scale of the band energies, including $\sigma_p^2$, which gives \emph{(R3)}. We assume every $e_b>0$, which implies $\hat e_b>0$ almost surely. Because $\hat\vx_0$ is not observed under repeated acquisitions, we compute $\hat e_b$ from the re-solves centered at their mean and divide by $N-1$, for which \Cref{eq:bandeffrank} holds with $N-1$ in place of $N$, as \Cref{prop:bandenergy} shows.

\Needspace{2\baselineskip}\textbf{Interpretation of the band energies.} To understand what the band energies capture, we first consider a linear solver with a stationary quadratic prior, for which the response is available in closed form.

\begin{example}[Band energies of a stationary prior, cf.\ \citealp{hansen1998rank,engl1996regularization}]
\label{ex:filter}
Let $\mA$ be a periodic convolution, and let the solver be \Cref{eq:var} with the quadratic regularizer $R(\vx)=\tfrac12\vx^\top\mM\vx$, where $\mM\succeq0$ is a convolution and $\mA^\top\mA+\lambda\mM\succ0$, so that $\mJ=(\mA^\top\mA+\lambda\mM)^{-1}\mA^\top$. The unitary transform $\mF$ diagonalizes $\mA$ and $\mM$, with symbols $a(\omega)$ and $h(\omega)$, namely their eigenvalues at frequency $\omega$, and by \Cref{eq:cov}, $\mC=\mF^{\mathsf H}\mathrm{diag}(\vc)\mF$ with
\begin{equation}
c(\omega)=\sigma_p^2\frac{|a(\omega)|^2}{\big(|a(\omega)|^2+\lambda h(\omega)\big)^2},
\qquad
e_b=\sum_{\omega\in\mathcal R_b}c(\omega).
\label{eq:filterfactor}
\end{equation}
\end{example}

At frequencies that the operator passes, $c(\omega)\approx\sigma_p^2/|a(\omega)|^2$ is the same for every prior, whereas at those that it attenuates, $c(\omega)\approx\sigma_p^2|a(\omega)|^2/(\lambda h(\omega))^2$ is set by the prior. The band energies therefore capture the prior where the measurement weakly constrains the image. As we show in \Cref{fig:bands} for two stationary priors under a Gaussian blur, their response spectra coincide at low frequencies and separate at high ones, and $N=8$ re-solves estimate their fingerprints closely, as \Cref{eq:bandeffrank} states.

\subsection{Attribution Requires No Training and Indicates Its Reliability}
\label{sec:attribution}

We attribute a fingerprint to a candidate prior and quantify the reliability of the attribution.

\Needspace{2\baselineskip}\textbf{Attribution.} For each candidate prior $k=1,\dots,K$, we run its solver on reference images, compute the fingerprint of each cloud, and average these fingerprints into the \emph{reference centroid} $\boldsymbol\mu_k\in\Rbb^B$. A test cloud with fingerprint $\boldsymbol\phi$ is then attributed to the candidate prior with the nearest centroid,
\begin{equation}
\hat k=\arg\min_{k\in\{1,\dots,K\}}\|\boldsymbol\phi-\boldsymbol\mu_k\|_2.
\label{eq:attribution}
\end{equation}
This step needs no training, because centroids are fingerprint averages. This distance is also an attribution score for candidate prior $k$, where smaller values mean greater agreement with $\boldsymbol\mu_k$.

\Needspace{2\baselineskip}\textbf{Standardized distance.} By \Cref{prop:bandenergy}, the band energies are estimated with different relative errors, which depend on the effective rank of the response in each band. To account for this, we also attribute with the fingerprint standardized by the covariance $\boldsymbol\Psi$ of the reference fingerprints around their centroids, pooled over the candidate priors, which amounts to the nearest centroid in the Mahalanobis distance defined by $\boldsymbol\Psi$. Like the centroids, $\boldsymbol\Psi$ is a statistic of the reference fingerprints and requires no training, as detailed in \Cref{app:extstd}. The two distances serve different purposes. The Euclidean distance of \Cref{eq:attribution} weights every band equally and depends on the references only through their centroids, which isolates what the fingerprint itself carries, and we use it unless stated otherwise, including to analyze how the separation depends on the bands, the operator, the perturbation law, and $\lambda$. The standardized distance also uses the spread of the reference fingerprints, and we add it where the attribution itself is the result, namely for the external priors, under changed solver configurations, and for the confidence of a single attribution and priors outside the candidate set.

\Needspace{2\baselineskip}\textbf{A label-free reliability indicator.} Nearest-centroid attribution has two failure modes. In a \emph{collapse}, the centroids of two candidate priors nearly coincide. In a \emph{dispersion}, the fingerprints of one candidate prior scatter across the gap between its centroid and that of another. To detect both, for candidate prior $k$, we let $s_k$ be the mean pairwise distance among its test fingerprints, which measures its scatter, and let $k^\ast$ be the other candidate prior whose reference centroid is closest on average to these fingerprints. Our \emph{reliability indicator} compares the scatter with the gap between the two centroids,
\begin{equation}
\rho_k=\frac{s_k}{g_k},\qquad g_k=\|\boldsymbol\mu_k-\boldsymbol\mu_{k^\ast}\|_2.
\label{eq:reliability}
\end{equation}
A collapse makes $g_k$ small and a dispersion makes $s_k$ large, and both increase $\rho_k$. Large values, such as $\rho_k>1$, indicate a candidate prior that the fingerprint separates poorly, as we show on each external set in \Cref{app:extreg,app:extstd}. Both quantities use fingerprints that we compute by running candidate prior $k$ on held-out images, and the indicator uses no information on whether any attribution is correct, which makes it label-free. For a single test fingerprint, the ratio of its distances to the nearest and second-nearest centroids is a confidence score, and its distance to each centroid, compared with a threshold for each candidate prior, reports a solver whose prior is not among the candidate priors, as we show with the standardized fingerprint in \Cref{app:extstd}.

\Needspace{2\baselineskip}\textbf{Computational complexity.} Beyond the $N$ re-solves, the fingerprint costs $O(Nn\log n)$ operations, one 2D fast Fourier transform each, as detailed in \Cref{app:fphyper}, and attribution costs $O(KB)$ operations for the $K$ distances in $\Rbb^B$.

\section{The Response Identifies the Curvature of the Regularizer}
\label{sec:ident}
\label{sec:background}
\label{sec:read}

To understand what the fingerprint reads, we study variational solvers, namely solvers of the form of \Cref{eq:var} with a learned regularizer $R$. This form covers explicit learned regularizers \citep{roth2009fields,lunz2018adversarial,mukherjee2021learned,goujon2023crr,goujon2024wcrr}, including 7 of the 9 learned priors of \Cref{sec:setup}, and for a differentiable $R$, every minimizer satisfies
\begin{equation}
\mA^\top(\mA\hat\vx-\vb)+\lambda\nabla R(\hat\vx)=\mathbf 0,
\label{eq:opt}
\end{equation}
and evaluating \Cref{eq:opt} for a known candidate prior yields the \emph{optimality certificate}, which we use as a baseline \citep{keshavarz2011imputing,aswani2018inverse}. We denote by $\mH:=\nabla^2R(\hat\vx_0)\in\Rbb^{n\times n}$ the Hessian of $R$ at $\hat\vx_0$ and by ${\mG:=\mA^\top\mA+\lambda\mH\in\Rbb^{n\times n}}$ the \emph{local system matrix}. Throughout this Section, we assume the following.

\begin{assumption}[Local regularity]
\label{ass:local}
The regularizer $R$ is $C^2$ near $\hat\vx_0$, $\mG$ is positive definite, and $\hat\vx$ is continuous at $\vb_0$.
\end{assumption}

Under \Cref{ass:local}, the implicit function theorem \citep{krantz2002implicit} applied to \Cref{eq:opt}, as for implicitly defined estimators \citep{fessler1996mean}, gives a unique continuously differentiable branch of critical points through $\hat\vx_0$, and continuity makes the solver follow it, which yields
\begin{equation}
\begin{gathered}
\mJ=\mG^{-1}\mA^\top,
\qquad
\mS:=\mA\mJ=\mA\mG^{-1}\mA^\top,
\\
\mathcal T:=\Range(\mJ),
\end{gathered}
\label{eq:jac}
\end{equation}
where $\mS\in\Rbb^{m\times m}$ is the Jacobian of the predicted measurement $\mA\hat\vx(\vb)$, and $\mathcal T\subseteq\Rbb^n$ is the $r$-dimensional subspace of directions in which the reconstruction moves when the measurement changes, which we call the \emph{subspace that the solver can reach}. The data fit contributes $\mA^\top\mA$ to $\mG$ and the prior contributes $\lambda\mH$. Hence, the regularizer affects the response only through its curvature at $\hat\vx_0$. We discuss the part of the response in $\Null(\mA)$ in \Cref{app:nullspace}.

\Needspace{2\baselineskip}\textbf{Random re-solves identify the curvature on $\mathcal T$.} We note that the response $\mC=\sigma_p^2\mJ\mJ^\top$ determines $\mJ$ only up to a rotation, because $\mJ$ and $\mJ\mU$ yield the same $\mC$ for every orthogonal $\mU\in\Rbb^{m\times m}$. For denoising, $\mJ$ is symmetric positive definite, which removes this ambiguity, as we discuss in \Cref{app:proofs}. For a general operator, the Jacobian $\mS$ of the predicted measurement is symmetric positive semidefinite, and we now show in \Cref{thm:class} that this suffices to recover $\mJ$ from $\mC$, and with it the curvature of the regularizer on $\mathcal T$.

\begin{theorem}[The response identifies the curvature on $\mathcal T$]
\label{thm:class}
Under \Cref{ass:local}, let $\mC=\sigma_p^2\mJ\mJ^\top$ with $\sigma_p$ known, and let $\mP_{\mathcal T}$ be the orthogonal projector onto $\mathcal T$. Then
\begin{equation}
\begin{gathered}
\mS=\sigma_p^{-1}\big(\mA\mC\mA^\top\big)^{1/2},
\\
\mJ=\sigma_p^{-1}\,\mC\mA^\top\big(\mA\mC\mA^\top\big)^{+1/2},
\\
\lambda\mH\mJ=\mA^\top(\mI_m-\mS),
\end{gathered}
\label{eq:recover}
\end{equation}
where $(\cdot)^{1/2}$ is the positive semidefinite square root and $(\cdot)^{+1/2}:=((\cdot)^{1/2})^{+}$. Hence, $\mC$ fixes $\lambda\mH\mP_{\mathcal T}$, where $\mathcal T=\Range(\mC)$. Conversely, for any symmetric $\mDelta\in\Rbb^{n\times n}$ with $\mDelta\mP_{\mathcal T}=\mathbf 0$ and $\mG+\lambda\mDelta\succ0$, replacing $R$ by $R+\tfrac12(\vx-\hat\vx_0)^\top\mDelta(\vx-\hat\vx_0)$ keeps $\hat\vx_0$ a strict local minimizer, and a solver that follows the minimizers through $\hat\vx_0$ has the same $\mJ$ and $\mC$.
\end{theorem}

Thus, by \Cref{thm:class}, random re-solves reveal the curvature of the regularization term on the subspace that the solver can reach, and by \emph{(R2)}, our fingerprint, which needs neither $\mA$ nor $\sigma_p$, depends on the regularizer only through this curvature. We prove \Cref{thm:class} and discuss its consequences in \Cref{app:proofs}, and verify it to machine precision on quadratic regularizers in \Cref{app:controlledgroup}. By \Cref{prop:access} in \Cref{app:certificates}, a plug-and-play or unrolled solver whose data steps use $\mA^\top\vb$ has the response of a variational solver whenever its response meets two rank conditions. Finally, we characterize in \Cref{prop:retain} in \Cref{app:retain} what the fingerprint keeps of the response. Two responses have the same fingerprint if and only if their band energies are proportional, and within a family of variational regularizers whose curvature depends analytically on its parameters, the pairs of members with equal fingerprints form a set of measure zero as soon as two members are separated.

\section{Experiments}
\label{sec:exp}

In this Section, we conduct extensive experiments on 9 inverse problems. By \Cref{sec:est,sec:ident}, band energies need neither retraining nor the forward operator, and for variational solvers, they depend on the prior only through its curvature on $\mathcal T$. We measure whether they separate priors that reconstruct alike. Our experiments seek to address the following questions:
\textbf{(Q1)} Does the fingerprint identify learned priors better than fingerprints that read the outputs?
\textbf{(Q2)} Does it transfer, without retraining, to \emph{external priors}, namely priors that played no role in its design?
\textbf{(Q3)} How does attribution change under errors in the forward operator and the perturbation law, and under a change of the regularization parameter?
We also show in \Cref{app:reliability} that the margin of the response over ModelDiff is at least 2.9 times larger on each other operator than at denoising, and that $\rho_k$ tracks the accuracy of each candidate prior.

\subsection{Experimental Setup}
\label{sec:setup}

\begin{table}[t]
\caption{\textbf{Reading the response improves on reading the outputs.} Top-1 accuracy (\%) among 9 learned priors on 9 inverse problems with at most 8 solver calls per test image (random guess baseline $\PoneChancePct\%$), with 95\% confidence intervals (CI). \oursbox{Blue} marks our fingerprint and \basebox{beige} the baselines. The highest in each block is in \textbf{bold}, the second \underline{underlined}. The lower block repeats the comparison with $30$ test images per prior and adds ProbeSpec with its published perturbation law, as detailed in \Cref{app:budgetmatched}.}
\label{tab:main}
\centering\footnotesize\setlength{\tabcolsep}{3pt}
\begin{tabular}{@{}lcc@{}}
\toprule
Method & Top-1 (\%) $\uparrow$ & 95\% CI \\
\midrule
\multicolumn{3}{@{}l}{\emph{6 test images per prior}} \\
\rowcolor{baserow} ModelDiff, Random Perturbations & $\gfMDisoPct$ & $\gfMDisoCIPct$ \\
\rowcolor{baserow} ModelDiff, Selected Perturbations & $\underline{\gfMDselPct}$ & $\gfMDselCIPct$ \\
\midrule
\rowcolor{oursrow} Response Fingerprint (Ours) & $\mathbf{\gfOursPct}$ & $\gfOursCIPct$ \\
\midrule
\multicolumn{3}{@{}l}{\emph{30 test images per prior}} \\
\rowcolor{baserow} ModelDiff, Random Perturbations & $15.5$ & $[13.9, 17.4]$ \\
\rowcolor{baserow} ModelDiff, Selected Perturbations & $14.9$ & $[13.8, 15.9]$ \\
\rowcolor{baserow} ProbeSpec, 5 Solver Calls & $\underline{23.3}$ & $[18.6, 30.0]$ \\
\midrule
\rowcolor{oursrow} Response Fingerprint (Ours) & $\mathbf{80.6}$ & $[71.3, 87.3]$ \\
\bottomrule
\end{tabular}
\end{table}
\textbf{Candidate priors.} Our \emph{internal set} contains the $K=9$ learned priors on which we develop and evaluate the fingerprint, listed in \Cref{tab:methods}: seven explicit learned regularizers, namely Fields of Experts \citep{roth2009fields}, adversarial regularizers \citep{lunz2018adversarial}, an input-convex regularizer \citep{amos2017input,mukherjee2021learned}, and a learned quadratic \citep{kunisch2013bilevel}, and two plug-and-play priors, a DnCNN \citep{zhang2017beyond,venkatakrishnan2013plug} and a gradient-step denoiser \citep{hurault2022gradient}, used in the solver as denoisers. We describe the external sets in \Cref{sec:q3}.

\Needspace{2\baselineskip}\textbf{Forward operators and data.} We consider 9 inverse problems, from denoising to problems where the measurement leaves much of the image open: denoising, Gaussian and motion deblurring, inpainting from $30\%$ of the pixels, $4\times$ super-resolution, Cartesian and radial MRI, and CT with 18 projection angles and with a limited angular range. Images are from CIFAR-10 \citep{krizhevsky2009learning}, MNIST \citep{lecun1998gradient}, OrganAMNIST \citep{medmnistv2}, STL-10 \citep{coates2011analysis}, and synthetic phantoms, at $64^2$ to $128^2$ pixels, as detailed in \Cref{app:imaging}.

\Needspace{2\baselineskip}\textbf{Baselines.} We focus on black-box attribution, which only runs the solver under test, and compare with three families of methods that need no access to its weights or gradients, each testing a different explanation of what attribution needs. \emph{(i)} \emph{Fingerprints that read the outputs} test whether the behavior of a model on shared inputs is enough: ModelDiff \citep{li2021modeldiff}, in its decision distance vector (DDV) variant, compares pairwise output distances at shared perturbations, SAC \citep{guan2022sac} correlates outputs on common inputs, and ProbeSpec \citep{lou2026probespec} pools the output spectrum at increasing perturbation levels. \emph{(ii)} \emph{Statistics of the same re-solves} test whether any summary of the cloud suffices: a Gaussian likelihood, a log-Euclidean distance \citep{arsigny2007geometric}, the maximum mean discrepancy \citep{gretton2012kernel}, a convolutional neural network (CNN) classifier, a low-rank covariance, and the total response $\mathrm{tr}\,\mC$. \emph{(iii)} The \emph{optimality certificate} of \Cref{eq:opt} tests whether knowing the operator and $\lambda$ suffices. Two further summaries isolate what our fingerprint uses: a random-basis covariance, which pools along random directions, not frequency bands, and the mean of the re-solves.

\Needspace{2\baselineskip}\textbf{Protocol.} Reference and test clouds use disjoint images and fixed pretrained weights, each with $N=8$ re-solves unless stated otherwise. We report top-1 accuracy under \Cref{eq:attribution}, or with the standardized distance of \Cref{sec:attribution} where stated, with balanced test sets and a random guess baseline of $100\%/K$. Every method reads the same clouds, or the same number of solver calls if it selects its perturbations, and uses the distance rule of its authors. Confidence intervals resample operators or test images, as detailed in \Cref{app:bootstrap}.

\subsection{The Fingerprint Identifies Learned Priors (Q1)}
\label{sec:q2}

\begin{table}[t]
\caption{\textbf{The frequency content of the response separates the priors.} Summaries of the same re-solves ($\nladder$ configurations, $N=64$), marked as in \Cref{tab:main}, with the first two rows in \ctrlbox{pink}.}
\label{tab:reductions}
\centering\footnotesize\setlength{\tabcolsep}{2pt}
\begin{tabular}{@{}lc@{}}
\toprule
Summary of the Re-solves & Top-1 (\%) $\uparrow$ \\
\midrule
\rowcolor{ctrlrow} Random-Basis Covariance & $\ladrandomPct$ \\
\rowcolor{ctrlrow} Mean of the Re-solves & $\ladmeanPct$ \\
\rowcolor{baserow} Optimality Certificate & $\ladcertPct$ \\
\rowcolor{baserow} CNN Classifier per Re-solve & $\ladblindPct$ \\
\rowcolor{baserow} Low-Rank Covariance & $\ladscaleshapePct$ \\
\rowcolor{baserow} Total Response $\mathrm{tr}\,\mC$ & $\underline{\besttracePct}$ \\
\midrule
\rowcolor{oursrow} Response Fingerprint (Ours) & $\mathbf{\ladshapePct}$ \\
\bottomrule
\end{tabular}
\end{table}

\begin{table*}[t]
\caption{\textbf{The fingerprint transfers to external priors, without retraining.} Each row is a separate set of external priors: the learned regularizers of \citet{hertrich2026learnedregularizers} and the MRI networks of \citet{yiasemis2022direct}. AUC is the area under the ROC curve for verifying a claimed candidate prior, averaged over candidate priors. \oursbox{Blue} marks our fingerprint, and \Cref{sec:attribution} defines both distances.}
\label{tab:external}
\begin{center}\footnotesize
\setlength{\tabcolsep}{2.5pt}
\begin{tabular}{@{}llcccccccc@{}}
\toprule
& & & & \multicolumn{3}{c}{Euclidean} & \multicolumn{3}{c}{Standardized} \\
\cmidrule(lr){5-7}\cmidrule(l){8-10}
Set & Forward Operator & $K$ & \makecell{Random\\Guess (\%)} & \makecell{Top-1\\(\%) $\uparrow$} & \makecell{95\%\\CI} & AUC $\uparrow$ & \makecell{Top-1\\(\%) $\uparrow$} & \makecell{95\%\\CI} & AUC $\uparrow$ \\
\midrule
Learned regularizers & denoising, $\mA=\mI$ & $\PthreeK$ & $\PthreeChancePct$ & \cellcolor{oursrow}$\PthreeTopOnePct$ & \cellcolor{oursrow}$\PthreeTopOneCIPct$ & \cellcolor{oursrow}$\PthreeAuc$ & \cellcolor{oursrow}$88.4$ & \cellcolor{oursrow}$[81.2, 94.6]$ & \cellcolor{oursrow}$0.987$ \\
Learned regularizers & 60-angle CT, $m/n{=}\PthreeCTRatio$ & $\PthreeCTK$ & $\PthreeCTChancePct$ & \cellcolor{oursrow}$\PthreeCTTopOnePct$ & \cellcolor{oursrow}$\PthreeCTTopOneCIPct$ & \cellcolor{oursrow}$\PthreeCTAuc$ & \cellcolor{oursrow}$82.1$ & \cellcolor{oursrow}$[76.8, 87.5]$ & \cellcolor{oursrow}$0.986$ \\
MRI networks & real measurements, $5\times$ undersampled & $\PfourModels$ & $\PfourChancePct$ & \cellcolor{oursrow}$\PfourTopOnePct$ & \cellcolor{oursrow}$\PfourTopOneCIPct$ & \cellcolor{oursrow}$\PfourAuc$ & \cellcolor{oursrow}$82.3$ & \cellcolor{oursrow}$[75.9, 87.5]$ & \cellcolor{oursrow}$0.981$ \\
\bottomrule
\end{tabular}
\end{center}
\end{table*}
\textbf{Reading the response improves on reading the outputs.} As we show in \Cref{tab:main}, with 8 solver calls per test image, our fingerprint attributes the 9 learned priors with an accuracy of $\gfOursPct\%$, more than four times the $\gfMDselPct\%$ of ModelDiff with selected perturbations and the $\gfMDisoPct\%$ with random ones. This advantage is consistent across inverse problems. The mean paired improvement is $\rbDeltaOursMDselPct\%$, and it is positive on all 9 operators, as shown in \Cref{app:budgetmatched}. With $30$ test images per prior, our fingerprint attributes at $80.6\%$, more than three times the $23.3\%$ of ProbeSpec with $5$ solver calls. In addition, our fingerprint improves from $\igCnOursEPct\%$ at $N=8$ to $\igCnOursSfPct\%$ at $N=64$, whereas ModelDiff, SAC, statistical distances between clouds, and ProbeSpec stay at or below $\igCnStatMaxSfPct\%$, as reported in \Cref{tab:sameclouds,tab:intadd}. The separation therefore lies in how the reconstruction moves, rather than in the reconstruction itself.

\Needspace{2\baselineskip}\textbf{The fingerprint is stable across its design choices.} As we show in \Cref{app:sweeps}, the accuracy stays between $88.8\%$ and $90.2\%$ from 4 to 24 bands over $\bandn$ configurations, and as we report in \Cref{tab:rotated}, when the acquisition of three inverse problems is rotated by $90^\circ$ at test time, the radial bands attribute at $76.2\%$, whereas partitions that resolve direction decrease to at most $55.9\%$.

\Needspace{2\baselineskip}\textbf{The frequency of the response separates the priors.} To understand which part of the response the fingerprint relies on, we compare it with other summaries of the same re-solves. As we show in \Cref{tab:reductions}, the band energies, which resolve the response in frequency, reach a top-1 accuracy of $\ladshapePct\%$, compared with $\besttracePct\%$ for the total response $\mathrm{tr}\,\mC$, its sum over all frequencies. In contrast, the random-basis covariance reaches $\ladrandomPct\%$, close to the random guess baseline of $\PoneChancePct\%$, and the mean of the re-solves, which carries the reconstruction but not the response, reaches $\ladmeanPct\%$. The priors are thus separated by the frequency structure of the response. In a set of 13 priors that adds four priors introduced after 2022 to the internal set, the fingerprint also separates the convex ridge regularizer CRR \citep{goujon2023crr} from its weakly convex counterpart WCRR \citep{goujon2024wcrr}. CRR is classified as WCRR on $\reccrrtowcrr\%$ of the test images, and WCRR as CRR on $\recwcrrtocrr\%$, as detailed in \Cref{app:curvature}.

\Needspace{2\baselineskip}\textbf{Priors that reconstruct alike respond differently.} As we illustrate in \Cref{fig:visual} in \Cref{app:qual}, four of the 9 learned priors of \Cref{tab:methods} reconstruct three measurements with mean PSNRs within $4.0$\,dB of each other, while their responses to the same random perturbations differ visibly in spatial structure, and their fingerprints form distinct curves across the radial bands.

\subsection{The Fingerprint Transfers to External Priors (Q2)}
\label{sec:q3}

\Needspace{2\baselineskip}\textbf{External sets.} We use three \emph{external sets} of learned priors, each with publicly available trained weights and without retraining. The first two consist of the learned regularizers of the comparative study of \citet{hertrich2026learnedregularizers}. On denoising, this set contains CRR \citep{goujon2023crr}, WCRR \citep{goujon2024wcrr}, ICNN \citep{mukherjee2021learned}, TDV \citep{kobler2020total}, NETT \citep{li2020nett}, PatchNR \citep{altekruger2023patchnr}, and LPN \citep{fang2024lpn}, and on 60-angle CT, EPLL \citep{zoran2011learning} replaces LPN. The third consists of ten pretrained MRI reconstruction networks \citep{yiasemis2022direct}, which we apply to real MRI measurements from Calgary-Campinas \citep{souza2018calgary}, as detailed in \Cref{app:extreg,app:indomain}.

\Needspace{2\baselineskip}\textbf{Attribution transfers without retraining.} As we report in \Cref{tab:external}, the standardized fingerprint attributes the three external sets at $88.4\%$, $82.1\%$, and $82.3\%$, compared with random guess baselines of $\PthreeChancePct\%$, $\PthreeCTChancePct\%$, and $\PfourChancePct\%$, and verifies a claimed candidate prior with AUCs of $0.987$, $0.986$, and $0.981$. With the Euclidean distance, it attributes them at $\PthreeTopOnePct\%$, $\PthreeCTTopOnePct\%$, and $\PfourTopOnePct\%$, with AUCs of $\PthreeAuc$, $\PthreeCTAuc$, and $\PfourAuc$. In \Cref{app:extstd}, we also attribute them with larger test sets and from several images of the same solver.

\subsection{Attribution under Misspecification (Q3)}
\label{sec:q4}

\newcommand{\ivpanel}[2]{\begin{minipage}[t]{0.325\textwidth}\centering
\includegraphics[width=\linewidth]{#1}\\[-1pt]{\footnotesize #2}\end{minipage}}

The forward operator $\mA$, the law of the perturbations $\vxi$, and the regularization parameter $\lambda$ may be misspecified. To understand how a mismatch in each of them affects attribution, we vary them one at a time, as shown in \Cref{fig:robust} in \Cref{app:robust}. \emph{(i) Forward operator.} As we show in \Cref{fig:robust}(a), our fingerprint stays at $\misopcovPct\%$ under every tested error in the operator used for attribution, because $\mC$ is computed from the re-solves, whereas the optimality certificate, which evaluates \Cref{eq:opt} with this operator, decreases from $\misopcertPct\%$ to $\misopcertworstPct\%$. \emph{(ii) Perturbation law.} To first order, the law of the perturbations enters the response only through its covariance, because the re-solves move by $\mJ\vxi$. As we show in \Cref{fig:robust}(b), with Gaussian references, test clouds with Rademacher perturbations, which have the same covariance, are attributed at $\PtwoRadPct\%$ with $N=64$, close to the $\PtwoRadSamePct\%$ with Rademacher references, and colored perturbations behave in the same way. \emph{(iii) Regularization parameter.} Because $\lambda$ can weight the bands differently, as \Cref{eq:filterfactor} shows, a mismatched $\lambda$ moves the fingerprint gradually. As we show in \Cref{fig:robust}(c), over a $16$-fold range of $\lambda$, our fingerprint attributes more accurately than the certificate and the total response at every strength, and with references at several strengths, it attributes the prior at $81.0\%$ to $85.0\%$ with $N=64$, as we report in \Cref{app:intadd}.

\textbf{The prior and the solver configuration.} When the configuration or the regularization strength of the solver under test is not among those of the references, our fingerprint, standardized by the covariance of the reference fingerprints, attributes the prior at $75.5\%$ to $82.9\%$, whereas the total response $\mathrm{tr}\,\mC$ decreases to between $36.7\%$ and $53.4\%$, as we report in \Cref{tab:shift} in \Cref{app:intadd}. When the candidate priors are matched in total response through the perturbation level, our fingerprint attributes at $86.0\%$ with $N=64$, compared with $31.1\%$ for the total response, and is ahead on each of the $9$ inverse problems, as we report in \Cref{tab:trmatch,tab:trmatchper}.

\FloatBarrier
\section{Conclusion}
\label{sec:conclusion}

In this paper, we asked what the behavior of a solver reveals about its learned prior beyond the reconstruction, and when it is enough to distinguish two priors. We proved that, for variational solvers, the first-order covariance of re-solves determines the Jacobian in closed form, given the operator and the perturbation level, and with it the curvature of the regularization term on the subspace that the solver can reach. Built on this result, the response fingerprint reads the noise power spectrum of re-solves, applies to any differentiable solver, and needs no training. It improves on fingerprints that read the outputs, transfers without retraining to external priors, needs no forward operator, and is robust to the perturbation law. Two priors are distinguishable when their fingerprints differ by more than their scatter, which a label-free reliability indicator measures. A learned prior leaves its fingerprint in the response of its solver, making the response a diagnostic for verifying and comparing learned imaging solvers.

\clearpage
\section*{AI Disclosure Statement}
We used AI tools to improve the writing and clarity of this paper, and we have reviewed all of their outputs.

\section*{Impact Statement}
This paper presents a method that identifies which learned prior an imaging solver uses from the behavior of the solver. Attribution can support the verification and comparison of learned reconstructions in medical and scientific imaging, for example to check that a deployed system runs the version of a learned reconstruction that was validated. We treat attribution from random re-solves as a diagnostic tool rather than a cryptographic guarantee, because candidate priors optimized to imitate one another are outside the scope of this work. The fingerprint compares responses and recovers no weights, and attribution requires repeated queries of the same measurement under small perturbations. We discuss this dual use and its mitigations in \Cref{app:extstd}. The medical imaging data are public datasets used under the terms of their providers, as detailed in \Cref{app:repro}.

\bibliography{refs}
\bibliographystyle{icml2027}

\clearpage
\appendix
\onecolumn
\section*{Appendix outline}
\label{app:outline}
\begin{center}\footnotesize
\begin{tabular}{@{}p{0.40\linewidth}p{0.52\linewidth}@{}}
\toprule
Main-text item & Details in the appendix \\
\midrule
Related work, \Cref{sec:related} & identifying an objective from its solver and model fingerprinting in \Cref{app:related} \\
\Cref{thm:class}, \Cref{eq:bandeffrank}, and the characterization for general differentiable solvers in \Cref{sec:ident} & proof of \Cref{thm:class}, \Cref{prop:access}, and \Cref{prop:bandenergy} in \Cref{app:theory}; closed-form validation on quadratic regularizers, \Cref{fig:theorycheck}, in \Cref{app:controlledgroup}; what the fingerprint keeps, \Cref{prop:retain} in \Cref{app:retain} \\
Method of \Cref{sec:est} & \Cref{alg:fingerprint} in \Cref{app:algorithm}; hyperparameters \Cref{app:fphyper}; protocol of \Cref{fig:teaser} and fingerprints of its two solvers, \Cref{fig:teaserbands}, in \Cref{app:teaserprotocol}; filter factors of \Cref{ex:filter} in \Cref{app:filterfactor} \\
Q1 attribution of learned priors, \Cref{sec:q2} & experimental settings \Cref{app:settings}; candidate priors \Cref{tab:methods}; selected perturbations and per operator \Cref{app:budgetmatched}; baselines on the same clouds \Cref{app:extfp}; all summaries of the response \Cref{app:ladder}; CRR and WCRR \Cref{app:curvature}; partitions, bands, and perturbation level \Cref{app:partition,app:sweeps}; protocol of \Cref{fig:visual} \Cref{app:qual}; further baselines and the ablation from ProbeSpec \Cref{app:intadd} \\
Q2 external priors, \Cref{sec:q3} & \Cref{app:externalgroup}, including solver noise and \Cref{ass:local} \Cref{app:a1acc} and the CT pair \Cref{app:ctpair}; standardization, larger test sets, several images, and scenarios \Cref{app:extstd} \\
Q3 misspecification of the operator, the perturbation law, and $\lambda$, \Cref{sec:q4} & \Cref{fig:robust} and its protocol \Cref{app:ivprotocol}; perturbation law \Cref{app:probetransfer}; operator error \Cref{app:misop}; $\lambda$ \Cref{app:lammis}; solver configurations and candidates matched in total response \Cref{app:intadd} \\
Reliability of attribution, \Cref{sec:attribution} & \Cref{app:reliability}; invisible fraction \Cref{app:quan}; accuracy and identifiability \Cref{app:tension}; indicator per set \Cref{app:extreg}; confidence of a single attribution and priors outside the candidate set \Cref{app:extstd} \\
\bottomrule
\end{tabular}
\end{center}

\FloatBarrier
\section{Proofs and supporting results}
\label{app:theory}

In this Section, we prove \Cref{thm:class}, characterize which solvers have the response of a variational solver, and show that band energies are estimable from a few re-solves.

\textbf{Notation.}\label{app:notation} Throughout, we use $\mathrm{tr}(\cdot)$ for the trace, $\|\cdot\|_2$ for the Euclidean norm of a vector and the spectral norm of a matrix, $\Range(\cdot)$ and $\Null(\cdot)$ for the range and the null space of a matrix, $(\cdot)^\top$ and $(\cdot)^{\mathsf H}$ for the transpose and the conjugate transpose, $\mX^{+}$ for the Moore--Penrose pseudoinverse, $\mX\succeq0$ and $\mX\succ0$ for a positive semidefinite and a positive definite symmetric matrix, $\mathrm{diag}(\vv)$ for the diagonal matrix with diagonal $\vv$, $\nabla$ and $\nabla^2$ for the gradient and the Hessian, $C^k$ for $k$ times continuously differentiable maps, $\mathcal N(\boldsymbol\mu,\boldsymbol\Sigma)$ for the Gaussian distribution with mean $\boldsymbol\mu$ and covariance $\boldsymbol\Sigma$, $\E$ and $\mathrm{Cov}$ for the expectation and the covariance over random perturbations, and $O(\cdot)$ and $o(\cdot)$ for the usual asymptotic notation, namely $g=O(t)$ if $|g|/t$ stays bounded and $g=o(t)$ if $|g|/t\to0$ as $t\to0$. In the appendix, we also use $\mP_{\mathcal V}$ for the orthogonal projector onto a subspace $\mathcal V$, $\mathcal V^\perp$ for its orthogonal complement, and $\|\cdot\|_F$ for the Frobenius norm.

\subsection{Proof of \Cref{thm:class}}
\label{app:proofs}

\textbf{Denoising.} For denoising, where $\mA=\mI$, the rotation ambiguity of \Cref{sec:ident} disappears, because the Jacobian $(\mI+\lambda\mH)^{-1}$ is a symmetric positive definite smoother matrix \citep{buja1989linear}, and therefore the unique positive definite square root of $\mC/\sigma_p^2$ \citep{horn2012matrix}. For a general operator, $\mJ$ is rectangular, and this argument does not apply directly.

\textbf{Recovery of the Jacobian.} Because $\mS=\mA\mG^{-1}\mA^\top$ is symmetric, $\mA\mC\mA^\top=\sigma_p^2(\mA\mJ)(\mA\mJ)^\top=\sigma_p^2\mS^2$. As $\mS\succeq0$ and the positive semidefinite square root is unique \citep{horn2012matrix}, $\mS=\sigma_p^{-1}(\mA\mC\mA^\top)^{1/2}$. Next, $\mC\mA^\top=\sigma_p^2\mJ(\mA\mJ)^\top=\sigma_p^2\mJ\mS$. Because $\mS\mS^{+}$ is the orthogonal projector onto $\Range(\mS)=\Range(\mA)$ and $\mJ=\mG^{-1}\mA^\top$ vanishes on its complement $\Null(\mA^\top)$, we obtain $\mC\mA^\top\mS^{+}=\sigma_p^2\mJ$, and substituting $\mS^{+}=\sigma_p(\mA\mC\mA^\top)^{+1/2}$ gives the formula for $\mJ$.

\textbf{Curvature on $\mathcal T$.} Substituting $\mG=\mA^\top\mA+\lambda\mH$ into $\mG\mJ=\mA^\top$ gives $\lambda\mH\mJ=\mA^\top-\mA^\top\mA\mJ=\mA^\top(\mI_m-\mS)$. Because $\Range(\mJ)=\mathcal T$, this identity fixes $\lambda\mH\mP_{\mathcal T}$. For the converse, replace $R$ by $R'=R+\tfrac12(\vx-\hat\vx_0)^\top\mDelta(\vx-\hat\vx_0)$. The gradient of the added term vanishes at $\hat\vx_0$. Hence, $\hat\vx_0$ still satisfies \Cref{eq:opt} at $\vb_0$, and the new system matrix $\mG'=\mG+\lambda\mDelta\succ0$ keeps it a strict local minimizer. By the implicit function theorem, a solver that follows the minimizers through $\hat\vx_0$ is then differentiable at $\vb_0$ with Jacobian $\mG'^{-1}\mA^\top$. In addition, $\mG'\mJ=\mG\mJ+\lambda\mDelta\mJ=\mA^\top$ because $\mDelta\mJ=\mathbf 0$. Hence, this solver has the Jacobian $\mJ$ and the response $\mC$. \hfill$\square$

\textbf{The response in $\Null(\mA)$.}\label{app:nullspace} The data fit contributes $\mA^\top\mA$ to $\mG$ and the prior contributes $\lambda\mH$. On $\Null(\mA)$, where $\mA^\top\mA$ vanishes, $\lambda\mH$ is the only contribution to $\mG$. Hence, the part of the response in $\Null(\mA)$ is obtained from its part in $\Range(\mA^\top)$ through a map that depends only on the curvature. For the quadratic regularizer of \Cref{ex:filter}, whose Hessian is $\mH=\mM$, this part vanishes, and the prior is read at the frequencies that the operator attenuates, where $\lambda h(\omega)$ dominates $|a(\omega)|^2$.

\textbf{Known operator and perturbation level.} \Cref{thm:class} describes the first-order response with known $\mA$ and $\sigma_p$. Our fingerprint, computed without $\mA$ and invariant to $\sigma_p$, needs neither, and we measure in \Cref{sec:exp} how well it separates priors.

\textbf{Priors that agree on $\mathcal T$ have the same response.}\label{app:samecurv} Two priors with the same reconstruction $\hat\vx_0$, both satisfying \Cref{ass:local}, whose curvatures $\lambda\mH$ agree on $\mathcal T$ have the same response, whereas priors whose curvatures differ on $\mathcal T$, such as CRR and WCRR in \Cref{sec:q2}, respond differently. Finally, a $C^1$ solver has the response of a variational solver if and only if its response has rank $r$ and $\mA$ is injective on its range, as \Cref{prop:access} in \Cref{app:certificates} shows, and its fingerprint is then that of a variational solver.

\textbf{Random and chosen perturbations.} For a variational solver with known $\mA$ and $\sigma_p$, $\mC$ determines $\mJ$. Hence, in the population limit, random perturbations identify as much of the prior as perturbations along directions that we choose, which measure $\mJ$ one direction at a time.

\textbf{Colored perturbations.} For perturbations $\mathcal N(\mathbf 0,\sigma_p^2\mSigma)$ with $\mSigma\succ0$, the response is $\sigma_p^2\bar\mJ\bar\mJ^\top$ with $\bar\mJ=\mJ\mSigma^{1/2}=\mG^{-1}\bar\mA^\top$ and $\bar\mA=\mSigma^{1/2}\mA$. The recovery argument uses only that $\bar\mA\bar\mJ$ is symmetric positive semidefinite with range $\Range(\bar\mA)$ and that $\bar\mJ$ vanishes on $\Null(\bar\mA^\top)$. Hence, it applies to $\bar\mA$ and returns $\mJ=\bar\mJ\mSigma^{-1/2}$.

\subsection{Differentiable solvers with the response of a variational solver}
\label{app:certificates}

Plug-and-play and unrolled solvers need not minimize an objective of the form of \Cref{eq:var}. We now characterize in \Cref{prop:access} when a plug-and-play or unrolled solver has the response of some variational solver, in which case its fingerprint is the fingerprint of the regularizer with the same response. Unlike the characterization of proximity operators \citep{gribonval2020prox}, which requires a symmetric Jacobian, \Cref{prop:access} matches only the response and needs no symmetry.

\begin{proposition}[Response of a differentiable solver, cf.\ \citealp{buja1989linear} for $\mA=\mI$]
\label{prop:access}
Let $\hat\vx(\cdot)$ be a $C^1$ solver with response $\mC=\sigma_p^2\mJ\mJ^\top$ at $\vb_0$. Some regularizer that satisfies \Cref{ass:local} yields a variational solver with the same reconstruction and the same response at $\vb_0$ if and only if $\mC$ has rank $r$ and $\mA$ is injective on $\Range(\mC)$.
\end{proposition}

\begin{proof}
Let $\mJ^\ast=\sigma_p^{-1}\mC\mA^\top(\mA\mC\mA^\top)^{+1/2}$, the formula of \Cref{eq:recover}. Because $\mA\mC\mA^\top$ has rank $r$, $\mS^\ast=\mA\mJ^\ast=\sigma_p^{-1}(\mA\mC\mA^\top)^{1/2}$ is symmetric and positive definite on $\Range(\mA)$, and $\Null(\mJ^\ast)=\Null(\mA^\top)$. Because $\mA$ is injective on $\Range(\mC)$, $\mC^{1/2}\mA^\top(\mA\mC\mA^\top)^{+}\mA\mC^{1/2}$ is the orthogonal projector onto $\Range(\mC^{1/2})$, which gives $\sigma_p^2\mJ^\ast\mJ^{\ast\top}=\mC$. We now build $\mG\succ0$ with $\mG\mJ^\ast=\mA^\top$. On $\mathcal T^\ast=\Range(\mJ^\ast)$, set $\mG\mJ^\ast\vw=\mA^\top\vw$. This is well defined because $\Null(\mJ^\ast)=\Null(\mA^\top)$, symmetric because $\langle\mG\mJ^\ast\vw,\mJ^\ast\vw'\rangle=\vw^\top\mS^\ast\vw'$ for all $\vw,\vw'\in\Rbb^m$, and positive because $\mS^\ast$ is positive definite on $\Range(\mA)$. This defines the columns of $\mG$ on $\mathcal T^\ast$, symmetry fixes the block that maps $(\mathcal T^\ast)^\perp$ into $\mathcal T^\ast$, and setting the block on $(\mathcal T^\ast)^\perp$ to a large multiple of the identity makes $\mG\succ0$ by the Schur complement. The quadratic regularizer with Hessian $\lambda^{-1}(\mG-\mA^\top\mA)$ and a linear term that makes $\hat\vx(\vb_0)$ stationary at $\vb_0$ then satisfies \Cref{ass:local}, because its solver is affine in $\vb$, and this solver has the Jacobian $\mG^{-1}\mA^\top=\mJ^\ast$ and the response $\mC$. Conversely, every variational solver satisfies both conditions, because $\Range(\mC)=\Range(\mJ)=\mG^{-1}\Range(\mA^\top)$ has dimension $r$, and $\mA\mG^{-1}\mA^\top\vw=\mathbf 0$ implies $\mA^\top\vw=\mathbf 0$.
\end{proof}

Both conditions hold for every variational solver, and for generic $C^1$ solvers whenever $\mA$ has full row rank or is injective.

For a fixed-depth unrolled network, $\mJ$ exists and the response is estimated as before, but a truncated iteration need not make $\mJ$ the inverse of a curvature operator. \Cref{ass:local} therefore governs the reading of the fingerprint as curvature and not its existence, which is why we report the unrolled networks of \Cref{app:indomain} as attribution results.

\subsection{Band energies}
\label{app:bandtheory}

We now show in \Cref{prop:bandenergy} that the moments of the band-energy estimate in \Cref{eq:bandeffrank} hold for any bands and responses, and that the centered log energies do not depend on the response scale.

\begin{proposition}[Band-energy estimability, based on \citealp{mathai1992quadratic}]
\label{prop:bandenergy}
Let $\vz_1,\dots,\vz_N\in\Rbb^n$ be i.i.d.\ draws from $\mathcal N(\mathbf 0,\mC)$
and let $\{\mP_b\}_{b=1}^B\subset\Rbb^{n\times n}$ be orthogonal projectors onto $B$ mutually orthogonal bands. For $\hat e_b=N^{-1}\sum_i\|\mP_b\vz_i\|_2^2$ and $e_b=\mathrm{tr}(\mP_b\mC)$, the moments of \Cref{eq:bandeffrank} hold. For deviations from the sample mean $\bar\vz$, the estimate $\hat e_b=(N-1)^{-1}\sum_i\|\mP_b(\vz_i-\bar\vz)\|_2^2$ satisfies them with $N-1$ in place of $N$. Centered log energies are invariant to $\mC\mapsto\alpha\mC$, $\alpha>0$.
\end{proposition}

\begin{proof}
For $\vz\sim\mathcal N(\mathbf 0,\mC)$, the quadratic form $\vz^\top\mP_b\vz$ has mean $\mathrm{tr}(\mP_b\mC)=e_b$ and variance $2\,\mathrm{tr}[(\mP_b\mC)^2]$ \citep{mathai1992quadratic}. Averaging $N$ independent draws keeps the mean and divides the variance by $N$, which gives $\mathrm{sd}(\hat e_b)^2=2\,\mathrm{tr}[(\mP_b\mC)^2]/N=2e_b^2/(Nr_{\mathrm{eff},b})$, which is \Cref{eq:bandeffrank}. For the centered estimate, an orthogonal (Helmert) transformation of the $N$ draws maps $\sum_i(\vz_i-\bar\vz)(\vz_i-\bar\vz)^\top$ to $\sum_{j=1}^{N-1}\vw_j\vw_j^\top$ with $\vw_j$ i.i.d.\ $\mathcal N(\mathbf 0,\mC)$. Hence, the same argument applies to $N-1$ draws. Replacing $\mC$ by $\alpha\mC$ multiplies every band energy by $\alpha$, and
\begin{equation}
\log(\alpha e_b)-\frac1B\sum_{q=1}^B\log(\alpha e_q)=\log e_b-\frac1B\sum_{q=1}^B\log e_q.
\label{eq:bandscale}
\end{equation}
\end{proof}

\textbf{Filter factors.}\label{app:filterfactor} In \Cref{ex:filter}, the response spectrum of \Cref{eq:filterfactor} can be written as $c(\omega)=\sigma_p^2f(\omega)^2/|a(\omega)|^2$, where, for $a(\omega)\neq0$, $f(\omega)=|a(\omega)|^2/(|a(\omega)|^2+\lambda h(\omega))$ is the \emph{filter factor} of regularization theory \citep{hansen1998rank,engl1996regularization}.

\textbf{The fingerprint satisfies the three requirements.}\label{app:fpprops} \emph{(R1)} By \Cref{prop:bandenergy}, each band energy is estimated with relative error $\sqrt{2/((N-1)r_{\mathrm{eff},b})}$ from centered deviations, and the radial bands of \Cref{eq:radialbands} pool many response directions. Hence, the fingerprint is estimable from $N\ll n$ re-solves. \emph{(R2)} The population fingerprint, computed from the band energies $e_b$, is a function of $\mC$ and not of $\hat\vx_0$, and by \Cref{thm:class} a change of the curvature outside $\mathcal T$ leaves $\mC$ unchanged. Hence, the fingerprint depends on the regularizer only through its curvature on $\mathcal T$. \emph{(R3)} By \Cref{eq:bandscale}, the fingerprint is invariant to the scale of $\mC$, and hence to the factor $\sigma_p^2$ of \Cref{eq:cov}. In contrast, the regularization strength $\lambda$ can change the fingerprint, because it can enter the bands differently, as \Cref{eq:filterfactor} shows, and we measure this dependence in \Cref{sec:q4}.

\FloatBarrier
\section{Closed-form validation on quadratic regularizers}
\label{app:controlledgroup}
\label{app:controlled}

\begin{figure}[t]
\begin{center}
\figpanel{0.343}{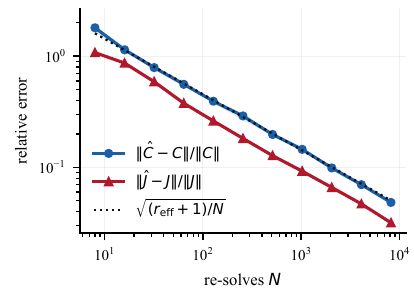}{(a) recovery error}\hfill
\figpanel{0.267}{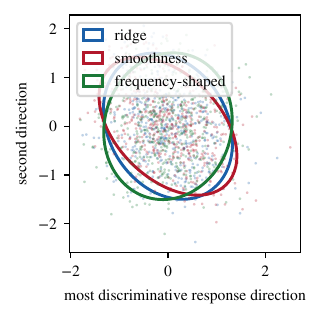}{(b) draws of the response}\hfill
\figpanel{0.350}{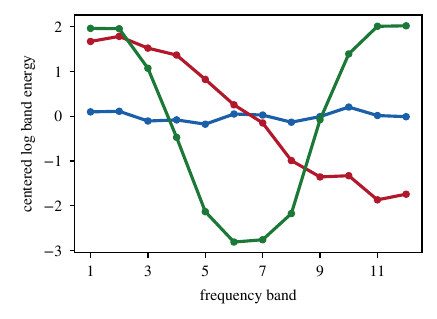}{(c) band energies}
\end{center}
\caption{\textbf{On quadratic regularizers, random re-solves recover the response at the rate of the sample covariance, and band energies separate priors whose draws overlap.} \textbf{(a)} Relative Frobenius error of the sampled covariance and of the Jacobian from \Cref{thm:class}, median of $7$ runs. The dotted line is the rate $\sqrt{(r_{\mathrm{eff}}+1)/N}$. \textbf{(b)} Exact draws from three quadratic regularizers, in the two leading directions of the differences between their covariances. \textbf{(c)} Their centered log band energies.}
\label{fig:theorycheck}
\end{figure}

In this Section, we illustrate \Cref{thm:class} on quadratic regularizers, for which the solver is linear and every quantity of \Cref{thm:class} is available in closed form. Across $5$ operators, which include $r=m$ and $r<m$, graded spectra, and a singular $\mA\mC\mA^\top$, and under two perturbation laws, \Cref{eq:recover} recovers the Jacobian and the response with a relative error of at most $2.5\times10^{-14}$. A change of the curvature outside $\mathcal T$ moves the response by at most $4.2\times10^{-14}$, whereas a change inside $\mathcal T$ moves it by more than $10^{-6}$, as \Cref{thm:class} states. With a sampled instead of an exact response, the error follows the rate $\sqrt{(r_{\mathrm{eff}}+1)/N}$ of the sample covariance, with $r_{\mathrm{eff}}=\mathrm{tr}(\mC)^2/\mathrm{tr}(\mC^2)=19.7$, and, for this well-conditioned operator, recovering $\mJ$ adds no error beyond it, as shown in \Cref{fig:theorycheck}(a). As we show in \Cref{fig:theorycheck}(b,c), band energies also separate three quadratic priors whose draws overlap.

\textbf{Protocol of \Cref{fig:theorycheck}(b,c).} The three regularizers are quadratic,
$R_\mM(\vx)=\tfrac12\vx^\top\mM\vx$ on a one-dimensional signal with $n=64$, with
$\lambda$ absorbed into $\mM$: ridge $\mM=0.40\,\mI$, smoothness
$\mM=0.05\,\mL_2^2+0.02\,\mI$ with $\mL_2$ the second-difference matrix, and a
frequency-shaped prior $\mM=\mF^{\mathsf H}\mathrm{diag}\big(w(\nu)\big)\mF$ in the unitary
Fourier basis $\mF$, with the mid-band weight $w(\nu)=0.02+2\exp\!\big(-((|\nu|-0.25)/0.08)^2\big)$ of the normalized frequency $\nu$. The operator is a
Gaussian random matrix $\mA\in\Rbb^{32\times64}$ and $\sigma_p=0.35$. Each cloud holds
$N=500$ exact draws from $\mC=\sigma_p^2\mJ\mJ^\top$. The
two-dimensional view is spanned by the two leading eigenvectors of
$\sum_k(\mC_k-\bar\mC)^2$, with $\bar\mC$ the mean of the three covariances, after each
cloud is scaled to unit root-mean-square norm. Panel (c) reads the same draws
as centered log energies in $12$ equal-width bands of $|\nu|$.

\FloatBarrier
\section{Experimental details}
\label{app:imaging}

In this Section, we provide a detailed description of the attribution algorithm, the experimental settings, the candidate priors, and the baselines.

\textbf{The attribution algorithm.}\label{app:algorithm} We summarize the attribution method of \Cref{sec:est} in \Cref{alg:fingerprint}.
\begin{figure}[t]
\refstepcounter{algo}\label{alg:fingerprint}
\begin{tcolorbox}[colback=white,colframe=oursedge,boxrule=0.6pt,arc=2pt,left=6pt,right=6pt,top=3pt,bottom=3pt]
\small\textbf{Algorithm \thealgo: Attribution by the response fingerprint.}\\[2pt]
\textbf{Input:} solver $\hat\vx(\cdot)$, measurement $\vb_0\in\Rbb^m$, perturbation level $\sigma_p$, number of re-solves $N$, band projectors $\mP_1,\dots,\mP_B$ of \Cref{eq:radialbands}, reference centroids $\boldsymbol\mu_1,\dots,\boldsymbol\mu_K$.\\[1pt]
\textbf{Output:} attributed candidate prior $\hat k$.
\begin{enumerate}[leftmargin=1.6em,itemsep=0pt,topsep=2pt,parsep=0pt,label=\arabic*:]
\item For $i=1,\dots,N$, draw $\vxi_i\sim\mathcal N(\mathbf 0,\sigma_p^2\mI_m)$ and solve $\vx_i=\hat\vx(\vb_0+\vxi_i)$. \hfill $\triangleright$ $N$ calls to the solver
\item Compute the mean $\bar\vx=N^{-1}\sum_i\vx_i$ and the deviations $\vz_i=\vx_i-\bar\vx$.
\item For $b=1,\dots,B$, compute $\hat e_b=(N-1)^{-1}\sum_i\|\mP_b\vz_i\|_2^2$. \hfill $\triangleright$ one 2D FFT per re-solve
\item Compute the fingerprint $\phi_b=\log\hat e_b-B^{-1}\sum_{q}\log\hat e_q$ of \Cref{eq:radialfingerprint}.
\item Return $\hat k=\arg\min_k\|\boldsymbol\phi-\boldsymbol\mu_k\|_2$ of \Cref{eq:attribution}.
\end{enumerate}
\vspace{1pt}
The reference centroid $\boldsymbol\mu_k$ is the mean of the fingerprints computed by steps 1 to 4 from the solver of candidate prior $k$ on its reference images. With the standardized distance of \Cref{sec:attribution}, step 5 compares $\boldsymbol\Psi^{-1/2}\boldsymbol\phi$ with $\boldsymbol\Psi^{-1/2}\boldsymbol\mu_k$, where $\boldsymbol\Psi$ is the covariance of the reference fingerprints around their centroids, pooled over the candidate priors.
\end{tcolorbox}
\end{figure}

\textbf{Experimental settings.}\label{app:settings} We report imaging results from five experimental settings: \emph{(i)}~the comparison at matched numbers of solver calls of \Cref{tab:main} and \Cref{fig:laws}(a), in which every test perturbation is drawn independently of the references, as detailed in \Cref{app:budgetmatched}; \emph{(ii)}~a comparison on the same 9 inverse problems in which every method reads the same clouds, as detailed in \Cref{app:extfp}; \emph{(iii)}~the estimator study over $\nladder$ configurations of \Cref{tab:reductions}, with disjoint reference and test images and separate perturbation seeds, as detailed in \Cref{app:ladder}; \emph{(iv)}~the recent set of $K=\recK$ priors of \Cref{app:curvature}, which adds four regularizers introduced after 2022 to the internal set; and \emph{(v)}~the three external sets of \Cref{tab:external}, as detailed in \Cref{app:externalgroup}. We describe the settings of the additional results in \Cref{app:extstd,app:retain,app:intadd}.

\textbf{Internal set, operators, and solvers.}\label{app:internal} The 9 inverse problems act on images of $H\times H$ pixels. They are inpainting with $30\%$ of the pixels observed at random, an isotropic Gaussian blur of standard deviation $\max(1,H/64)$ pixels, a motion blur of length $\max(5,H/8)$ pixels at an angle of $0.4$ radians, $4\times$ super-resolution by decimation, radial MRI with about $0.42H$ spokes, Cartesian MRI with $30\%$ of the phase encodings, an 18-view Radon transform over an arc of $\pi$, a 12-view Radon transform over a limited arc of $\pi/3$, and denoising. Every operator is scaled to unit spectral norm by power iteration, and the acquisition noise is Gaussian, with a standard deviation of $1\%$ of the root-mean-square value of the clean measurement. The priors of \Cref{tab:methods} are trained with Adam on the training split of each dataset, the adversarial regularizers with a gradient penalty on the reconstructions $\mA^\top\vb$ of each operator, the regularizers trained by denoising score matching at noise level $0.1$, and the two denoisers at noise level $0.1$. Reference and test images are drawn from the test split, and they are disjoint. For the explicit regularizers, the solver runs $300$ iterations of Adam with step size $0.05$ on \Cref{eq:var}, with $\lambda=10^{-3}$, and for the plug-and-play priors, it runs $300$ iterations of $\vx\leftarrow D(\vx-0.05\,\mA^\top(\mA\vx-\vb))$, where $D$ is the learned denoiser, both from $\mA^\top\vb$. The references are computed once per candidate prior and reused for every test image. A configuration pairs an image dataset at one size with one of the 9 inverse problems.

\textbf{Fingerprint hyperparameters.}\label{app:fphyper} The fingerprint has two hyperparameters, the number $B$ of radial bands and the perturbation level $\sigma_p$, both fixed before evaluation. Unless stated otherwise, we use $B=12$, which we denote Radial-12, and $\sigma_p=10^{-2}$, and we vary both in \Cref{app:sweeps}.

\textbf{Protocol of \Cref{fig:bands}.}\label{app:bandsprotocol} The illustration is in closed form and involves no trained model. The grid has $64\times64$ pixels, the operator is a periodic Gaussian blur of standard deviation $0.6$ pixels, with symbol $a(\omega)=\exp(-2\pi^2\,0.6^2|\omega|^2)$, and both priors use $\lambda=0.02$, with $h(\omega)=1$ for ridge and $h(\omega)=4\sin^2(\pi\omega_1)+4\sin^2(\pi\omega_2)$ for smoothness. The response spectrum is \Cref{eq:filterfactor}, and the exact band energies sum it over the $B=12$ bands of \Cref{eq:radialbands}. Re-solves are exact, $\vz_i=\mJ\vxi_i$ with $\sigma_p=10^{-2}$, and each of the $200$ clouds has $N=8$ re-solves. The measured relative standard deviation of $\hat e_b$ matches $\sqrt{2/((N-1)r_{\mathrm{eff},b})}$ of \Cref{prop:bandenergy} for the centered deviations, in all bands for both priors, and the mean estimated fingerprint differs from the exact fingerprint by at most $0.01$. In \Cref{fig:bands}(d), the error bars, the standard deviation of a single-cloud fingerprint over the clouds, are smaller than the markers.

\begin{figure}[t]
\begin{center}
\includegraphics[width=0.52\textwidth]{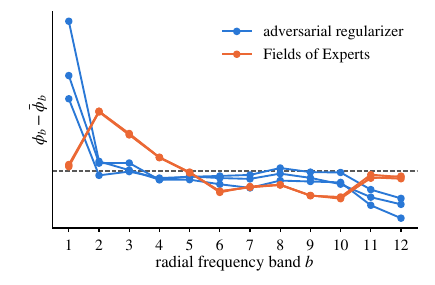}
\end{center}
\caption{\textbf{The fingerprints of the two solvers of \Cref{fig:teaser} separate across test images.} Each curve is the fingerprint of \Cref{eq:radialfingerprint} for one test image, namely the centered log energies of the response in the twelve radial frequency bands, shown as its deviation from $\bar\phi_b$, the mean fingerprint of the four learned priors of the internal set that reconstruct this image above $20$\,dB. Blue curves are the adversarial regularizer and orange curves Fields of Experts, on three test images each, with one vertical scale for all curves. The dashed line marks zero deviation.}
\label{fig:teaserbands}
\end{figure}

\textbf{Protocol of \Cref{fig:teaser}.}\label{app:teaserprotocol} The measurement
is a $128\times128$ phantom under inpainting with $30\%$ of the pixels observed. The
two solvers use an adversarial regularizer \citep{lunz2018adversarial} and Fields of
Experts \citep{roth2009fields}, both trained by denoising score matching
\citep{vincent2011connection}, and their reconstructions are within $\teaserdb$\,dB
PSNR of each other on this image. The response maps are the per-pixel standard
deviation over $N=64$ re-solves at $\vb+\vxi_i$, each divided by its
median, because the fingerprint discards the overall response level. The response of
the adversarial regularizer follows the image structure, while that of Fields of
Experts is spatially white. The difference in \Cref{fig:teaser}(a) is shown on the intensity scale of the reconstructions, and we show the fingerprints of the two solvers in \Cref{fig:teaserbands}. They agree across test images of the same solver and differ mainly in the lowest bands.

\textbf{Candidate priors.} We list the internal set in \Cref{tab:methods}.
\begin{table}[t]
\caption{\textbf{The internal set spans convex, nonconvex, and plug-and-play priors.} Nine learned priors of the internal set. Two adversarial regularizers share their architecture and training objective and differ by the training seed, which isolates the smallest difference in training in the set.}
\label{tab:methods}
\begin{center}\footnotesize
\begin{tabular}{l p{0.24\linewidth} p{0.16\linewidth} p{0.20\linewidth}}
\toprule
Prior & Reference & Class & Trained by \\
\midrule
Learned quadratic & \citep{kunisch2013bilevel,haber2003learning} & convex (quadratic) & adversarial \\
Fields of Experts & \citep{roth2009fields} & nonconvex & adversarial \\
Input-convex network & \citep{amos2017input,mukherjee2021learned} & convex & adversarial \\
Adversarial regularizer & \citep{lunz2018adversarial} & nonconvex & adversarial \\
Fields of Experts & \citep{roth2009fields} & nonconvex & denoising score matching \\
Adversarial regularizer & \citep{lunz2018adversarial} & nonconvex & denoising score matching \\
Adversarial regularizer & \citep{lunz2018adversarial} & nonconvex & adversarial, second seed \\
DnCNN, plug-and-play & \citep{zhang2017beyond,venkatakrishnan2013plug} & plug-and-play & Gaussian denoising \\
Gradient-step denoiser & \citep{hurault2022gradient} & plug-and-play (conservative) & denoising \\
\bottomrule
\end{tabular}
\end{center}
\end{table}

\textbf{Baselines.} \emph{ModelDiff} \citep{li2021modeldiff} is represented by its
DDV of \Cref{sec:setup}, the pairwise distances between its outputs on a common set of inputs, under cosine similarity. Its adversarial input generator is defined through
decision boundaries. Hence, we add its continuous
analogue in \Cref{app:budgetmatched}, in which ModelDiff selects its own perturbations from a shared pool using
references only.
\emph{SAC} \citep{guan2022sac} keeps its central object, the correlation
among model outputs. Its input selection, through misclassified samples in SAC-w and CutMix in SAC-m, is defined for classifiers. Hence, we evaluate the correlations on our random perturbations. Both methods compare two models through their outputs on a common set of inputs. In our protocol, the test image is not among the reference images, and its perturbations are drawn independently of those of the references. Our fingerprint estimates the band energies of the response covariance, which do not depend on the particular draws, and its accuracy improves from $N=8$ to $N=64$ in \Cref{tab:sameclouds}, whereas that of ModelDiff and SAC does not.
\emph{ProbeSpec} \citep{lou2026probespec} keeps its feature construction, namely the corruption levels $\{0,0.05,0.10,0.15,0.20\}$, the 2D DCT of the response, zig-zag ordering, and band energies. It also keeps its published perturbation law, as detailed in \Cref{app:intadd}. Its input selection is defined for classifiers, and its probe is instead the measurement of each reference or test image. Because the outputs are images rather than class logits, the z-scoring of the logits is applied to a fixed $64$-dimensional orthonormal sketch of each output. On the clouds of the lower block of \Cref{tab:main}, ProbeSpec on all pixels, without the sketch, attributes at $21.1\%$ with $5$ solver calls. Three statistical distances between clouds read a $64$-dimensional Gaussian sketch of each cloud. The \emph{Gaussian likelihood} fits a shrunk covariance \citep{ledoit2004well} to each reference cloud, averages it per candidate prior, and scores the mean log-likelihood of the centered test re-solves. The \emph{log-Euclidean distance} \citep{arsigny2007geometric} compares the test covariance with the log-Euclidean mean of the reference covariances of the candidate prior. \emph{Kernel MMD} \citep{gretton2012kernel} is the unbiased squared maximum mean discrepancy between the centered test re-solves and the pooled centered reference re-solves, under a Gaussian kernel whose bandwidth is the median pairwise distance among reference re-solves. The \emph{CNN classifier} is trained in each configuration to predict the candidate prior of a single re-solve, on the reference re-solves that every method of \Cref{tab:reductions} reads, our fingerprint included: the $64$ re-solves of each of the $6$ reference images of every candidate prior, which give every method the same data, as stated in \Cref{app:ladder}. It attributes a test cloud by averaging its log-probabilities over the re-solves. All baselines read isotropic Gaussian perturbations at our default perturbation level, except in the comparison at matched numbers of solver calls of \Cref{app:budgetmatched} and for ProbeSpec, which uses its published perturbation law.

\textbf{Confidence intervals.}\label{app:bootstrap} For the estimator study, we resample configurations with replacement and then images within each sampled configuration, and we recompute every estimator on the same resampled units, so that differences stay paired. For the comparisons on the 9 inverse problems, we resample the operators, and for the external sets, the test images or, on real MRI, the test volumes. Unless stated otherwise, we use $\vboot$ draws and percentile intervals with a fixed seed. The estimand is the performance of fixed trained checkpoints across the tested configurations, not the effect of retraining.

\FloatBarrier
\section{Additional results}
\label{app:results}

In this Section, we present additional results on the internal set, namely comparisons with the baselines, all summaries of the response, and the design choices of the fingerprint.

\subsection{Comparison at matched numbers of solver calls with method-chosen perturbations}
\label{app:budgetmatched}
\textbf{Protocol.} This is the comparison of \Cref{tab:main}. As in the comparison of
\Cref{app:extfp}, test perturbations are drawn independently of the references. Unlike that comparison, the baseline may choose its own perturbations. For every operator and image, there is one measurement and a pool
of $\rbPool$ seeded directions, \emph{shared by all candidate priors}, at the default perturbation level. ModelDiff selects $\rbPoolN$ perturbations greedily from the pool to maximize
a reference-only separability of its DDVs,
\[
\mathrm{sep}(\mathcal S)=\frac{\operatorname{mean}_k\,\min_{l\neq k} d_{\cos}(\bar v_k,\bar v_l)}
{\operatorname{mean}_k\,\operatorname{mean}_i\, d_{\cos}(v_{ki},\bar v_k)},
\]
where $d_{\cos}$ is the cosine distance, $v_{ki}$ is the DDV of candidate prior $k$ on reference image $i$ restricted to the selected set $\mathcal S$,
and $\bar v_k$ its reference mean. Selection starts from a random pair of pool directions and adds, at each step, the highest-scoring of 64 random directions, using reference images only. \emph{ModelDiff, random perturbations} uses the first $\rbPoolN$ pool perturbations.
\emph{Response Fingerprint (Ours)} reads our fingerprint from the response to the same first $\rbPoolN$ perturbations of the pool on every operator. Each method keeps the distance prescribed by its authors. We use the internal set ($K=9$) on
9 operators, with 6 reference and 6 test images. The comparison in the lower block of \Cref{tab:main} follows the same protocol with $30$ test images per candidate prior and adds \emph{ProbeSpec}, which queries the solver at the test measurement with its published perturbation law, as detailed in \Cref{app:intadd}. In this block, ProbeSpec uses one probe at its $5$ levels, which takes $5$ solver calls. With two probes and $9$ calls, it attributes at $21.9\%$, with a $95\%$ CI of $[17.2, 28.6]$.

\begin{figure}[t]
\begin{center}
\includegraphics[width=\textwidth]{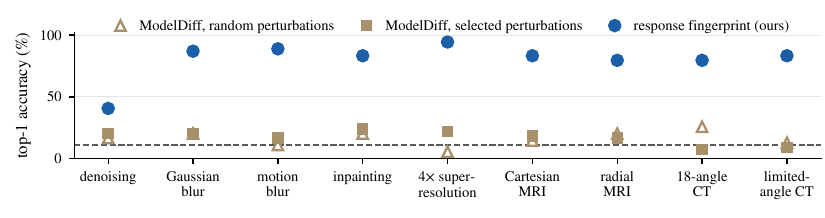}
\end{center}
\caption{\textbf{The advantage of reading the response holds across a variety of inverse problems.} Top-1 accuracy (\%) per operator with the solver calls of \Cref{tab:main}, for ours (blue) and ModelDiff with random or selected perturbations (beige). The dashed line marks the random guess baseline.}
\label{fig:perop}
\end{figure}

\textbf{Result.} As shown in \Cref{fig:perop}, the response fingerprint improves on both ModelDiff variants on each of the 9 operators. Operator-resampled intervals are $\gfOursCI$ for ours and $\gfMDselCI$ and
$\gfMDisoCI$ for ModelDiff with chosen and pool perturbations, and the paired advantage over
ModelDiff on the pool perturbations is $\gfDeltaIso$ ($\gfDeltaIsoCI$). Its paired advantage over
ModelDiff with chosen perturbations is $\rbDeltaOursMDsel$ ($\rbDeltaOursMDselCI$,
operator bootstrap). Choosing the perturbations changes ModelDiff by $\rbDeltaSelIso$
($\rbDeltaSelIsoCI$). The gap therefore lies in what each statistic reads from the same re-solves, and not from our choice of perturbations.

\begin{figure}[t]
\begin{center}
\includegraphics[width=\textwidth]{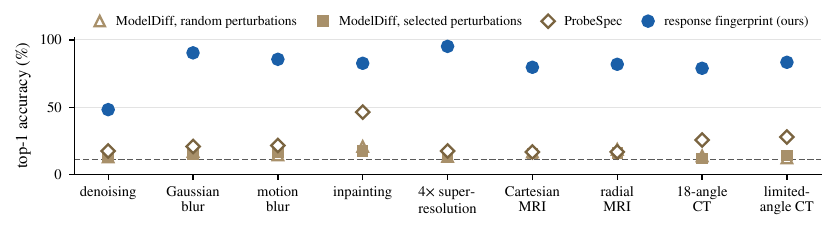}
\end{center}
\caption{\textbf{The advantage holds per operator with ProbeSpec added.} Top-1 accuracy (\%) per operator of the lower block of \Cref{tab:main} ($30$ test images per candidate prior), for ours (blue), and for ModelDiff with random or selected perturbations and ProbeSpec with $5$ solver calls (beige). The dashed line marks the random guess baseline.}
\label{fig:perop_ps}
\end{figure}

\textbf{Larger test set with ProbeSpec.} As we report in the lower block of \Cref{tab:main} and in \Cref{fig:perop_ps}, with $30$ test images per candidate prior our fingerprint attributes at $80.6\%$, compared with $23.3\%$ for ProbeSpec and $14.9\%$ to $15.5\%$ for ModelDiff, and is ahead of each baseline on each of the 9 operators. Its paired advantage is $+0.573$ ($[+0.475, +0.662]$) over ProbeSpec and $+0.657$ ($[+0.567, +0.724]$) over ModelDiff with selected perturbations, and choosing the perturbations changes ModelDiff by $-0.006$ ($[-0.018, +0.006]$), operator bootstrap.

\subsection{Behavioral and statistical fingerprints on the same response clouds}
\label{app:extfp}
\textbf{Protocol.} In this comparison, we generate one cloud per operator, candidate prior, and image, and compute the fingerprint of every method from that cloud. The values of $N$ use nested prefixes of one cloud. Hence, a smaller number of re-solves is a subset of the same re-solves. Each method is scored by the distance that its authors prescribe. We use the internal set on the 9 inverse problems, with six reference images per candidate prior and $\igCnTest$ test images per candidate prior and operator, with measurement noise and perturbations drawn independently of the references.

\begin{table}[t]
\caption{\textbf{The fingerprint compares favorably with statistics of the same re-solves at each number of re-solves that we test, and its advantage over ModelDiff and SAC increases with the number of re-solves.} Top-1 accuracy among 9 learned priors on 9 inverse problems when every method reads the same clouds, with test clouds drawn independently of the references ($\igCnTrials$ trials, random guess baseline $\PoneChance$). \oursbox{Blue} marks our fingerprint and \basebox{beige} the baselines. In each column, the highest is in \textbf{bold} and the second highest \underline{underlined}.}
\label{tab:sameclouds}
\begin{center}\footnotesize
\begin{tabular}{lcccc}
\toprule
Method & \multicolumn{4}{c}{Re-solves $N$} \\
\cmidrule(lr){2-5}
& $8$ & $16$ & $32$ & $64$ \\
\midrule
\rowcolor{baserow} ModelDiff & $0.202$ & $0.193$ & $0.167$ & $0.146$ \\
\rowcolor{baserow} SAC & $0.181$ & $0.166$ & $0.155$ & $0.145$ \\
\rowcolor{baserow} Gaussian Likelihood & $0.574$ & $0.622$ & $0.644$ & $0.656$ \\
\rowcolor{baserow} Log-Euclidean Distance & $\underline{0.625}$ & $\underline{0.662}$ & $\underline{0.665}$ & $\underline{0.681}$ \\
\rowcolor{baserow} Kernel MMD & $0.492$ & $0.562$ & $0.604$ & $0.650$ \\
\midrule
\rowcolor{oursrow} Response Fingerprint (Ours) & $\mathbf{0.802}$ & $\mathbf{0.819}$ & $\mathbf{0.819}$ & $\mathbf{0.832}$ \\
\bottomrule
\end{tabular}

\end{center}
\end{table}

\textbf{Results.} We report this comparison in \Cref{tab:sameclouds}, over $\igCnTrials$ configuration--image trials on $\PoneNops$ operators. The response fingerprint is more accurate than the other methods at each number of re-solves that we test. Its paired advantage over ModelDiff is $\igCnDMDe$ at $N=8$ ($\igCnDMDeCI$) and $\igCnDMDsf$ at $N=64$ ($\igCnDMDsfCI$), and over SAC $\igCnDSACe$ ($\igCnDSACeCI$) and $\igCnDSACsf$ ($\igCnDSACsfCI$). The advantage over ModelDiff and SAC increases with the number of re-solves, because the fingerprint improves from $\igCnOursE$ to $\igCnOursSf$ while ModelDiff and SAC change from $\igCnMDe$ to $\igCnMDsf$ and from $\igCnSACe$ to $\igCnSACsf$. The three statistical distances read the same re-solves through a likelihood, a covariance distance, and a kernel two-sample statistic, and stay below the fingerprint by $\igCnDGLe$ ($\igCnDGLeCI$), $\igCnDLEe$ ($\igCnDLEeCI$), and $\igCnDMMDe$ ($\igCnDMMDeCI$) at $N=8$, and by at least $\igCnDLEsf$ at $N=64$. The intervals resample the 9 forward operators.

\subsection{All summaries of the response covariance}
\label{app:ladder}

We extend \Cref{tab:reductions} in \Cref{tab:ladder} with further summaries of the response and with two ablations of our fingerprint. All methods take the same re-solves as input, reference fingerprints are computed on images disjoint from the test images, and every method reads the same data. The $8$ first-order scalars describe a single reconstruction, namely the logarithms of its data residual, its norm, the ratio of its $\ell_1$ and $\ell_2$ norms, its total variation, the kurtosis of its finite differences, the ratio of its low- and high-frequency Fourier magnitudes, and its relative residual, together with the lag-one autocorrelation of its finite differences. The $5$ second-order scalars describe the response, namely the logarithm of $\mathrm{tr}\,\mC$, the entropy and the effective rank of the eigenvalues of the low-rank covariance below, the log-determinant of the leading eighth of these eigenvalues, and $\mathrm{tr}(\mA\mC\mA^\top)/\sigma_p^2$. PRNU Residual NCC adapts the photo-response non-uniformity (PRNU) fingerprint of cameras \citep{lukas2006digital}, namely the residual of each re-solve after a $3\times3$ mean filter, averaged over the cloud, and compares residuals by normalized cross-correlation (NCC). The low-rank covariance projects the centered re-solves onto the leading principal directions of the pooled reference re-solves, a basis learned from the references, and compares the trace-normalized covariance and the trace separately, each standardized over the candidate priors, whereas Low-Rank Covariance, Learned Basis compares the projected covariances by a whitened distance. Eigenvalues Only and Eigenvectors Only keep the log eigenvalues of the projected covariance or the principal angles between its leading eigenvectors and those of the references. A \emph{random} basis of the same covariance remains at the level of a random guess, while our response fingerprint of \Cref{eq:radialfingerprint} compares favorably with the other summaries, and its two ablations, which omit the centering of the log band energies with $12$ and with $24$ bands, reach $0.815$ and $0.810$.

\textbf{Seeding.} This setting and its $\vconfigs$-configuration extension draw reference and test clouds independently.
For image $i$ and candidate prior $k$, reference clouds use perturbation seed $1000+31i+k$ for all $N$ draws of a cloud and test
clouds use $7000+53i+k$, on disjoint reference and test images and with separate
measurement-noise seeds. Hence, no test perturbation repeats a reference draw.

\begin{table}[t]
\caption{\textbf{Band energies compare favorably with other summaries of the same re-solves.} Top-1 accuracy ($\nladder$ configurations, $N=64$), mean over configurations $\pm$ standard error, with a random guess baseline of $0.111$. The highest value is in \textbf{bold} and the second highest is \underline{underlined}. \oursbox{Blue} marks our fingerprint, \basebox{beige} the baselines, \ctrlbox{pink} the random-basis covariance and the mean of the re-solves, and unshaded rows are its ablations.}
\label{tab:ladder}
\begin{center}\small
\begin{tabular}{@{}lc@{}}
\toprule
Summary of the Re-solves & Top-1 $\uparrow$ \\
\midrule
\rowcolor{baserow} Optimality Certificate & 0.440{\tiny$\pm$0.033} \\
\rowcolor{baserow} $8$ First-Order Scalars & 0.640{\tiny$\pm$0.017} \\
\rowcolor{baserow} $5$ Second-Order Scalars & 0.696{\tiny$\pm$0.021} \\
\rowcolor{baserow} CNN Classifier per Re-solve & 0.634{\tiny$\pm$0.025} \\
\rowcolor{baserow} PRNU Residual NCC & 0.496{\tiny$\pm$0.026} \\
\rowcolor{baserow} Total Response $\mathrm{tr}\,\mC$ & 0.736{\tiny$\pm$0.012} \\
\rowcolor{baserow} Low-Rank Covariance & 0.646{\tiny$\pm$0.016} \\
\rowcolor{baserow} Low-Rank Covariance, Learned Basis & 0.353{\tiny$\pm$0.019} \\
\rowcolor{baserow} Eigenvalues Only & 0.543{\tiny$\pm$0.017} \\
\rowcolor{baserow} Eigenvectors Only & 0.370{\tiny$\pm$0.018} \\
\midrule
\rowcolor{ctrlrow} Random-Basis Covariance & 0.130{\tiny$\pm$0.004} \\
\rowcolor{ctrlrow} Mean of the Re-solves & 0.256{\tiny$\pm$0.018} \\
\midrule
Uncentered Band Energies & \underline{0.815}{\tiny$\pm$0.014} \\
Uncentered, $2\times$ Bands & 0.810{\tiny$\pm$0.015} \\
\midrule
\rowcolor{oursrow} Response Fingerprint (Ours) & \textbf{0.835}{\tiny$\pm$0.017} \\
\bottomrule
\end{tabular}

\end{center}
\end{table}

\subsection{The fingerprint separates a convex regularizer from its weakly convex counterpart}
\label{app:curvature}
\begin{figure}[t]
\begin{center}
\includegraphics[width=0.36\textwidth]{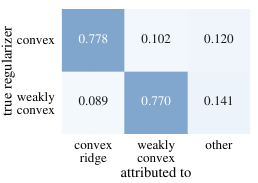}
\end{center}
\caption{\textbf{The fingerprint separates the convex ridge regularizer from its weakly convex counterpart.} Fraction of the test images of CRR (convex ridge) and WCRR (weakly convex) attributed to each of the two or to another candidate prior, in the set of $K=\recK$ priors. Rows are the true regularizer.}
\label{fig:curvature}
\end{figure}

The convex ridge regularizer CRR \citep{goujon2023crr} and its weakly convex counterpart WCRR \citep{goujon2024wcrr} belong to one family and differ in their convexity constraint. Both are twice differentiable almost everywhere, and under \Cref{ass:local}, \Cref{thm:class} indicates that any difference between them reaches the response through the curvature on $\mathcal T$. In the set of $K=\recK$ priors that adds four regularizers introduced after 2022 to the internal set, namely CRR, WCRR, a difference-of-convex regularizer \citep{zhang2025dc}, and LPN \citep{fang2024lpn}, with a random guess baseline of $\recchance$, the fingerprint attributes CRR and WCRR correctly at $\reccrr$ and $\recwcrr$, and attributes one as the other in $\reccrrtowcrr\%$ and $\recwcrrtocrr\%$ of the test images, as shown in \Cref{fig:curvature}. We develop the fingerprint on the 9 priors of the internal set and use the recent set, like the external sets, for evaluation.

\subsection{Partition geometry}
\label{app:partition}
\label{app:partitiondesign}
Radial pooling discards orientation. Hence, we compare it with matched
12-dimensional partitions fixed before evaluation, on identical clouds, with
the paired bootstrap of \Cref{app:bootstrap}. A Directional-12 partition, the log energy and the strength of the second angular harmonic in each of $6$ radial shells, attributes within $\vdirdiff$ ($95\%$ CI $\vdirdiffci$) of Radial-12, including on anisotropic operators, and a Cartesian 12-cell partition, which resolves the direction of the response, attributes at $\vcart$, compared with $\vradial$ for Radial-12, when references and tests share the acquisition. On the three inverse problems whose acquisition we rotate by $90^\circ$ at test time, the Cartesian cells attribute at $0.854$ with the default acquisition and at $0.559$ with the rotated one, while Radial-12 attributes at $0.827$ and $0.762$ with $N=8$, as we report in \Cref{tab:rotated}. Rings are symmetric under a rotation of the frequency grid by $90^\circ$, which keeps the fingerprint stable when a deployed protocol orients its acquisition differently from the references, and we therefore use Radial-12.

\subsection{Band count and perturbation level}
\label{app:sweeps}

As we report in \Cref{tab:bands,tab:probe}, over the same $14$ candidate priors, our fingerprint attributes at $0.888$ to $0.902$ with $4$ to $24$ radial bands over $\bandn$ configurations, and at $0.886$ to $0.926$ with $\sigma_p$ from $3\times10^{-3}$ to $10^{-1}$ over $\probn$ configurations, with $0.900$ and $0.905$ at the defaults $B=12$ and $\sigma_p=10^{-2}$. We use $B=12$ and $\sigma_p=10^{-2}$, which is $\ProbeNoiseLo$ to $\ProbeNoiseHi$ times the per-entry standard deviation of the acquisition noise across the $\ProbeNoiseOps$ inverse problems, so that a cloud resembles a repeated acquisition and the perturbations stay in the regime of the first-order analysis of \Cref{sec:est}.

\begin{table}[t]
\caption{\textbf{Our fingerprint with $4$ to $24$ radial bands.} Top-1 accuracy among $14$ candidate priors, mean $\pm$ standard error over the $\bandn$ configurations shared by all values, including the default $B=12$. \oursbox{Blue} marks our fingerprint.}
\label{tab:bands}
\begin{center}\small
\begin{tabular}{lccccc}
\toprule
Radial bands $B$ & $4$ & $8$ & $12$ & $16$ & $24$ \\
\midrule
\rowcolor{oursrow} Response Fingerprint (Ours) & $0.888_{\pm0.010}$ & $0.902_{\pm0.012}$ & $0.900_{\pm0.011}$ & $0.897_{\pm0.012}$ & $0.891_{\pm0.010}$ \\
\bottomrule
\end{tabular}
\end{center}
\end{table}

\begin{table}[t]
\caption{\textbf{Our fingerprint at four perturbation levels, including the default $\sigma_p=10^{-2}$.} Top-1 accuracy among $14$ candidate priors, mean $\pm$ standard error over the $\probn$ configurations shared by all values. \oursbox{Blue} marks our fingerprint.}
\label{tab:probe}
\begin{center}\small
\begin{tabular}{lcccc}
\toprule
Perturbation level $\sigma_p$ & $3\times10^{-3}$ & $10^{-2}$ & $3\times10^{-2}$ & $10^{-1}$ \\
\midrule
\rowcolor{oursrow} Response Fingerprint (Ours) & $0.886_{\pm0.023}$ & $0.905_{\pm0.020}$ & $0.915_{\pm0.018}$ & $0.926_{\pm0.015}$ \\
\bottomrule
\end{tabular}
\end{center}
\end{table}

\subsection{Responses of four learned priors}
\label{app:qual}
\begin{figure}[h]
\centering
\includegraphics[width=0.8\linewidth]{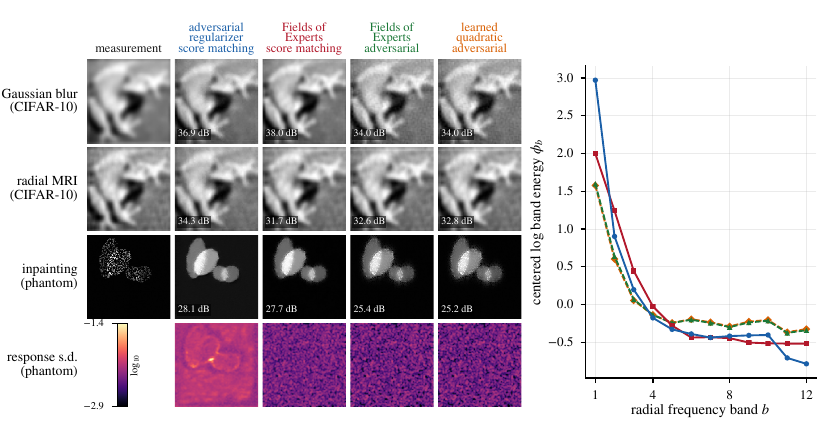}
\caption{\textbf{Priors that reconstruct alike respond differently.} \textbf{Left:} reconstructions of four priors under three inverse problems with their mean PSNR, and the per-pixel standard deviation of the response on a shared $\log_{10}$ scale. \textbf{Right:} their fingerprints.}
\label{fig:visual}
\end{figure}
As we show in \Cref{fig:visual}, on three inverse problems, four of the 9 learned priors of \Cref{tab:methods} reconstruct with mean PSNRs that span at most $4.0$\,dB. However, their responses to the same random perturbations of one measurement, in the bottom row, show visibly different spatial structure, and their fingerprints, on the right, form distinct curves across the radial bands. The fingerprints of the adversarially trained Fields of Experts and learned quadratic are close, a collapse of two centroids that the reliability indicator of \Cref{sec:attribution} is designed to detect.

\textbf{Protocol of \Cref{fig:visual}.} The four columns of \Cref{fig:visual} are learned priors of the internal set, colored consistently across panels. The top three rows are CIFAR-10 under Gaussian blur and radial MRI, and a $128\times128$ phantom under $30\%$ inpainting. Each PSNR is the mean over three test images, one of which is shown. The bottom row is the per-pixel standard deviation over $N=64$ re-solves of that phantom with $\sigma_p=0.01$, and the fingerprints on the right are computed from the same re-solves.

\subsection{The role of the operator}
\label{app:quan}

\textbf{The invisible fraction of each operator.} For each operator, we take the
singular spectrum of $\mA$ on a $64\times64$ grid and compute its \emph{invisible fraction}, the fraction of image-space directions whose singular values are at most $10^{-3}$ times the largest, including the directions it annihilates, as reported in \Cref{tab:invis}. Compared with ModelDiff choosing its own perturbations with the solver calls of \Cref{tab:main}, at $N=8$ with independent noise, the margin of our fingerprint is $\gfMarginDen$ on denoising, whose invisible fraction is zero, and at least $\gfMarginRatio$ times larger on every other operator, with a Spearman correlation of $\gfMarginInvRho$ between margin and invisible fraction over the 9 operators. We find the same dependence on the operator from an independent comparison in \Cref{app:probetransfer}.

\begin{table}[ht]
\centering
\caption{\textbf{Our margin over ModelDiff is larger on each operator with a nonzero invisible fraction than on denoising.} Invisible fraction of each $\mA$, as defined in \Cref{app:quan}, and margin of our fingerprint over ModelDiff with the solver calls of \Cref{tab:main}.}
\label{tab:invis}
\begin{tabular}{lcc}
\toprule
Operator & Invisible Fraction & Margin \\
\midrule
$4\times$ super-resolution & 0.938 & +0.722 \\
limited-angle Radon & 0.812 & +0.741 \\
18-angle Radon & 0.721 & +0.722 \\
inpainting & 0.700 & +0.593 \\
radial MRI & 0.539 & +0.630 \\
Cartesian MRI & 0.438 & +0.648 \\
Gaussian blur & 0.046 & +0.667 \\
motion blur & 0.001 & +0.722 \\
denoising & 0.000 & +0.204 \\
\bottomrule
\end{tabular}
\end{table}

\FloatBarrier
\section{External priors}
\label{app:externalgroup}

In this Section, we provide a detailed description of the three external sets and present additional results on them.

\subsection{Learned regularizers of a comparative study}
\label{app:extreg}
\textbf{Setup.} We fingerprint the learned regularizers of the comparative study of \citet{hertrich2026learnedregularizers}, with the weights provided by its authors: CRR \citep{goujon2023crr}, WCRR
\citep{goujon2024wcrr}, ICNN \citep{amos2017input,mukherjee2021learned}, TDV
\citep{kobler2020total}, NETT \citep{li2020nett}, PatchNR
\citep{altekruger2023patchnr}, and LPN \citep{fang2024lpn}. No regularizer is retrained. We use their weights, forward operators, data-fidelity terms, and solvers as provided, and wrap the solver so that the perturbation acts on $\vb$. The perturbation is $\PthreeRelPerturb$ of $\|\vb\|$, and every denoising reconstruction converges. References use $\PthreeRefScenes$ images and tests use $\PthreeTestScenes$ disjoint images, which gives $\PthreeTrials$ trials. The intervals resample test images.

\textbf{Denoising.} The mean accuracy over candidate priors is $\PthreeTopOne$ ($95\%$ CI
$\PthreeTopOneCI$), compared with a random guess baseline of $\PthreeChance$, with AUC $\PthreeAuc$. Adding EPLL
\citep{zoran2011learning} gives the full set of $\PthreeFullK$ candidate priors, which attributes at $\PthreeFullTopOne$ compared with a random guess baseline of
$\PthreeFullChance$ with $N=8$ and at $\PthreeFullNsixfourTopOne$ with $N=64$ (AUC
$\PthreeFullAuc$ and $\PthreeFullNsixfourAuc$). CRR and WCRR, the closest architectural pair, are confused
$\PthreeCrrWcrrConfusion$ times in total over $\PthreeCrrWcrrOutOf$ test images
per direction. Hence, relaxing convexity to weak convexity moves the fingerprint by less
than the distance to an unrelated architecture, and the two remain distinct.

\textbf{CT.} On CT, the same set reconstructs images of LoDoPaB-CT \citep{leuschner2021lodopab} from the 60-angle tomography of the authors at $362^2$, with
$\PthreeCTMeas$ measurements for $\PthreeCTUnknowns$ unknowns
($m/n=\PthreeCTRatio$). Hence, $\Null(\mA)$ has dimension at least
$\PthreeCTNullDim$. On CT, the set contains EPLL in place of LPN. Attribution is $\PthreeCTTopOne$, compared with a random guess baseline of
$\PthreeCTChance$ (AUC $\PthreeCTAuc$, $95\%$ CI $\PthreeCTTopOneCI$ from
$\PthreeCTBoot$ image resamples), and $\PthreeCTTopOneNsixfour$ at $N=64$.
We report the breakdown in \Cref{tab:p3ct} and analyze the WCRR confusion in
\Cref{app:ctpair}.

\begin{table}[t]
\centering
\caption{\textbf{Our attribution of each external prior on 60-angle CT, with its reconstruction quality.} External priors under a rank-deficient operator (CT, 60 angles).
PSNR follows the evaluation of the authors. Accuracy is the top-1 accuracy of each candidate prior over
16 held-out images, compared with a random guess baseline of 0.143. The three candidate priors below $32.4$\,dB PSNR are attributed at 1.000.}
\label{tab:p3ct}
\begin{tabular}{lcc}
\toprule
Candidate Prior & PSNR (dB) & Attribution Accuracy \\
\midrule
CRR & 32.30 & 1.000 \\
ICNN & 32.16 & 1.000 \\
NETT & 32.01 & 1.000 \\
EPLL & 32.55 & 0.688 \\
PatchNR & 32.64 & 0.562 \\
TDV & 33.67 & 0.312 \\
WCRR & 32.85 & 0.062 \\
\midrule
Mean & 32.6 & 0.661 \\
\bottomrule
\end{tabular}
\end{table}

\textbf{The reliability indicator on each set.} The indicator $\rho_k$ of \Cref{eq:reliability}, which requires no ground truth, tracks the accuracy of each candidate prior on every set: Pearson $\IndCTR$ on CT
($K=\IndCTK$), $\IndDenR$ on denoising ($K=\IndDenK$), $\IndMriR$ on real MRI
($K=\IndMriK$), Spearman, with average ranks for ties, $\IndCTRho$, $\IndDenRho$, and $\IndMriRho$, and all
$\IndCorrs$ correlations over $\IndK$ candidate priors are negative. On CT, every candidate prior with $\rho_k>1$ stays at or below $0.688$ accuracy, and every candidate prior with $\rho_k<0.15$ reaches $1.000$, while on denoising, the indicator ranks the candidate priors by their accuracy without a common threshold. It therefore indicates, before an attribution is trusted, which candidate priors the response separates poorly.

\subsection{Solver noise and local regularity}
\label{app:a1acc}
Attribution does not require \Cref{ass:local}, whereas reading the fingerprint as the curvature of a regularizer does. The $\PthreeAoneNjust$ external priors CRR, WCRR, ICNN, and TDV come closest to \Cref{ass:local}. Their solvers are deterministic and reach a stationary point of \Cref{eq:var}, and their regularizers are twice differentiable almost everywhere, because CRR and WCRR have piecewise-constant second derivatives, ICNN composes smoothed ReLU activations, which are twice differentiable except at two points, and TDV is smooth. Restricted to these $\gfAoneK$ candidate priors, the fingerprint attributes at
$\gfAoneCT$ on CT ($95\%$ CI $\gfAoneCTCI$) and $\gfAoneDen$ on denoising
($\gfAoneDenCI$), compared with a random guess baseline of $\gfAoneChance$. The fingerprint therefore remains discriminative on these four candidate priors.

\textbf{Solver noise.} Because $\mathrm{Cov}[\hat\vx]=\sigma_p^2\mJ\mJ^\top+\mathrm{Cov}[\boldsymbol\eta]$ to first order, for solver noise $\boldsymbol\eta$ independent of $\vxi$, the fingerprint of a stochastic solver reads its response together with its solver noise, and both are properties of the solver. Band energies are linear in the covariance. Hence, a \emph{null cloud} of re-solves of the unperturbed measurement ($\sigma_p=0$) estimates $\mathrm{Cov}[\boldsymbol\eta]$ directly, and subtracting its band energies isolates the response. We pair every perturbed cloud of $N=8$ re-solves with a null cloud of $8$ re-solves of the same unperturbed measurement, on clouds that we regenerate for this purpose on the denoising and CT sets and on the clouds of \Cref{tab:external} on real MRI, and subtract the null cloud band by band. Every corrected band energy is positive in every cloud of the three sets. Hence, the fingerprint is defined throughout. The objective of PatchNR is stochastic by design, because it resamples $10^4$ random patches per gradient call, and $\NcPnrRatio$ of its measured band energy is solver noise, which also carries information about the solver. PatchNR is attributed at $\NcPnrBefore$ from its response and solver noise together, and at $\NcPnrAfter$ from its response alone. The attribution of NETT, whose solver noise is a fraction $\NcNettRatio$ of its band energy, is unchanged ($\NcNettBefore \to \NcNettAfter$), and so is the attribution of the remaining denoising candidate priors up to a single test image, of all $\NcCtK$ deterministic candidate priors on the CT set ($\NcCtDelta$), and of all $\NcMriK$ deterministic networks on the MRI set ($\NcMriDelta$, with a ratio of null to perturbed band energy below $10^{-6}$). On the regenerated denoising set, the mean accuracy over candidate priors is $\NcMacroBefore$ from the response and the solver noise together, and $\NcMacroAfter$ from the response alone.

\subsection{The convex and weakly convex pair on CT}
\label{app:ctpair}
\label{app:ctamp}
As we report in \Cref{tab:p3ct}, CRR, ICNN, and NETT are attributed at $1.000$, and
\PthreeCTWorstCand{} at $\PthreeCTWorstCandAcc$. WCRR is attributed as CRR on
$\PthreeCTWcrrCalledCrr$ of $\PthreeCTCrrWcrrOutOf$ images, whereas no CRR test image is attributed as WCRR. The two failure modes of \Cref{sec:attribution} identify its form. The WCRR and CRR centroids are $\CTSep$ apart, compared with a median pairwise separation of $\CTMedian$, further apart than a
typical pair, while the test fingerprints of WCRR scatter by
$\CTWcrrSpread$ across a gap of $\CTWcrrGap$ to the centroid of EPLL, the candidate prior nearest to them on average, while CRR is the nearest centroid for $\PthreeCTWcrrCalledCrr$ of the images. Hence, $\rho_k=1.64>1$ indicates that WCRR is poorly separated, and the confusion is a dispersion rather than a collapse of weak convexity onto convexity.

\textbf{The pair under larger perturbations with converged re-solves.} We raised the relative perturbation from $1\%$ to $2\%$ and $4\%$ of $\|\vb\|$ on the same $\PthreeRefScenes$ reference and $\PthreeTestScenes$ test images, and increased the number of iterations for each candidate prior and perturbation until at least $\igCtGate$ of the re-solves converged. The six deterministic candidate priors met this criterion at every perturbation, with a smallest converged fraction of $\igCtConvMin$ and up to $\igCtMaxIter$ iterations for WCRR at $4\%$. The set of the six deterministic candidate priors then attributes at $\igCtMacroA$, $\igCtMacroB$, and $\igCtMacroC$ compared with a random guess baseline of $\igCtChance$, and WCRR at $\igCtWcrrA$, $\igCtWcrrB$, and $\igCtWcrrC$, correct on all $\igCtWcrrOf$ test images at $4\%$. PatchNR, whose objective is stochastic, is not part of this set. With $64$ test images per candidate prior instead of $\PthreeTestScenes$, the standardized fingerprint of \Cref{app:extstd} attributes the six priors at $1.000$ at $4\%$, with verification AUC $1.000$, and WCRR is correct on all $64$ test images. At the default perturbation and number of iterations, the per-prior standardization of \Cref{app:extstd} attributes WCRR at $0.917$ on held-out CT test images.

\subsection{MRI networks on real measurements}
\label{app:indomain}

This set tests attribution among accurate solvers on real measurements.

\textbf{Set and protocol.} We use $\PfourModels$ pretrained multi-coil brain-MRI reconstruction networks that are available as one family in a single framework (DIRECT \citep{yiasemis2022direct},
Calgary-Campinas \citep{souza2018calgary}): RecurrentVarNet \citep{yiasemis2022recurrent},
LPDNet \citep{adler2018learned}, IterDualNet, which unrolls gradient descent with
image- and Fourier-domain networks, ConjGradNet, which alternates a learned
denoiser with conjugate-gradient data consistency \citep{shewchuk1994introduction},
RIM \citep{putzky2017recurrent,lonning2019recurrent}, VarNet \citep{sriram2020end},
Joint-ICNet \citep{jun2021joint}, XPDNet \citep{ramzi2020xpdnet}, KIKI-net
\citep{eo2018kiki}, and U-Net \citep{ronneberger2015u}. All ten run at the $5\times$ rate
with the $R=5$ undersampling masks of the challenge \citep{beauferris2022multicoil}, the setting in which they were
trained, on slices at their native size ($218\times170$ and $218\times180$), with no
resizing or cropping. Acceleration, mask set, coil-sensitivity estimation,
normalization, and FFT convention are shared by all networks. Splits are at the volume level and grouped
by exam identifier. Hence, no subject appears on both sides ($\PfourVolumes$ volumes,
$\PfourExamGroups$ exam groups). The perturbations act on the measured Fourier coefficients at the sampled locations, and no network is retrained. We compute fingerprints on magnitude images, the modulus of the coil-combined output of each network, rescaled per scene.

\textbf{Reconstruction quality.} To verify that every network reconstructs these measurements well, we compare it with the fully sampled reference and with \emph{zero-filling}, namely the inverse Fourier transform of the measurement with the unsampled coefficients set to zero. All $\PfourModels$ networks are more accurate than zero-filling in PSNR and SSIM \citep{wang2004image}, with $\PfourWorstPSNR$ to $\PfourBestPSNR$\,dB, compared with $\PfourZeroFillPSNR$\,dB. Hence, attribution on this set is among accurate solvers.

\textbf{Result.} At $N=8$, verification of the claimed candidate prior reaches $\PfourAuc$ AUC
and closed-set attribution $\PfourTopOne$ (95\% CI $\PfourTopOneCI$ over
$\PfourClusters$ volume clusters), compared with a random guess baseline of $\PfourChance$. With $N=16$, the accuracy is unchanged, which shows that the number of re-solves does not limit it.

\textbf{Accuracy of the networks and attribution.} Attribution accuracy decreases as reconstruction quality increases. Networks with lower reconstruction accuracy are attributed at up to $\PfourWeakestAcc$, while the more accurate unrolled data-consistency networks are attributed near $\PfourStrongestAcc$ with the Euclidean distance and at $0.672$ to $0.828$ with the standardized fingerprint of \Cref{app:extstd}, and exchange errors almost exclusively among themselves. This is in line with \Cref{prop:tension}, which bounds how far apart the responses of solvers close to a common reference can be, as detailed in \Cref{app:tension}.

\subsection{Accuracy and identifiability}
\label{app:tension}

In this Section, we relate the reconstruction quality of the candidate priors to their attribution. \Cref{prop:tension} motivates this relation, because it bounds how far apart the Jacobians, and hence the fingerprints, of two solvers that are uniformly close to a common reference solver can be, for any method that reads the behavior of the solver.

\begin{proposition}[Solvers close to a common reference have close fingerprints, based on \citealp{landau1914ungleichungen}]
\label{prop:tension}
Let $\hat\vx_1,\hat\vx_2$ be $C^2$ solvers within $\delta$ of a common reference solver $\vx^{\rm ref}$, such as the Bayes estimator, on the ball of radius $\tau$ around $\vb_0$, with second derivatives bounded by $\beta$ there. If $\tau\ge2\sqrt{\delta/\beta}$, their Jacobians at $\vb_0$ satisfy $\|\mJ_1-\mJ_2\|_2\le4\sqrt{\delta \beta}$. If, in addition, $\|\mJ_i\|_2\le L$ and every band energy of both solvers is at least $e_{\min}>0$, their fingerprints computed from $\mC_1=\sigma_p^2\mJ_1\mJ_1^\top$ and $\mC_2=\sigma_p^2\mJ_2\mJ_2^\top$ satisfy $\|\boldsymbol\phi_1-\boldsymbol\phi_2\|_\infty\le16\,\sigma_p^2L\,d_{\max}\sqrt{\delta \beta}/e_{\min}$, where $d_{\max}$ is the largest band dimension.
\end{proposition}

\begin{proof}
Let $\vd=\hat\vx_1-\hat\vx_2$, which satisfies $\|\vd\|_2\le2\delta$ and $\|\nabla^2\vd\|\le2\beta$ on the ball. For unit vectors $\vu,\vv$, the scalar function $q(t)=\langle\vu,\vd(\vb_0+t\vv)\rangle$ satisfies $|q|\le2\delta$ and $|q''|\le2\beta$. Hence, a Taylor expansion with remainder gives $|\kappa|\,|q'(0)|\le|q(\kappa)|+|q(0)|+\tfrac{\kappa^2}{2}\sup|q''|\le4\delta+\kappa^2\beta$ for every step $|\kappa|\le\tau$. Choosing $|\kappa|=2\sqrt{\delta/\beta}$, which the radius condition allows, gives $|q'(0)|\le4\sqrt{\delta \beta}$, and the supremum over $\vu,\vv$ bounds $\|\mJ_1-\mJ_2\|_2$ \citep{landau1914ungleichungen}. Then $\|\mC_1-\mC_2\|_2\le\sigma_p^2(\|\mJ_1\|_2+\|\mJ_2\|_2)\|\mJ_1-\mJ_2\|_2$, each band energy changes by at most $d_b\|\mC_1-\mC_2\|_2$, each log energy by at most this amount divided by $e_{\min}$, and centering at most doubles the sup-norm.
\end{proof}

The bound concerns reconstruction error, and not data fit. Two solvers that fit the measurement equally well can still fill in $\Null(\mA)$ differently, which is the favorable regime for attribution. The bound needs no assumption on $\mA$ and hence also applies to denoising.

\textbf{Measurement.} The learned regularizers of the comparative study span a narrow quality range,
$\PthreeCTWorstPsnr$ to $\PthreeCTBestPsnr$\,dB mean PSNR on CT and
$\PthreeWorstPsnr$ to $\PthreeBestPsnr$\,dB on denoising, and the MRI reconstruction networks span $\PfourWorstPSNR$ to $\PfourBestPSNR$\,dB. We measure the closeness of each candidate prior to the reference by its mean PSNR, and we measure two links, link~1 between the reconstruction error and the \emph{fingerprint isolation}, namely the mean fingerprint distance of a candidate prior to the rest of its set, and link~2 between the isolation and the attribution accuracy. Over
$\TenBanks$ sets and $\TenK$ candidate priors, both links are positive on every set
under both Pearson and Spearman correlation ($\TenPositive$ of $\TenCorrs$
coefficients), with link~1 Pearson $\TenLinkOneLo$ to $\TenLinkOneHi$ and link~2 Pearson
$\TenLinkTwoLo$ to $\TenLinkTwoHi$, as reported in \Cref{tab:tension}. The real MRI set shares no data, framework, architecture family, or operator with the two sets of learned regularizers, which share their priors but differ in data and operator, and the operator of the denoising set has no null space. Dropping the lowest-PSNR
candidate prior of each set leaves both links positive on all three sets (Spearman
at least $\gfTenDropMin$).

\begin{table}[t]
\centering
\caption{\textbf{On three external sets, a larger reconstruction error is associated with a more isolated fingerprint, and a more isolated fingerprint with a higher attribution accuracy.} Link~1 relates reconstruction error to fingerprint isolation, the mean fingerprint distance of a candidate prior to the rest of its set. Link~2 relates isolation to attribution accuracy. \Cref{prop:tension} provides the bound that motivates link~1. Spearman correlations use average ranks for ties.}
\label{tab:tension}
\begin{tabular}{lccccc}
\toprule
& & \multicolumn{2}{c}{Link 1: error $\to$ isolation} & \multicolumn{2}{c}{Link 2: isolation $\to$ accuracy} \\
\cmidrule(lr){3-4}\cmidrule(lr){5-6}
Set & $K$ & Pearson & Spearman & Pearson & Spearman \\
\midrule
real MRI & 10 & +0.729 & +0.588 & +0.770 & +0.760 \\
external denoising & 7 & +0.766 & +0.500 & +0.906 & +0.847 \\
external CT & 7 & +0.635 & +0.750 & +0.602 & +0.667 \\
\bottomrule
\end{tabular}
\end{table}

\FloatBarrier
\section{Attribution under misspecification of the operator, the perturbation law, and the regularization parameter}
\label{app:robust}

\begin{figure}[t]
\begin{center}
\ivpanel{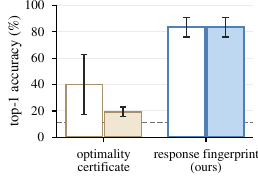}{(a) error in $\mA$}\hfill
\ivpanel{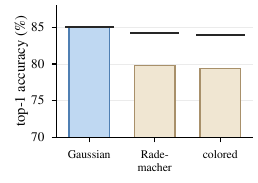}{(b) perturbation law}\hfill
\ivpanel{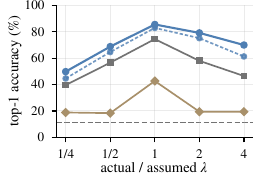}{(c) regularization strength}
\end{center}
\caption{\textbf{The fingerprint is unaffected by errors in the operator used for attribution and robust to the perturbation law.} \textbf{(a)} Accuracy with the exact operator (open bars) and under the worst tested error in the operator used for attribution (filled bars). \textbf{(b)} Accuracy under test-time perturbation laws of matched energy, with references from Gaussian perturbations. Black ticks mark the accuracy with references of the same law. \textbf{(c)} Accuracy versus the ratio of the actual to the assumed $\lambda$ for our fingerprint (solid blue), its uncentered ablation (dotted blue), $\mathrm{tr}\,\mC$ (gray), and the optimality certificate (beige). \oursbox{Blue} marks ours, and \basebox{beige} the certificate or a changed perturbation law. Dashed lines mark the random guess baseline.}
\label{fig:robust}
\end{figure}

In this Section, we provide a detailed description of the experiments of \Cref{sec:q4} and \Cref{fig:robust}.

\textbf{Protocol of \Cref{fig:robust}.}\label{app:ivprotocol}
Each panel of \Cref{fig:robust} changes one factor and keeps the rest of the protocol fixed.
\textbf{(a)} The exact operator compared with the worst tested operator error, mean over the $41$ configurations of \Cref{app:misop} with standard-deviation error bars.
\textbf{(b)} Test-time perturbation laws with matched energy, with references built under Gaussian perturbations ($K=\PtwoK$, $N=\PtwoN$, 9 inverse problems, 8 for the colored laws). Black ticks mark the same-law accuracy of each law, as detailed in \Cref{app:probetransfer}.
\textbf{(c)} Actual over assumed $\lambda$ over $\lamnconfigs$ configurations, as detailed in \Cref{app:lammis}.

\subsection{Transfer across the perturbation law}
\label{app:probetransfer}
We test whether attribution transfers across perturbation laws. To first order, the re-solves move by $\mJ\vxi$ for any mean-zero $\vxi$. Hence, the law
enters the response only through its covariance. A law with the same covariance but a different
shape (Rademacher) therefore has the same first-order response, whereas a law with a different covariance
(colored Gaussian $\mathcal N(0,\sigma_p^2\mSigma)$) changes the response, and we measure its transfer.

\textbf{Protocol.} We build the references of every candidate prior under isotropic Gaussian perturbations and attribute under each law, over $\PtwoGaussNops$ operators, $K=\PtwoK$, $N=\PtwoN$, and a random guess baseline of
$\PtwoChance$. All laws are RMS-matched. Cross-law accuracy is compared
with the same-law accuracy of that law, which isolates the cost of the law
\emph{change}. $\mSigma$ is Fourier-diagonal (condition number 10, geometric
spectrum), which gives an exact $\mSigma^{1/2}$ at measurement dimension
$O(10^4)$. The colored laws exclude inpainting, whose
measurements are not an image, which leaves $\PtwoColRawNops$ operators.

\begin{table}[t]
\caption{\textbf{The fingerprint transfers across perturbation laws.} Accuracy with references from Gaussian perturbations, the accuracy with references under the test law, and their difference.}
\label{tab:lawtransfer}
\begin{center}\small
\begin{tabular}{lccc}
\toprule
Test Law & Cross-law $\uparrow$ & Same-law accuracy & Transfer cost $\downarrow$ \\
\midrule
Gaussian (Reference Law) & $\PtwoGauss$ & $\PtwoGaussSame$ & $\PtwoGaussCost$ \\
Rademacher & $\PtwoRad$ & $\PtwoRadSame$ & $\PtwoRadCost$ \\
Colored & $\PtwoColRaw$ & $\PtwoColRawSame$ & $\PtwoColRawCost$ \\
\bottomrule
\end{tabular}
\end{center}
\end{table}

As we show in \Cref{tab:lawtransfer}, the fingerprint transfers to both laws, and Rademacher and colored perturbations are attributed within $\PtwoRadCost$ and $\PtwoColRawCost$ of the accuracy obtained when the references use the same law. The Gaussian reference law covers $\PtwoGaussNops$ operators, and the colored laws cover the $\PtwoColRawNops$ operators without inpainting. At the fingerprint level, a colored law shifts the fingerprint of a
candidate prior by $\PtwoColRawShift$ of the separation between
candidate priors. Under the reference law, attribution is
$\PtwoExDenoise$ averaged over the operators with a non-trivial null space and
$\PtwoDenoise$ on denoising, providing an independent replication of the operator dependence in \Cref{fig:laws}(a).

\subsection{Operator misspecification, per operator}
\label{app:misop}
We report all operator errors in \Cref{tab:misop2dfull}, and their mean over its $41$ rows in \Cref{fig:robust}(a).

\begin{table}[t]
\caption{\textbf{An error in the operator used for attribution leaves our fingerprint unchanged on each tested configuration, while the accuracy of the certificate decreases toward the random guess baseline.} Only the copy of $\mA$ used for attribution is perturbed, and $\epsilon_{\mA}$ is its relative error, and ``worst'' is the lowest accuracy over the tested errors. STL-10 appears at $64^2$ and at $96^2$, with one row per operator at each resolution. In each row, the higher value of each pair of columns is in \textbf{bold}. \oursbox{Blue} marks our fingerprint and \basebox{beige} the certificate.}
\label{tab:misop2dfull}
\begin{center}\small
\begin{tabular}{llc>{\columncolor{baserow}}c>{\columncolor{baserow}}c>{\columncolor{oursrow}}c>{\columncolor{oursrow}}c}
\toprule
Data & Operator & Random Guess & \multicolumn{2}{c}{Certificate} & \multicolumn{2}{c}{Response Fingerprint (Ours)} \\
\cmidrule(lr){4-5}\cmidrule(lr){6-7}
& & & $\epsilon_{\mA}{=}0$ & Worst & $\epsilon_{\mA}{=}0$ & Worst \\
\midrule
CIFAR-10 & Gaussian blur & 0.111 & 0.620 & 0.213 & \textbf{0.824} & \textbf{0.824} \\
CIFAR-10 & motion blur & 0.111 & 0.472 & 0.204 & \textbf{0.880} & \textbf{0.880} \\
CIFAR-10 & inpainting & 0.111 & 0.741 & 0.222 & \textbf{0.815} & \textbf{0.815} \\
CIFAR-10 & Cartesian MRI & 0.111 & 0.213 & 0.213 & \textbf{0.759} & \textbf{0.759} \\
CIFAR-10 & radial MRI & 0.111 & 0.213 & 0.213 & \textbf{0.769} & \textbf{0.769} \\
CIFAR-10 & limited-angle Radon & 0.111 & 0.222 & 0.222 & \textbf{0.843} & \textbf{0.843} \\
CIFAR-10 & 18-angle Radon & 0.111 & 0.231 & 0.222 & \textbf{0.824} & \textbf{0.824} \\
CIFAR-10 & $4\times$ super-resolution & 0.111 & 0.556 & 0.213 & \textbf{0.880} & \textbf{0.880} \\
MNIST & Gaussian blur & 0.111 & 0.241 & 0.222 & \textbf{0.889} & \textbf{0.889} \\
MNIST & motion blur & 0.111 & 0.546 & 0.222 & \textbf{0.963} & \textbf{0.963} \\
MNIST & inpainting & 0.111 & 0.796 & 0.222 & \textbf{0.981} & \textbf{0.981} \\
MNIST & Cartesian MRI & 0.111 & 0.222 & 0.222 & \textbf{0.852} & \textbf{0.852} \\
MNIST & radial MRI & 0.111 & 0.222 & 0.222 & \textbf{0.824} & \textbf{0.824} \\
MNIST & 18-angle Radon & 0.111 & 0.296 & 0.222 & \textbf{0.833} & \textbf{0.833} \\
MNIST & $4\times$ super-resolution & 0.111 & 0.444 & 0.222 & \textbf{0.991} & \textbf{0.991} \\
OrganAMNIST & Gaussian blur & 0.111 & 0.602 & 0.204 & \textbf{0.889} & \textbf{0.889} \\
OrganAMNIST & motion blur & 0.111 & 0.491 & 0.222 & \textbf{0.907} & \textbf{0.907} \\
OrganAMNIST & inpainting & 0.111 & \textbf{0.833} & 0.222 & 0.713 & \textbf{0.713} \\
OrganAMNIST & Cartesian MRI & 0.111 & 0.204 & 0.204 & \textbf{0.750} & \textbf{0.750} \\
OrganAMNIST & radial MRI & 0.111 & 0.167 & 0.167 & \textbf{0.796} & \textbf{0.796} \\
OrganAMNIST & 18-angle Radon & 0.111 & 0.222 & 0.222 & \textbf{0.824} & \textbf{0.824} \\
OrganAMNIST & $4\times$ super-resolution & 0.111 & 0.546 & 0.222 & \textbf{0.926} & \textbf{0.926} \\
phantom & Gaussian blur & 0.111 & 0.176 & 0.120 & \textbf{0.926} & \textbf{0.926} \\
phantom & inpainting & 0.111 & \textbf{0.889} & 0.222 & \textbf{0.889} & \textbf{0.889} \\
phantom & Cartesian MRI & 0.111 & 0.120 & 0.120 & \textbf{0.806} & \textbf{0.806} \\
phantom & radial MRI & 0.111 & 0.120 & 0.120 & \textbf{0.704} & \textbf{0.704} \\
phantom & $4\times$ super-resolution & 0.111 & 0.380 & 0.120 & \textbf{0.981} & \textbf{0.981} \\
STL-10 & Gaussian blur & 0.111 & 0.583 & 0.148 & \textbf{0.759} & \textbf{0.759} \\
STL-10 & Gaussian blur & 0.111 & 0.602 & 0.185 & \textbf{0.880} & \textbf{0.880} \\
STL-10 & motion blur & 0.111 & 0.546 & 0.139 & \textbf{0.870} & \textbf{0.870} \\
STL-10 & motion blur & 0.111 & 0.417 & 0.194 & \textbf{0.833} & \textbf{0.833} \\
STL-10 & inpainting & 0.111 & \textbf{0.731} & 0.176 & 0.685 & \textbf{0.685} \\
STL-10 & inpainting & 0.111 & 0.704 & 0.204 & \textbf{0.787} & \textbf{0.787} \\
STL-10 & Cartesian MRI & 0.111 & 0.139 & 0.139 & \textbf{0.750} & \textbf{0.750} \\
STL-10 & Cartesian MRI & 0.111 & 0.185 & 0.185 & \textbf{0.778} & \textbf{0.778} \\
STL-10 & radial MRI & 0.111 & 0.139 & 0.139 & \textbf{0.787} & \textbf{0.787} \\
STL-10 & radial MRI & 0.111 & 0.176 & 0.176 & \textbf{0.806} & \textbf{0.806} \\
STL-10 & 18-angle Radon & 0.111 & 0.241 & 0.222 & \textbf{0.806} & \textbf{0.806} \\
STL-10 & 18-angle Radon & 0.111 & 0.222 & 0.222 & \textbf{0.824} & \textbf{0.824} \\
STL-10 & $4\times$ super-resolution & 0.111 & 0.444 & 0.130 & \textbf{0.778} & \textbf{0.778} \\
STL-10 & $4\times$ super-resolution & 0.111 & 0.491 & 0.185 & \textbf{0.870} & \textbf{0.870} \\
\bottomrule
\end{tabular}
\end{center}
\end{table}

\subsection{Mismatched regularization parameter}
\label{app:lammis}

We report the values of \Cref{fig:robust}(c) in \Cref{tab:lammis}. References are built once at the assumed $\lambda$, and test reconstructions use the same candidate prior at $\lambda$ scaled
by the column factor. The certificate is scored with the assumed $\lambda$, which
is the information available at attribution. ``Retention'' is the worst accuracy
on the grid divided by the matched-$\lambda$ accuracy.

\begin{table}[t]
\caption{\textbf{Centered band energies retain more accuracy than the compared methods under a mismatched regularization strength.} Accuracy under a mismatch between the actual and assumed regularization strength, mean over $\lamnconfigs$ configurations, with a random guess baseline of $0.111$. In each column, the highest value is in \textbf{bold} and the second highest is \underline{underlined}. \oursbox{Blue} marks our fingerprint, \basebox{beige} the baselines, and unshaded rows are its ablations.}
\label{tab:lammis}
\begin{center}\small
\begin{tabular}{lcccccc}
\toprule
Method & \multicolumn{5}{c}{Actual $\lambda$ / assumed $\lambda$} & Retention \\
\cmidrule(lr){2-6}
& $0.25$ & $0.5$ & $1$ & $2$ & $4$ & \\
\midrule
\rowcolor{baserow} Optimality Certificate & 0.188 & 0.183 & 0.427 & 0.194 & 0.194 & 0.430 \\
\rowcolor{baserow} Low-Rank Covariance, Learned Basis & 0.151 & 0.181 & 0.336 & 0.450 & 0.428 & 0.450 \\
\rowcolor{baserow} Total Response $\mathrm{tr}\,\mC$ & 0.396 & 0.566 & 0.745 & 0.580 & 0.465 & 0.531 \\
Uncentered Band Energies & \underline{0.446} & \underline{0.647} & \underline{0.830} & \underline{0.752} & \underline{0.613} & \underline{0.537} \\
\midrule
\rowcolor{oursrow} Response Fingerprint (Ours) & \textbf{0.498} & \textbf{0.688} & \textbf{0.856} & \textbf{0.792} & \textbf{0.700} & \textbf{0.582} \\
\bottomrule
\end{tabular}
\end{center}
\end{table}

\clearpage
\FloatBarrier
\section{Reliability of attribution}
\label{app:reliability}
\label{sec:q5}
\label{sec:limits}
\label{sec:limitsop}
\label{sec:limitsacc}
\label{sec:limitsrho}

In this Section, we present additional results on the reliability of attribution and on the indicator of \Cref{sec:attribution}. By \Cref{thm:class}, the response carries the curvature on $\mathcal T$, and \Cref{eq:attribution} separates two candidate priors when their fingerprints differ by more than their scatter. Two factors set this difference.

\textbf{The forward operator.} When $\mA$ has a nontrivial null space, as in inpainting and undersampled MRI, the part of the response in $\Null(\mA)$ is set by the curvature of the regularizer, as \Cref{sec:ident} shows, whereas at $\mA=\mI$ the Jacobian $(\mI+\lambda\mH)^{-1}$ is close to the identity whenever $\lambda\mH$ is small. Therefore, we anticipate a larger advantage of the response under an operator with a nontrivial null space than at $\mA=\mI$.

\textbf{The accuracy of the candidate priors.} Solvers that are uniformly close to a common reference solver, such as the Bayes estimator, have close Jacobians and hence close fingerprints, within a bound of order $\sqrt\delta$ in their reconstruction error $\delta$, as \Cref{prop:tension} shows \citep{landau1914ungleichungen}.

\begin{figure}[t]
\begin{center}
\ivpanel{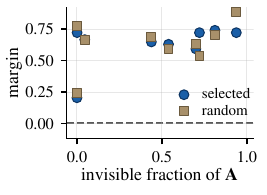}{(a) operator}\hfill
\ivpanel{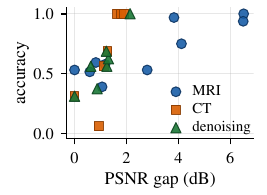}{(b) reconstruction quality}\hfill
\ivpanel{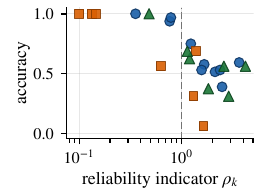}{(c) reliability}
\end{center}
\caption{\textbf{The operator and the reconstruction quality set the accuracy of attribution, and the indicator tracks the accuracy of each candidate prior.} \textbf{(a)} Our margin over ModelDiff with selected (blue) or random (beige) perturbations, as a function of the invisible fraction of $\mA$ of \Cref{app:quan}. \textbf{(b, c)} Accuracy of each candidate prior as a function of its PSNR gap, the difference between the maximum PSNR in its set and its own PSNR, and of $\rho_k$ for the MRI (circles), CT (squares), and denoising (triangles) sets. Dashed lines mark zero margin and $\rho_k=1$.}
\label{fig:laws}
\end{figure}

Both factors set the gap $g_k$ of the reliability indicator. Hence, $\rho_k$ indicates the regimes in which it is small. As we show in \Cref{fig:laws}, the advantage of the response is at least $\gfMarginRatio$ times larger on each other operator than at denoising, attribution accuracy increases with the PSNR gap of a candidate prior, namely the difference between the maximum PSNR in its set and its own PSNR, and $\rho_k$ tracks the accuracy of each candidate prior.

\textbf{Advantage of the response across operators.} As we show in \Cref{fig:laws}(a), our fingerprint improves on ModelDiff on each of the 9 operators, and its margin on every operator with a nonzero invisible fraction, as defined in \Cref{app:quan}, is at least $\gfMarginRatio$ times its margin at denoising, $\gfMarginDen$.

\textbf{Reconstruction quality and attribution.} As we show in \Cref{fig:laws}(b) and \Cref{tab:tension}, accuracy increases with the PSNR gap of each candidate prior, in line with \Cref{prop:tension}.

\textbf{The reliability indicator correlates with candidate-prior attribution accuracy.} As we show in \Cref{fig:laws}(c), $\rho_k$ tracks this accuracy, with correlations of $\IndCTR$, $\IndMriR$, and $\IndDenR$ on CT, MRI, and denoising. On CT, candidate priors with $\rho_k>1$ reach at most $0.688$, while those with $\rho_k<0.15$ reach $1.000$.

\FloatBarrier
\section{Further related work}
\label{app:related}

In this Section, we describe further related work.

\textbf{Further families of learned priors.} Beyond the explicit regularizers, plug-and-play denoisers, and unrolled networks discussed in \Cref{sec:intro}, learned priors include generative diffusion and flow models whose trajectory is guided by the measurement \citep{chung2023diffusion,denker2026trajectory}, and learned regularization extends from images to inverse problems on graphs \citep{eliasof2025learning}. These works build solvers on learned priors, while we identify which prior a given solver uses.

\textbf{Identifying an objective from its solver.} In denoising, a proximal map determines a convex potential up to a constant \citep{moreau1965proximite}, and so does its norm \citep{vilches2020proximal}, and tests of Jacobian symmetry decide whether a denoiser corresponds to an explicit objective \citep{reehorst2019red,gribonval2020prox,hurault2022gradient}. Inverse optimization \citep{keshavarz2011imputing,aswani2018inverse}, bilevel learning \citep{kunisch2013bilevel}, and potential estimation \citep{haber2023estimating} infer objectives within a specified family. These approaches rely on global or chosen access to the solver or on a parametric family, while we use random re-solves at a single measurement.

\textbf{Model fingerprinting and attribution.} Beyond the fingerprints of classifiers and restoration networks discussed in \Cref{sec:intro}, generated images are traced back to their generator \citep{yu2019attributing,song2025riemannian}. These fingerprints address a different task and read the outputs of a model. White-box methods, such as the critical image of \citet{quan2023restorationfingerprint}, which is optimized through a restoration network, need the weights and gradients of the model. We focus on black-box attribution, which only runs the solver under test.

\textbf{Noise power spectrum.} In medical physics, the noise power spectrum of repeated acquisitions characterizes the image quality of reconstruction algorithms, together with spatial resolution and detectability, and its average or peak frequency summarizes the noise texture. \citet{solomon2020noise} and \citet{greffier2020image} use it to compare deep-learning CT reconstruction with filtered back projection and iterative reconstruction. Distinctively, we ask what this measurement determines about a learned prior and when it separates two priors. Our fingerprint is built from this measurement, and we compare it with standard summaries of the noise power spectrum in \Cref{app:intadd}.

\FloatBarrier
\section{Reproducibility}
\label{app:reprogroup}
\label{app:repro}

All methods are implemented in Python \citep{vanrossum2009python} with PyTorch \citep{paszke2019pytorch}. Each experiment is specified by its forward operators, set of candidate priors, image
distributions, disjoint reference and test splits, number of re-solves, perturbation law and level, solver and number of iterations, and decision rule. We state these
in the corresponding appendix sections, together with their protocols. The external
regularizers \citep{hertrich2026learnedregularizers} and MRI reconstruction networks \citep{yiasemis2022direct} are used with the weights provided by their authors, without retraining. The
datasets are public: Calgary-Campinas \citep{souza2018calgary} and LoDoPaB-CT
\citep{leuschner2021lodopab} require registration with their providers.

\par
\FloatBarrier
\section{Additional results on the external sets}
\label{app:extstd}

In this Section, we present additional results on the external sets of \Cref{tab:external}, namely the learned regularizers and MRI networks that we use with the trained weights of their authors. We standardize the fingerprint by the covariance of the reference fingerprints, attribute solvers whose prior is not among the candidate priors, and measure the confidence of a single attribution.

\textbf{Standardized fingerprint.} By \Cref{prop:bandenergy}, the band energies are estimated with different relative errors, which depend on the effective rank of the response in each band. To account for this, we standardize each fingerprint $\boldsymbol\phi$ of \Cref{eq:radialfingerprint} as $\boldsymbol\phi\mapsto\boldsymbol\Psi^{-1/2}\boldsymbol\phi$, where $\boldsymbol\Psi$ is the covariance of the reference fingerprints around the centroid of their candidate prior, pooled over the candidate priors, with Ledoit--Wolf shrinkage \citep{ledoit2004well}, whose intensity is computed from the data and keeps $\boldsymbol\Psi$ invertible, although centered fingerprints lie in a subspace of dimension $B-1$. Like the centroids, $\boldsymbol\Psi$ is a statistic of the reference fingerprints and requires no training. The standardized fingerprints are attributed with \Cref{eq:attribution}, which amounts to the nearest centroid in the Mahalanobis distance defined by $\boldsymbol\Psi$. As we report in \Cref{tab:extstd}, the standardized fingerprint attributes the external priors at $0.884$ on denoising, $0.821$ and $0.911$ at $N=8$ and $N=64$ on CT, and $0.823$ on real MRI, with verification AUC $0.981$ to $0.992$. On real MRI, the unrolled data-consistency networks are attributed at $0.672$ to $0.828$.

\begin{table}[h]
\caption{\textbf{Our standardized fingerprint on the external sets.} Top-1 accuracy with the Euclidean distance of \Cref{tab:external} and \Cref{app:extreg}, and with the fingerprint standardized by the covariance of the reference fingerprints, with 95\% bootstrap intervals that resample test images (denoising, CT) or test volumes (MRI) as in \Cref{tab:external}, verification AUC, and the accuracy of the half of the attributions ranked first by confidence, where the confidence is the ratio of the distances to the nearest and second-nearest centroids.}
\label{tab:extstd}
\begin{center}\small
\setlength{\tabcolsep}{4pt}
\begin{tabular}{lccccc}
\toprule
Set & $N$ & Euclidean & Standardized & Verification AUC & Top 50\% by confidence \\
\midrule
Denoising ($K=7$) & 8 & 0.589 & \cellcolor{oursrow}0.884 {\scriptsize[0.812, 0.946]} & 0.987 & 1.000 \\
CT ($K=7$) & 8 & 0.661 & \cellcolor{oursrow}0.821 {\scriptsize[0.768, 0.875]} & 0.986 & 1.000 \\
CT ($K=7$) & 64 & 0.670 & \cellcolor{oursrow}0.911 {\scriptsize[0.857, 0.955]} & 0.992 & 1.000 \\
Real MRI ($K=10$) & 8 & 0.680 & \cellcolor{oursrow}0.823 {\scriptsize[0.759, 0.875]} & 0.981 & 0.969 \\
\bottomrule
\end{tabular}
\end{center}
\end{table}

\textbf{Per-prior standardization.} The reference fingerprints of each candidate prior also provide its own covariance $\boldsymbol\Psi_k$ around its centroid $\boldsymbol\mu_k$. We combine it with the pooled covariance $\boldsymbol\Psi$ in the distance
\begin{equation}
d_k(\boldsymbol\phi)=(1-w)\,\|\boldsymbol\phi-\boldsymbol\mu_k\|^2_{\boldsymbol\Psi^{-1}}+w\,\|\boldsymbol\phi-\boldsymbol\mu_k\|^2_{((1-a)\boldsymbol\Psi+a\boldsymbol\Psi_k)^{-1}},
\label{eq:perprior}
\end{equation}
where $\|\vv\|^2_{\mW}=\vv^\top\mW\vv$, both covariances are shrunk toward a scaled identity with weight $g$, and a test fingerprint is attributed to the candidate prior of smallest $d_k$. For $w=0$, \Cref{eq:perprior} is the distance of the standardized fingerprint above, with a fixed shrinkage weight. The per-prior standardization therefore extends the standardized distance of \Cref{sec:attribution}. We report it in this Section and in \Cref{app:intadd}, in each case on test clouds that were not used to select its hyperparameters, and every result of the main text uses the Euclidean or the standardized distance. We select $(a,w,g)=(0.5,0.75,0.05)$ once on development data, namely the first of the three realizations of the clouds of \Cref{app:intadd}, the $\PthreeTestScenes$ test images of \Cref{tab:external} and of \Cref{app:ctpair}, the protocols of \Cref{tab:shift} on four of the nine inverse problems, and four of the eight real MRI test volumes, and the selection is the same when the two halves of the MRI volumes and of the inverse problems are exchanged. As we report in \Cref{tab:extps}, on the external test images and volumes disjoint from the development data, the per-prior standardization attributes the external priors at $0.921$ on denoising, $0.935$ on CT, and $0.828$ and $0.897$ on the two halves of the real MRI volumes, with verification AUC $0.975$ to $0.995$. On real MRI, the unrolled data-consistency networks are attributed at $0.688$ to $0.859$.

\begin{table}[h]
\caption{\textbf{Our per-prior standardization on the held-out external test images.} Top-1 accuracy with the Euclidean distance of \Cref{tab:external}, the standardized fingerprint, and the per-prior standardization of \Cref{eq:perprior}, with 95\% bootstrap intervals, verification AUC, and the accuracy of the half of the attributions ranked first by confidence, namely the ratio of the distances to the nearest and second-nearest centroids. The hyperparameters of \Cref{eq:perprior} are selected on development data, and the $29$ denoising and $48$ CT test images per candidate prior and the four MRI test volumes of each row are disjoint from it.}
\label{tab:extps}
\begin{center}\footnotesize
\setlength{\tabcolsep}{3pt}
\begin{tabular}{lccccc}
\toprule
Set & Euclidean & Standardized & \makecell{Per-prior\\standardized} & \makecell{Verification\\AUC} & \makecell{Top 50\%\\by confidence} \\
\midrule
Denoising ($K=7$) & 0.611 & 0.892 & \cellcolor{oursrow}0.921 {\scriptsize[0.887, 0.956]} & 0.990 & 1.000 \\
CT ($K=7$) & 0.667 & 0.878 & \cellcolor{oursrow}0.935 {\scriptsize[0.908, 0.958]} & 0.995 & 0.994 \\
Real MRI ($K=10$), vol.\ 5--8 & 0.638 & 0.794 & \cellcolor{oursrow}0.828 {\scriptsize[0.788, 0.866]} & 0.975 & 0.994 \\
Real MRI ($K=10$), vol.\ 1--4 & 0.722 & 0.853 & \cellcolor{oursrow}0.897 {\scriptsize[0.866, 0.925]} & 0.993 & 1.000 \\
\bottomrule
\end{tabular}
\end{center}
\end{table}

\textbf{Attribution from several images of the same solver.} An auditor, such as a regulator, a hospital physicist, or the vendor, who queries the solver under test on $M$ measurements attributes it by summing the distances of the $M$ test fingerprints to each centroid, at a cost of $MN$ solver calls. With the per-prior standardization and $M=1$, $2$, $4$, and $8$ held-out test images, the external priors are attributed at $0.921$, $0.979$, $1.000$, and $1.000$ on denoising, $0.935$, $0.964$, $0.987$, and $0.999$ on CT, and $0.828$, $0.889$, $0.937$, and $0.950$, and $0.897$, $0.959$, $0.996$, and $1.000$ on the two halves of the real MRI volumes. From all held-out slices of one test volume, $9$ of the $10$ MRI networks are attributed correctly on every volume, including four of the five unrolled networks, and the remaining unrolled network on $6$ of the $8$ volumes.

\textbf{Priors outside the candidate set.} The distance of a standardized test fingerprint to the centroid of a candidate prior, divided by a threshold set for that candidate prior and minimized over the candidate priors, is an open-set score, and a value above one reports that the solver uses none of the candidate priors. The threshold of each candidate prior is the 95\% quantile of the leave-one-out distances of its reference fingerprints to its centroid, which the auditor obtains by running the candidate priors. We hold out each prior in turn, compute $\boldsymbol\Psi$, the centroids, and the thresholds from the reference clouds of the remaining priors only, and score the test clouds of the held-out prior together with those of the remaining priors. The resulting AUC between held-out and known priors is $0.826$ on denoising, $0.865$ on CT, and $0.800$ on real MRI. When the auditor queries the solver under test on $M$ measurements, we use the per-prior standardization, and the squared distance $d_k$ of \Cref{eq:perprior} between the mean of the $M$ test fingerprints and the centroid of candidate prior $k$, divided by its threshold scaled by $1/M$ and minimized over $k$, is the open-set score of the solver. With $M=8$ held-out test images, the AUC is $0.981$ on denoising, $0.985$ on CT, and $0.959$ and $1.000$ on the two halves of the real MRI volumes.

\textbf{Confidence of a single attribution.} The ratio of the distances to the nearest and second-nearest centroids is a confidence score computed from the test fingerprint alone. Ranked by this score, the first half of the attributions of the standardized fingerprint is correct at $1.000$ on denoising and CT, and $0.969$ on real MRI, as we report in \Cref{tab:extstd}.

\textbf{Larger test sets.} In a separate run, we evaluate the denoising and CT sets with $45$ and $64$ test images per candidate prior instead of $\PthreeTestScenes$, with $\PthreeRefScenes$ reference images and $N=8$ as in \Cref{tab:external}. On denoising, the standardized fingerprint attributes the $7$ priors at $0.895$ {\scriptsize[0.863, 0.927]}, with verification AUC $0.989$, and the Euclidean distance of \Cref{tab:external} at $0.606$. On CT, the standardized fingerprint attributes the $7$ priors at $0.871$ {\scriptsize[0.842, 0.900]}, with verification AUC $0.989$, and the Euclidean distance of \Cref{tab:external} at $0.667$. The more confident half of the attributions is correct at $1.000$ on both sets. These accuracies lie within the 95\% intervals of \Cref{tab:extstd}. On real MRI, the Val split of Calgary-Campinas contains five further volumes that share no exam with the reference volumes. With these $13$ test volumes instead of $8$ and the same reference volumes, the standardized fingerprint attributes the $10$ networks at $0.842$ {\scriptsize[0.797, 0.884]} and the Euclidean distance of \Cref{tab:external} at $0.701$. On the five added volumes alone, which no selection of \Cref{eq:perprior} used, the per-prior standardization attributes at $0.898$ {\scriptsize[0.850, 0.945]}, with verification AUC $0.993$, and from one test volume at $0.980$.

\textbf{A fixed cut-off for the reliability indicator.} The indicator $\rho_k$ of \Cref{eq:reliability} uses only fingerprints of the candidate priors. The value $\rho_k=1$ marked in \Cref{fig:laws}(c), at which the scatter of a candidate prior equals the gap to its nearest rival, provides a fixed cut-off. On CT and real MRI, the candidate priors with $\rho_k\le1$ ($4$ of $7$ and $3$ of $10$) are attributed at a mean accuracy of $0.891$ and $0.969$, and those with $\rho_k>1$ at $0.354$ and $0.556$. On denoising, the single candidate prior with $\rho_k\le1$ is attributed at $1.000$.

\textbf{Cost of an attribution.} With $N=8$, an attribution calls the solver under test $8$ times, as in \Cref{tab:main}, and the fingerprint adds one 2D fast Fourier transform per re-solve. On one NVIDIA RTX PRO 6000 GPU, measured as the time of a test cloud and its unperturbed reconstruction divided by the number of reconstructions, one reconstruction of the external denoising priors takes $0.06$\,s for LPN, $0.4$ to $0.5$\,s for CRR, ICNN, and WCRR, $1.0$\,s for NETT, $1.3$\,s for TDV, and $8.7$\,s for PatchNR, so that a test image is attributed in $0.5$ to $70$\,s. The reference clouds are computed once for each candidate prior and reused for every test image.

\textbf{Practical scenarios.} Attribution identifies the learned prior behind a reconstruction when the candidate priors reconstruct equally well, for example to verify that a deployed system runs the cleared version of a learned reconstruction, and to detect a silent update of the model. In these settings, the auditor holds the candidate priors, the clinical protocol fixes the type of acquisition, and repeated queries of the solver under test are the kind of access that the noise power spectrum measurements of clinical reconstructions use \citep{solomon2020noise,greffier2020image}. A solver whose prior is not among the candidates is separated from the known priors by the open-set score above, two training seeds of the same model are told apart as reported in \Cref{app:intadd}, and the same prior is attributed under another solver configuration, as reported in \Cref{tab:config}.

\textbf{Dual use.} Attribution compares the response of a solver with those of candidate models that the auditor already holds, tells whether two responses correspond to the same model, or reports that none of the candidates matches, and it recovers no weights. The response determines local information, namely, for variational solvers, the curvature of the regularization term at the queried measurement on the subspace that this measurement reaches, and it leaves the curvature on the complement of this subspace undetermined, as \Cref{thm:class} and its converse state. Attribution requires $8$ to $64$ near-identical queries of the same measurement per test image, and querying a deployed system remains subject to its license and terms of use. We therefore recommend that the attribution of commercial reconstruction systems be carried out by their operators, by regulators, or with the agreement of the vendor, as part of the quality assurance that already measures the response of clinical reconstructions.
\par

\par
\FloatBarrier
\section{Invariances and separation of the fingerprint}
\label{app:retain}

In this Section, we characterize which differences between two responses the fingerprint preserves. \Cref{thm:class} shows that, for variational solvers, the response $\mC$ determines $\lambda\mH$ on $\mathcal T$, and the fingerprint of \Cref{eq:radialfingerprint} summarizes $\mC$ by $B$ band energies. We denote by $\boldsymbol\phi(\mC)$ the population fingerprint, with entries $\phi_b(\mC)=\log e_b-\frac1B\sum_{q=1}^B\log e_q$, where $e_b=\mathrm{tr}(\mP_b\mC)$ is the band energy of \Cref{eq:bandenergy}.

\begin{proposition}[Equivalence, invariances, and generic separation of fingerprints]
\label{prop:retain}
Let $\mC_1,\mC_2\succeq0$ have positive band energies.
\emph{(i)} $\boldsymbol\phi(\mC_1)=\boldsymbol\phi(\mC_2)$ if and only if there is $c>0$ with $e_b(\mC_1)=c\,e_b(\mC_2)$ for every $b$.
\emph{(ii)} $\boldsymbol\phi(c\,\mU\mC_1\mU^\top)=\boldsymbol\phi(\mC_1)$ for every $c>0$ and every orthogonal $\mU$ with $\mU^\top\mP_b\mU=\mP_b$ for every $b$. These include the circular translations of the image.
\emph{(iii)} Let $\Theta\subset\Rbb^{d_\theta}$ be open and connected, and let $\theta\mapsto\mC(\theta)$ be real analytic on $\Theta$ with positive band energies. If $\boldsymbol\phi(\mC(\theta_1))\neq\boldsymbol\phi(\mC(\theta_2))$ for some $\theta_1,\theta_2\in\Theta$, then the set of pairs $(\theta,\theta')\in\Theta\times\Theta$ with $\boldsymbol\phi(\mC(\theta))=\boldsymbol\phi(\mC(\theta'))$ has Lebesgue measure zero.
\end{proposition}

\begin{proof}
\emph{(i)} If $e_b(\mC_1)=c\,e_b(\mC_2)$ for every $b$, then \Cref{eq:bandscale} gives $\boldsymbol\phi(\mC_1)=\boldsymbol\phi(\mC_2)$. Conversely, if the fingerprints are equal, then $\log e_b(\mC_1)-\log e_b(\mC_2)=\frac1B\sum_{q=1}^B\big(\log e_q(\mC_1)-\log e_q(\mC_2)\big)$ for every $b$, and the right-hand side is a constant $\log c$.
\emph{(ii)} By the cyclic property of the trace, $\mathrm{tr}(\mP_b\,c\,\mU\mC_1\mU^\top)=c\,\mathrm{tr}(\mU^\top\mP_b\mU\,\mC_1)=c\,\mathrm{tr}(\mP_b\mC_1)$, and \emph{(i)} applies. A circular translation is diagonalized by $\mF$ and hence commutes with every $\mP_b$ of \Cref{eq:radialbands}.
\emph{(iii)} Each $e_b(\mC(\theta))$ is real analytic and positive on $\Theta$, and the logarithm is real analytic on $(0,\infty)$. Hence, $g(\theta,\theta')=\|\boldsymbol\phi(\mC(\theta))-\boldsymbol\phi(\mC(\theta'))\|_2^2$ is real analytic on the open connected set $\Theta\times\Theta$, and it is not identically zero because $g(\theta_1,\theta_2)>0$. The zero set of a real-analytic function that is not identically zero on an open connected set has Lebesgue measure zero \citep{mityagin2020zero}.
\end{proof}

\textbf{Information retained by the fingerprint.} By \emph{(i)}, two responses have the same fingerprint if and only if their band energies are proportional. The fingerprint therefore keeps how the response is distributed across the $B$ bands, up to a common scale, which includes $\sigma_p^2$ and is removed by design to obtain \emph{(R3)}, and it does not resolve how the response is distributed within each band or how the bands are correlated. For variational solvers, $\mC=\sigma_p^2\mJ\mJ^\top$ with $\mJ=(\mA^\top\mA+\lambda\mH)^{-1}\mA^\top$ under \Cref{ass:local}, which is real analytic in $\lambda\mH$ wherever $\mA^\top\mA+\lambda\mH\succ0$. Hence, when the curvature $\lambda\mH$ at the reconstruction depends analytically on the parameters $\theta$ of a family of regularizers, as for quadratic regularizers, \emph{(iii)} states that a coincidence of fingerprints within the family is non-generic as soon as two members are separated. For stationary priors, \Cref{ex:filter} gives the band energies in closed form, and the fingerprint is the centered logarithm of the ring sums of $c(\omega)$ in \Cref{eq:filterfactor}.

\textbf{Two solvers that band energies separate.} Consider denoising and two quadratic priors whose solvers $\mJ_1$ and $\mJ_2$ are diagonal in a real orthonormal Fourier basis, with filter factors $a\neq b$ in $(0,1)$ on two directions that lie in different bands, exchanged between the two solvers, and the same filter factors on every other direction. For a measurement orthogonal to the two directions, the two reconstructions coincide, and the two clouds of re-solves are equal in distribution up to the orthogonal map that exchanges the two directions. Hence, they have the same total response $\mathrm{tr}\,\mC$, the same eigenvalues of $\mC$, and the same distribution of distances between re-solves. Their band energies differ by $\sigma_p^2|a^2-b^2|$ in each of the two bands, with opposite signs. Because the total is the same, the band energies are not proportional, and by \emph{(i)}, the fingerprints differ. Exchanging two filter factors within one band leaves the fingerprint unchanged, also by \emph{(i)}.

\textbf{Study with exact covariances.} We illustrate \Cref{prop:retain} with exact covariances on $32\times32$ images, for denoising and a Gaussian blur, with quadratic regularizers $R(\vx)=\tfrac12\vx^\top\mH\vx$, where $\mH$ is a random combination of first- and second-order difference operators with smooth, spatially varying positive weights, and $\lambda$ is drawn at random. Results are means over three seeds. \emph{(i)} Over $1{,}200$ random pairs of priors per operator, every pair has distinct fingerprints, and the fingerprint distance exceeds three times its estimation spread at $N=64$ for every pair. \emph{(ii)} A circular translation of the weights of a prior changes $\mC$ by $30$ to $37\%$ in relative Frobenius norm over seeds and operators and leaves the fingerprint unchanged, as \Cref{prop:retain}\emph{(ii)} states, whereas doubling $\lambda$ changes the fingerprint by $1.16$ to $1.48$ in Euclidean norm over seeds and operators. \emph{(iii)} With $K=9$ random priors, nearest-centroid attribution with the fingerprint reaches $0.969$ on denoising and $0.999$ on blur at $N=8$, and $1.000$ at $N=64$, which equals the accuracy of the maximum-likelihood classifier that knows every exact covariance. For a family of priors $\mH_k=0.7\,\mH_0+0.3\,\mH_k'$ that share a common component, it reaches $0.947$ and $0.991$ at $N=64$.
\par

\par
\FloatBarrier
\section{Additional results on the internal set}
\label{app:intadd}

In this Section, we present additional results on the internal set, the $9$ learned priors of \Cref{tab:main}. We compare our fingerprint with further baselines and with ProbeSpec on the design of \Cref{tab:sameclouds}, move from ProbeSpec to our fingerprint one ingredient at a time, and report the verification of a training seed, the attribution of solvers whose prior is not among the candidate priors, and the confidence of a single attribution.

\textbf{Further comparisons on the same clouds.} We regenerate the design of \Cref{tab:sameclouds} for three independent realizations of the measurement noise and the perturbations, with $6$ reference and $30$ test images per candidate prior and inverse problem, and with test perturbations drawn independently of the references. ProbeSpec perturbs each probe as published \citep{lou2026probespec}, by Gaussian noise whose standard deviation is $\epsilon\in\{0,0.05,0.10,0.15,0.20\}$ times the standard deviation of the measurements of the inverse problem, with fresh noise for each probe and level, and its outputs, z-scored on the $64$-dimensional sketch described with the baselines in \Cref{app:settings}, form its response matrix. The probe is the test measurement itself, because references and tests share no input. Its unperturbed level is therefore one solver call shared by all probes, and $16$, $2$, and $1$ probes take $65$, $9$, and $5$ solver calls. As we report in \Cref{tab:intadd}, our fingerprint attributes at $0.800$ and $0.832$ with $N=8$ and $N=64$, compared with $0.205$ to $0.229$ for ProbeSpec, $0.629$ and $0.709$ for per-pixel variance maps, $0.552$ for the per-pixel variance pooled in $12$ spatial regions, and $0.733$ for the total response. With the known draws, the band energies of $\sigma_p^2\hat\mJ\hat\mJ^\top$ for the estimate $\hat\mJ=\mZ\boldsymbol\Xi^\top/(N\sigma_p^2)$, where the columns of $\mZ$ and $\boldsymbol\Xi$ are the centered re-solves and the known perturbations, computed with the estimator described below, attribute at $0.220$ and $0.566$, and the standardized fingerprint of \Cref{app:extstd} attributes at $0.823$ and $0.849$. We also run ProbeSpec on regenerated clouds of the design of \Cref{tab:main} with matched numbers of solver calls, with $8$ solver calls per test image for our fingerprint. ProbeSpec attributes at $0.205$ to $0.233$ with $65$, $9$, and $5$ solver calls, compared with $0.806$ for our fingerprint on the same clouds, a paired difference of $+0.573$ ($[+0.475, +0.662]$) with $5$ solver calls, as we report in \Cref{app:budgetmatched}.

\begin{table}[h]
\caption{\textbf{Our fingerprint compared with further baselines on the clouds of the design of \Cref{tab:sameclouds}.} Top-1 accuracy among $9$ learned priors on $9$ inverse problems, with $30$ test images per candidate prior and inverse problem and a random guess baseline of $0.111$.}
\label{tab:intadd}
\begin{center}\small
\begin{tabular}{lcc}
\toprule
Method & Re-solves per cloud & Accuracy \\
\midrule
ProbeSpec, $16$ / $2$ / $1$ probes & $5$ levels each & 0.205 / 0.219 / 0.229 \\
Total response $\mathrm{tr}\,\mC$ & 64 & 0.733 \\
Per-pixel variance map & 8 / 64 & 0.629 / 0.709 \\
Variance in $12$ spatial regions & 64 & 0.552 \\
Stein estimate of the band energies, known draws & 8 / 64 & 0.220 / 0.566 \\
\midrule
\rowcolor{oursrow} Response Fingerprint (Ours) & 8 / 64 & 0.800 / 0.832 \\
\rowcolor{oursrow} Standardized Fingerprint (Ours) & 8 / 64 & 0.823 / 0.849 \\
\bottomrule
\end{tabular}
\end{center}
\end{table}

\textbf{From ProbeSpec to our fingerprint.} As we report in \Cref{tab:ablation}, we move from ProbeSpec, with its published perturbation law, to our fingerprint, changing one ingredient per step on the same clouds. Reading the response as energies in $12$ frequency bands raises the accuracy from $0.215$ to $0.692$, the energy of the responses instead of the energy of their mean raises it to $0.760$, and, after the radial bands and the Fourier power spectrum raise it to $0.773$, centering the log band energies raises it to $0.808$, while each of the remaining steps changes the accuracy by at most $0.012$. Our fingerprint attributes at $0.813$ with $16$ re-solves. Reading the response as band energies is therefore the ingredient that carries the attribution, and the energy of the responses improves on that of their mean, in line with \Cref{thm:class}: the covariance of the responses determines the curvature of the regularizer on $\mathcal T$. The full 2D power spectrum of the centered re-solves, which is the finest partition of the same band energies, with one band per frequency cell, attributes at $0.816$ and $0.857$ with $N=8$ and $N=64$. With one number per frequency cell, its covariance is not estimable from the reference fingerprints, whereas our $12$ numbers allow the per-prior standardization of \Cref{eq:perprior}, which attributes at $0.834$ and $0.872$, as we report in \Cref{tab:r8}. In addition, when the acquisition is rotated by $90^\circ$, the full 2D power spectrum decreases to $0.286$ and $0.290$, while our fingerprint attributes at $0.762$ and $0.760$, as we report in \Cref{tab:rotated}. Centering removes the scale $\sigma_p^2$ from the fingerprint. With references at $\sigma_p$ and test clouds at $0.5$ or $2$ times $\sigma_p$, the centered fingerprint attributes at $0.786$ and $0.779$ with $N=64$, compared with $0.466$ and $0.442$ without centering.

\begin{table}[h]
\caption{\textbf{Our step-by-step transformation of ProbeSpec into our fingerprint.} Each row changes one ingredient of the previous row, on the clouds of \Cref{tab:intadd}. The accuracies of steps 7 and 8 lie within their spread over the three realizations of the clouds, from $0.790$ to $0.819$.}
\label{tab:ablation}
\begin{center}\small
\begin{tabular}{llc}
\toprule
Step & Change & Accuracy \\
\midrule
0 & ProbeSpec: $16$ probes, $5$ perturbation levels, DCT features of the z-scored responses & 0.205 \\
1 & a single nonzero level & 0.214 \\
2 & perturbation level $\sigma_p$ & 0.215 \\
3 & energies of the mean response in $12$ zig-zag bands instead of the ProbeSpec features & 0.692 \\
4 & energies of the responses instead of their mean (covariance) & 0.760 \\
5 & radial bands & 0.763 \\
6 & Fourier power spectrum instead of the DCT & 0.773 \\
7 & centered log band energies & 0.808 \\
8 & Euclidean distance instead of the cosine distance & 0.801 \\
\rowcolor{oursrow} 9 & re-solves centered at their mean, $N=16$ (ours) & 0.813 \\
\bottomrule
\end{tabular}
\end{center}
\end{table}

\textbf{Verification of a training seed.} The internal set contains two adversarial regularizers that share their architecture, training objective and training data and differ only by the training seed, as listed in \Cref{tab:methods}. On the clouds of \Cref{app:partition}, a two-way decision between them is correct for $0.812$ of their test clouds with our fingerprint at $N=64$ and $0.807$ at $N=8$, compared with $0.612$ for the total response and $0.666$ for the mean of the re-solves, with a random guess baseline of $0.5$.

\textbf{Priors outside the candidate set.} Holding out each internal prior in turn, with the standardized fingerprint and the protocol of \Cref{app:extstd}, the AUC between held-out and known priors is $0.843$ at $N=64$ and $0.794$ at $N=8$. In the set of $\recK$ priors of \Cref{app:curvature}, we hold out the four priors introduced after 2022 and keep the nine priors of the internal set as the known priors, and use our fingerprint with a threshold for each known prior at the $95\%$ quantile of its distances on calibration images. These priors are separated from the known priors with an AUC of $0.901$ at $N=64$ and $0.868$ at $N=8$, compared with $0.851$ and $0.764$ for the total response.

\textbf{Confidence of a single attribution and matched total response.} Ranked by the ratio of the distances to the nearest and second-nearest centroids, the half of the attributions ranked first by confidence is correct at $0.980$ on the clouds of \Cref{tab:intadd} at $N=64$. Among the three candidate priors closest to a test cloud in total response, which contain the true prior in $95.6\%$ of the clouds of \Cref{app:partition}, our fingerprint selects the true prior in $85.8\%$ of the clouds where they contain it, compared with $76.8\%$ for the total response. On the $3{,}003$ pairs of a test cloud and a rival candidate prior for which the total response prefers the rival or is within $5\%$ of it, a two-way decision between the true prior and the rival with our fingerprint is correct in $77.8\%$ of cases at $N=64$, with a random guess baseline of $50\%$.

\textbf{The same prior under another solver configuration.} We run the $9$ internal priors on the $9$ inverse problems under a changed solver configuration: L-BFGS instead of Adam, $0.5$, $2$, or $4$ times the number of iterations, a zero or random initialization instead of $\mA^\top\vb$, and another instance of the forward operator, with $30$ test images each. The algorithm and the initialization are changed for the explicit regularizers, whose objective defines them, and the operator instance for the $7$ inverse problems that have a second natural instance, because denoising and super-resolution have none. For a converged solver at a given stationary point, \Cref{thm:class} indicates that the response depends on the objective at that point. A change of algorithm, number of iterations, or initialization can change the point that the solver reaches, which is why we enumerate configurations in the references. With references built from the first $6$ of these $30$ images under the configuration of the test and the remaining $24$ as test images, every configuration is attributed at $0.817$ to $0.876$ with $N=64$. When the configuration is unknown, we run every candidate prior under the configurations of \Cref{tab:config}, at $0.5$ and $2$ times the perturbation level $\sigma_p$, and on images from two further datasets, attribute a test cloud to the nearest pair of candidate prior and configuration under \Cref{eq:attribution}, with the fingerprint unchanged, and report the candidate prior. As we report in \Cref{tab:config}, the same prior is attributed to itself at $0.822$ to $0.896$ under a changed configuration, and at $0.731$ to $0.851$ when the configuration of the test is removed from the references, compared with a random guess baseline of $0.111$. When the regularization strength is unknown as well, we run every candidate prior at $0.25$, $0.5$, $1$, $2$, and $4$ times its deployed $\lambda$, the grid of \Cref{tab:lammis}, and attribute a test cloud to the nearest pair of candidate prior and $\lambda$ in the same way. The same prior run at $0.25$, $0.5$, $2$, or $4$ times its deployed $\lambda$ is then attributed to itself at $0.810$, $0.849$, $0.850$, and $0.833$ with $N=64$, whereas references built at the assumed $\lambda$ alone yield $0.498$ to $0.792$ away from the matched $\lambda$ in \Cref{tab:lammis}. When these configurations and strengths are enumerated together, the same prior is attributed to itself at $0.817$ to $0.896$ under each configuration and strength. Reference and test images are disjoint throughout.

\textbf{Total response under the same changes.} As we report in \Cref{tab:shift}, with the same references and test clouds, the total response $\mathrm{tr}\,\mC$, which attributes $0.737$ of the test clouds when the configuration of the test is referenced, decreases to $0.493$ when it is not among the references and to $0.367$ and $0.377$ when $\lambda$ lies between or outside the referenced strengths. Our standardized fingerprint attributes these test clouds at $0.811$, $0.829$, and $0.755$. When every candidate prior is represented by the strength of its grid whose mean total response is closest to that of the test cloud, which matches the candidate priors in total response through $\lambda$, our fingerprint attributes at $0.815$ ($0.828$ standardized), compared with $0.667$ for the total response, and at $0.641$ ($0.684$) compared with $0.371$ when the strength of the test is removed from the grid ($N=64$, $24$ test images per candidate prior and inverse problem). Attributing a test cloud to the nearest point of the piecewise-linear path that joins the centroids of a candidate prior in the order of $\lambda$ yields the row of $\lambda$ between the referenced strengths, and the attribution from $8$ test images of the same solver raises every row to $0.780$ to $0.889$.

\begin{table}[h]
\caption{\textbf{Our fingerprint and the total response under a change of the solver configuration or of $\lambda$.} Top-1 accuracy among $9$ learned priors on the $9$ inverse problems with $N=64$, from one test image and from $8$ test images of the same solver, with the same references and test clouds for both methods and a random guess baseline of $0.111$. The configurations are those of \Cref{tab:config}, $0.5$ and $2$ times $\sigma_p$ and two further image sets, and the strengths are $0.25$ to $4$ times the deployed $\lambda$.}
\label{tab:shift}
\begin{center}\small
\setlength{\tabcolsep}{4pt}
\begin{tabular}{lcccc}
\toprule
 & \multicolumn{2}{c}{Total response $\mathrm{tr}\,\mC$} & \multicolumn{2}{c}{Standardized fingerprint (Ours)} \\
\cmidrule(lr){2-3}\cmidrule(lr){4-5}
References and test & $1$ image & $8$ images & $1$ image & $8$ images \\
\midrule
Configuration of the test referenced & 0.737 & 0.785 & \cellcolor{oursrow}0.856 & \cellcolor{oursrow}0.889 \\
Configuration of the test not among the references & 0.493 & 0.565 & \cellcolor{oursrow}0.811 & \cellcolor{oursrow}0.842 \\
References only at one deployed configuration & 0.534 & 0.568 & \cellcolor{oursrow}0.756 & \cellcolor{oursrow}0.780 \\
$\lambda$ between the referenced strengths & 0.367 & 0.387 & \cellcolor{oursrow}0.829 & \cellcolor{oursrow}0.865 \\
$\lambda$ outside the referenced strengths & 0.377 & 0.395 & \cellcolor{oursrow}0.755 & \cellcolor{oursrow}0.794 \\
\bottomrule
\end{tabular}
\end{center}
\end{table}

\textbf{Candidates matched through the perturbation level.} We also match the candidate priors in total response through the perturbation level. In the linear regime, scaling the perturbation by a factor $g$ multiplies $\mathrm{tr}\,\mC$ by $g^2$. For each candidate prior and inverse problem, we calibrate $g$ on three reference images so that the mean $\log\mathrm{tr}\,\mC$ of every candidate prior equals a common value within $0.05$, and we draw its reference and test clouds at $g\sigma_p$. As we report in \Cref{tab:trmatch,tab:trmatchper}, the total response then attributes at $0.261$ and $0.311$ with $N=8$ and $N=64$, compared with $0.733$ in \Cref{tab:intadd}, whereas our fingerprint attributes at $0.823$ and $0.860$, ahead of the total response on each of the $9$ inverse problems. The paired difference between our fingerprint and the total response is $+0.549$ ($[+0.459, +0.625]$) at $N=64$.

\textbf{Per-prior standardization on the internal set.} On the second and third realizations of the clouds of \Cref{tab:intadd}, which were not used to select its hyperparameters, the per-prior standardization of \Cref{eq:perprior} attributes at $0.834$ and $0.872$ with $N=8$ and $N=64$, compared with $0.823$ and $0.845$ for the standardized fingerprint and $0.814$ and $0.854$ for the full 2D power spectrum on the same realizations.

\textbf{Stein estimate of the Jacobian.} With the perturbation draws known, the Jacobian can also be estimated, by the lemma of Stein \citep{stein1981estimation}, from the cross-covariance of the re-solves and the draws, $\hat\mJ$, which is the principle of Monte-Carlo SURE \citep{ramani2008monte} and of generalized degrees of freedom \citep{ye1998measuring}. As we report in \Cref{tab:r8}, on the same clouds and with the same bands and references, the band energies of $\sigma_p^2\hat\mJ\hat\mJ^\top$, computed with the estimator that keeps only pairs of distinct draws, which removes solver noise independent of the draws, attribute at $0.220$ and $0.566$ with $N=8$ and $N=64$, compared with $0.800$ and $0.832$ for our fingerprint, and our fingerprint attributes more test clouds on each of the $9$ inverse problems. Because these estimates can be negative, we divide them by the sum of their absolute values over the bands instead of taking their centered logarithm. A band energy of $\mC$ is the trace of a band of the covariance, which \Cref{prop:bandenergy} estimates from $N\ll n$ re-solves, whereas the Stein estimate first recovers the Jacobian from $N$ draws, with a variance that increases with the dimension of the measurements.

\textbf{Rotated acquisition.} The radial bands are symmetric under a rotation of the frequency grid by $90^\circ$. We rotate the acquisition of the $30$ test images per candidate prior by $90^\circ$, with k-space rows instead of columns for Cartesian MRI, the arc of projection angles of limited-angle CT rotated by $90^\circ$, and the direction of motion blur rotated by $90^\circ$, and we keep the references of the default acquisition. As we report in \Cref{tab:rotated}, our fingerprint attributes at $0.837$ and $0.853$ with the per-prior standardization, and at $0.77$ to $0.89$ on each of the three inverse problems. In contrast, the Cartesian cells of \Cref{app:partition} and the full 2D power spectrum, which resolve the direction of the response, attribute at $0.270$ to $0.559$ and at $0.286$ and $0.290$, and at $0.10$ to $0.61$ on the three inverse problems.

\begin{table}[h]
\caption{\textbf{Our fingerprint compared with the Stein estimate of the Jacobian.} Top-1 accuracy among $9$ learned priors from one test image, with $N=8$ / $64$. Band energies of $\mC$ (ours) and their Stein estimate from the known perturbation draws, computed from pairs of distinct draws, on the same clouds and references. The Euclidean distance is evaluated on the three realizations of the clouds of \Cref{tab:intadd}, and the per-prior standardization of \Cref{eq:perprior} on the second and third. \oursbox{Blue} marks our fingerprint.}
\label{tab:r8}
\begin{center}\footnotesize
\setlength{\tabcolsep}{4pt}
\begin{tabular}{lcc}
\toprule
Band energies & Euclidean & Per-prior standardized \\
\midrule
Stein estimate, distinct pairs & 0.220 / 0.566 & 0.297 / 0.649 \\
Response $\mC$ (Ours) & \cellcolor{oursrow}0.800 / 0.832 & \cellcolor{oursrow}0.834 / 0.872 \\
\bottomrule
\end{tabular}
\end{center}
\end{table}

\begin{table}[h]
\caption{\textbf{Our radial fingerprint under a rotated acquisition.} Top-1 accuracy among $9$ learned priors from one test image, with $N=8$ / $64$, with the references of the default acquisition and test images acquired with the default acquisition or with the acquisition rotated by $90^\circ$ (Cartesian MRI, limited-angle CT, and motion blur). The Cartesian cells and the full 2D power spectrum resolve the direction of the response. \oursbox{Blue} marks our fingerprint.}
\label{tab:rotated}
\begin{center}\footnotesize
\setlength{\tabcolsep}{4pt}
\begin{tabular}{llcc}
\toprule
Features & Distance & Default acquisition & Rotated acquisition \\
\midrule
Cartesian $3\times4$ cells & Euclidean & 0.854 / 0.888 & 0.559 / 0.554 \\
Cartesian $3\times4$ cells & Per-prior standardized & 0.885 / 0.896 & 0.270 / 0.280 \\
Full 2D power spectrum & Euclidean & 0.890 / 0.935 & 0.286 / 0.290 \\
Radial-12 (Ours) & Euclidean & \cellcolor{oursrow}0.827 / 0.858 & \cellcolor{oursrow}0.762 / 0.760 \\
Radial-12 (Ours) & Per-prior standardized & \cellcolor{oursrow}0.878 / 0.917 & \cellcolor{oursrow}0.837 / 0.853 \\
\bottomrule
\end{tabular}
\end{center}
\end{table}

\textbf{Noise power spectrum, equal-quality reconstructions, and unseen priors.} On the clouds of \Cref{tab:intadd}, with the same references and the Euclidean distance, the normalized radial noise power spectrum (band energies divided by their sum) attributes at $0.761$ and $0.801$ with $N=8$ and $N=64$, and the figures of merit of \citet{solomon2020noise} and \citet{greffier2020image} (peak frequency, mean frequency, and noise magnitude) attribute at $0.710$ and $0.760$, compared with $0.800$ and $0.832$ for our fingerprint. On the second and third realizations, we collect the $3{,}067$ cases of a test image and two candidate priors whose reconstructions are within $0.5$\,dB PSNR of each other, and decide between the two priors from the test cloud of each, $6{,}134$ two-way decisions in all. Matching the reconstruction quality to that of the reference reconstructions of each prior is correct in $51.8\%$ of these decisions, and our fingerprint with \Cref{eq:perprior} in $84.4\%$ ($N=64$). Holding out two priors at a time, the standardized distance between two test fingerprints indicates whether they correspond to the same held-out prior with AUC $0.962$ and $0.973$ with $N=8$ and $N=64$. With references at $\sigma_p$ and test clouds at $0.5\sigma_p$ or $2\sigma_p$, the two plug-and-play priors, which lie outside \Cref{thm:class}, are attributed at $0.965$ and $0.985$ with \Cref{eq:perprior} ($0.974$ at $\sigma_p$, $N=64$).

\begin{table}[h]
\caption{\textbf{Attribution of the same prior under a changed solver configuration.} Top-1 accuracy among $9$ learned priors with $N=64$, averaged over the $9$ inverse problems ($7$ for the operator instance), with $24$ test images per candidate prior and inverse problem and a random guess baseline of $0.111$. References cover the enumerated configurations, or all of them except the configuration of the test.}
\label{tab:config}
\begin{center}\small
\begin{tabular}{lcc}
\toprule
Configuration of the test & Enumerated & Not among the references \\
\midrule
Deployed configuration & 0.865 & 0.840 \\
L-BFGS instead of Adam & 0.870 & 0.811 \\
$0.5\times$ / $2\times$ / $4\times$ iterations & 0.853 / 0.848 / 0.836 & 0.775 / 0.830 / 0.778 \\
Zero / random initialization & 0.822 / 0.881 & 0.731 / 0.851 \\
Another operator instance & 0.896 & 0.779 \\
\bottomrule
\end{tabular}
\end{center}
\end{table}

\begin{table}[h]
\caption{\textbf{Our fingerprint and the total response with the candidate priors matched in total response through the perturbation level.} Top-1 accuracy among $9$ learned priors, averaged over the $9$ inverse problems, with operator-resampled $95\%$ confidence intervals and a random guess baseline of $0.111$. \oursbox{Blue} marks our fingerprint.}
\label{tab:trmatch}
\begin{center}\small
\begin{tabular}{lcc}
\toprule
Method & $N=8$ & $N=64$ \\
\midrule
Total response $\mathrm{tr}\,\mC$ & 0.261 {\scriptsize[0.220, 0.306]} & 0.311 {\scriptsize[0.259, 0.363]} \\
Response Fingerprint (Ours) & \cellcolor{oursrow}0.823 {\scriptsize[0.734, 0.892]} & \cellcolor{oursrow}0.860 {\scriptsize[0.781, 0.925]} \\
Standardized Fingerprint (Ours) & \cellcolor{oursrow}0.835 {\scriptsize[0.741, 0.907]} & \cellcolor{oursrow}0.868 {\scriptsize[0.786, 0.929]} \\
\bottomrule
\end{tabular}
\end{center}
\end{table}

\begin{table}[h]
\caption{\textbf{Our fingerprint and the total response per inverse problem, with the candidate priors matched in total response through the perturbation level.} Top-1 accuracy among $9$ learned priors with $N=64$ and a random guess baseline of $0.111$. \oursbox{Blue} marks our fingerprint.}
\label{tab:trmatchper}
\begin{center}\small
\begin{tabular}{lcc}
\toprule
Inverse problem & Total response $\mathrm{tr}\,\mC$ & Response Fingerprint (Ours) \\
\midrule
denoising & 0.348 & \cellcolor{oursrow}0.600 \\
Gaussian blur & 0.178 & \cellcolor{oursrow}0.811 \\
motion blur & 0.281 & \cellcolor{oursrow}0.867 \\
inpainting & 0.300 & \cellcolor{oursrow}0.974 \\
$4\times$ super-resolution & 0.452 & \cellcolor{oursrow}1.000 \\
Cartesian MRI & 0.333 & \cellcolor{oursrow}0.819 \\
radial MRI & 0.307 & \cellcolor{oursrow}0.844 \\
18-angle Radon & 0.389 & \cellcolor{oursrow}0.900 \\
limited-angle Radon & 0.207 & \cellcolor{oursrow}0.922 \\
\bottomrule
\end{tabular}
\end{center}
\end{table}

\par

\end{document}